%% file: main.tex
\documentclass[10pt,twocolumn,letterpaper]{article}

\usepackage[pagenumbers]{cvpr}      %

\input{preamble}

\PassOptionsToPackage{sort&compress,numbers}{natbib}
\usepackage{natbib}

\input{macros.tex}

\input{math_commands}

\usepackage{symbols}
\usepackage{tabularx}
\usepackage{algorithm}
\usepackage{algorithmic}

\usepackage[table]{xcolor}   %
\usepackage{pifont}
\providecommand{\cmark}{\ding{51}}
\providecommand{\xmark}{\ding{55}}

\usepackage{booktabs, multirow, xcolor, graphicx, makecell}

\usepackage{tikz}
\usetikzlibrary{matrix}

\usepackage[utf8]{inputenc} %
\usepackage[T1]{fontenc}    %
\usepackage{url}            %
\usepackage{booktabs}       %
\usepackage{amsfonts}       %
\usepackage{nicefrac}       %
\usepackage{microtype}      %
\usepackage{xcolor}         %

\definecolor{cvprblue}{rgb}{0.21,0.49,0.74}
\usepackage[pagebackref,breaklinks,colorlinks,allcolors=cvprblue]{hyperref}

\def\confName{CVPR}
\def\confYear{2027}

\title{\vspace{-3em}
AutoCOLMAP: An Agentic Harness for Tuning SfM in 3D Gaussian Splatting
\vspace{-0.5cm}
}

\author{
Hairong Yin
\qquad
Srujan Deolasee\textsuperscript{$\dagger$}
\qquad
Jonathan Huang\textsuperscript{$\dagger$}
\qquad
Raymond A. Yeh\\[4pt]
Purdue University
\qquad
\textsuperscript{$\dagger$}General Robotics
}

\begin{document}
\twocolumn[{%
\renewcommand\twocolumn[1][]{#1}%
\maketitle
\input{figs/teaser}%
\vspace{1em}
}]
\input{sec/0_abstract}    
\input{sec/1_intro}
\input{sec/2_rel}
\input{sec/3_methods}

\input{sec/4_exp}

\input{sec/5_conclusion}

{
    \small

\input{references}  
}

\input{sec/X_suppl}

\end{document}

%% file: preamble.tex
\usepackage[many]{tcolorbox}
\newtcolorbox{takeaway}[1][]{
  enhanced jigsaw,
  sharp corners,
  boxrule=0pt,
  boxsep=0pt,
  colback={cvprblue!10},
  borderline west={1pt}{0pt}{cvprblue},
  left=5pt,
  right=5pt,
  top=2pt,
  bottom=1pt,
  before skip=4pt,
  after skip=5pt,
  #1,
}

%% file: macros.tex
\usepackage{color}
\usepackage{soul}
\usepackage{multirow}
\usepackage[dvipsnames]{xcolor}
\usepackage{wrapfig}
\newcommand{\cmark}{\ding{51}}%
\newcommand{\xmark}{\ding{55}}%

\definecolor{darkred}{rgb}{0.7,0.1,0.1}
\definecolor{darkgreen}{rgb}{0.1,0.7,0.1}
\definecolor{cyan}{rgb}{0.7,0.0,0.7}
\definecolor{dblue}{rgb}{0.2,0.2,0.8}
\definecolor{maroon}{rgb}{0.76,.13,.28}
\definecolor{burntorange}{rgb}{0.81,.33,0}
\definecolor{tealblue}{rgb}{0.212,0.459, 0.533}
\definecolor{myyellow}{rgb}{0.8627451 , 0.75294118, 0.20784314]}

\definecolor{mypink}{rgb}{0.93359375, 0.62109375, 0.83984375}

\definecolor{pp}{rgb}{0.43921569, 0.18823529, 0.62745098}
\definecolor{rr}{rgb}{0.5254902 , 0.00784314, 0.12941176}
\definecolor{bb}{rgb}{0.09019608, 0.23529412, 0.37647059}
\definecolor{yy}{rgb}{0.49803922, 0.3372549 , 0.0}
\definecolor{gg}{rgb}{0.02352941, 0.3372549 , 0.17647059}
\definecolor{mybrown}{rgb}{0.87058824, 0.56078431, 0.01960784}
\definecolor{myblue}{rgb}{0.3372549 , 0.70588235, 0.91372549}
\definecolor{mypurple}{rgb}{0.8, 0.47058824, 0.7372549 }
\definecolor{myorange}{rgb}{0.835, 0.368, 0}
\definecolor{mygreen}{rgb}{0.00784314, 0.61960784, 0.45098039}
\definecolor{mygt}{rgb}{0.0078125 , 0.57421875, 0.40625}
\definecolor{mysp}{rgb}{0.84765625, 0.515625  , 0.0234375}
\definecolor{mycitecolor}{rgb}{0,0.08,0.45}
\definecolor{mygr}{rgb}{0.9607,0.9607,0.9607}
\definecolor{myoo}{rgb}{0.992,0.9176,0.9019}

\definecolor{myrr}{HTML}{AE031A}
\definecolor{mybb}{HTML}{0155B3}

\definecolor{algblue}{rgb}{0.0, 0.45, 0.95}
\definecolor{alggreen}{rgb}{0.0, 0.70, 0.35}
\definecolor{algpurple}{rgb}{0.65, 0.25, 0.95}
\newcommand{\algSone}[1]{\textcolor{algblue}{#1}}
\newcommand{\algStwo}[1]{\textcolor{alggreen}{#1}}
\newcommand{\algLLM}[1]{\textcolor{algpurple}{\textsc{#1}}}

%% file: math_commands.tex
\usepackage{amsmath,amsfonts,bm}

\def\1{\bm{1}}

\def\sp{space}

\def\rvm{{\mathbf{m}}}

\DeclareMathAlphabet{\mathsfit}{\encodingdefault}{\sfdefault}{m}{sl}
\SetMathAlphabet{\mathsfit}{bold}{\encodingdefault}{\sfdefault}{bx}{n}

\def\gS{{\mathcal{S}}}

%% file: figs/teaser.tex
\vspace{-1.1cm}
\definecolor{teaserblue}{HTML}{2A78D6}
\definecolor{teaserorange}{HTML}{EB6834}  %
\newlength{\teaserS}\setlength{\teaserS}{3.9cm}      %
\newlength{\teaserGap}\setlength{\teaserGap}{0.6mm}
\newlength{\teaserLab}\setlength{\teaserLab}{3.6mm}  %
\newlength{\teaserPH}\setlength{\teaserPH}{\dimexpr\teaserS+0.5\teaserLab\relax}
\newlength{\teaserLine}\setlength{\teaserLine}{2.5pt}
\newcommand{\teaserrow}[5]{%
  \begin{tikzpicture}[every node/.style={outer sep=0pt}]  %
    \node[inner sep=0, anchor=south west] (i1) at (0,0) {\includegraphics[height=\teaserS]{#3}};
    \node[inner sep=0, anchor=south west] (i2) at ([xshift=\teaserGap]i1.south east) {\includegraphics[height=\teaserS]{#4}};
    \node[inner sep=0, anchor=south west] (i3) at ([xshift=\teaserGap]i2.south east) {\includegraphics[height=\teaserS]{#5}};
    \fill[#1] (i1.north west) rectangle ([yshift=-\teaserLine]i3.north east);  %
    \node[anchor=north west, fill=#1, text=white, font=\sffamily\bfseries\fontsize{6}{7}\selectfont,
          inner sep=1.5pt] (tag) at (i1.north west) {#2};
  \end{tikzpicture}}
\newsavebox{\teaserbox}
\newcommand{\teaserunder}[2]{%
  \sbox{\teaserbox}{#1}%
  \vbox{\offinterlineskip
    \copy\teaserbox  %
    \hbox to \wd\teaserbox{\hfil\vbox to \teaserLab{\vfil\hbox{\bfseries\fontsize{8}{9}\selectfont #2}\vfil}\hfil}}}
\newcommand{\teaserplot}[3][]{%
  \begin{tikzpicture}[every node/.style={outer sep=0pt}]
    \node[inner sep=0, anchor=south west] (p) at (0,0) {\includegraphics[height=\teaserPH,#1]{#2}};
    \node[inner sep=0, anchor=north west, font=\bfseries\fontsize{8}{9}\selectfont] at (p.north west) {#3};
  \end{tikzpicture}}

\begin{center}
  \centering
  \captionsetup{type=figure}
  \resizebox{0.85\linewidth}{!}{%
    $\vcenter{\hbox{\teaserunder{\vbox{\offinterlineskip
      \hbox{\teaserrow{teaserorange}{Dataset poses}{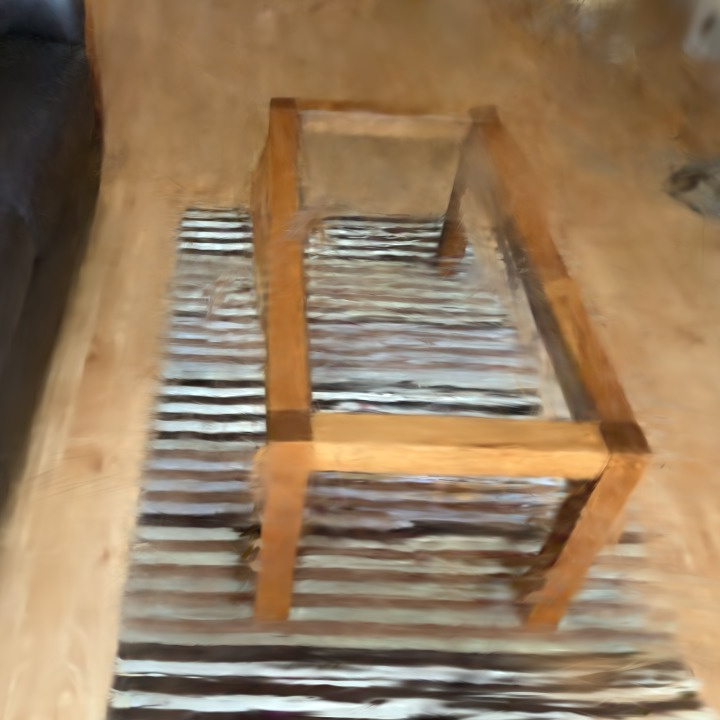}%
                      {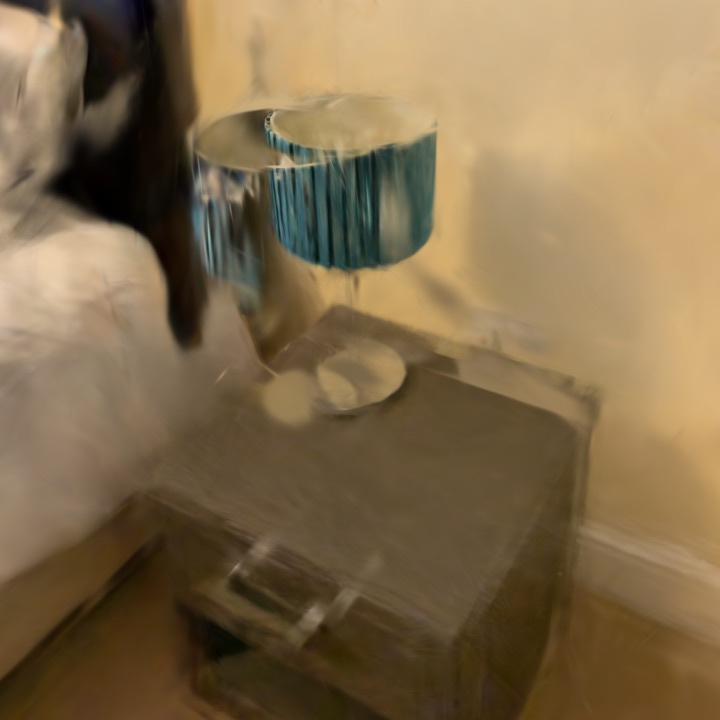}{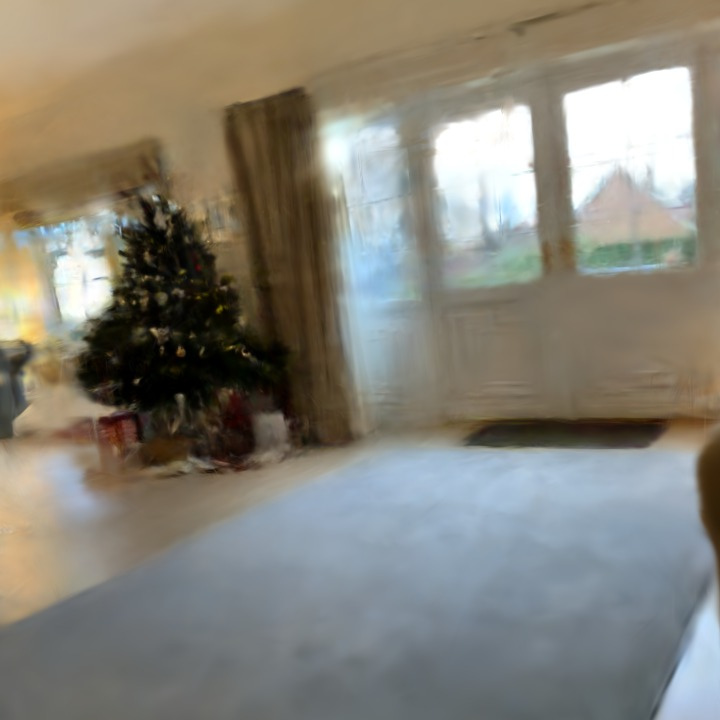}}
      \vskip\teaserGap
      \hbox{\teaserrow{teaserblue}{AutoCOLMAP}{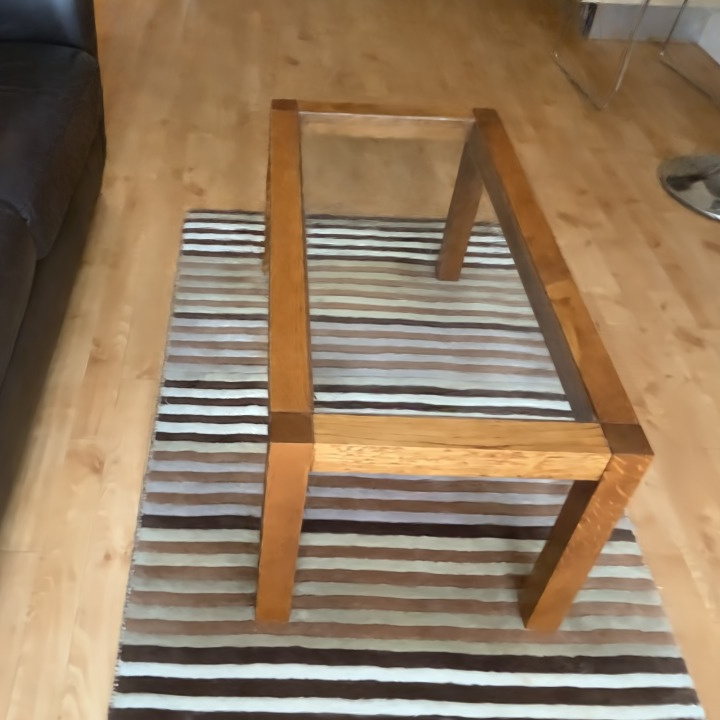}%
                      {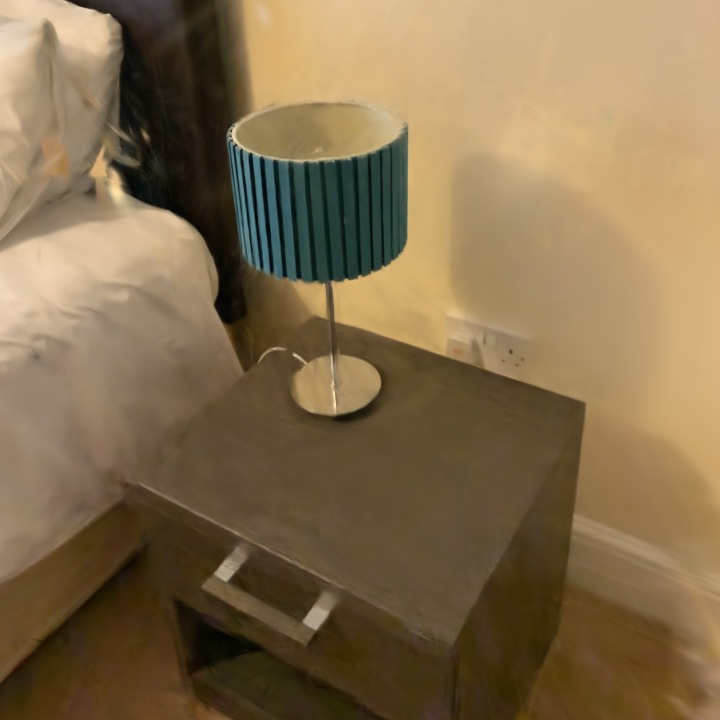}{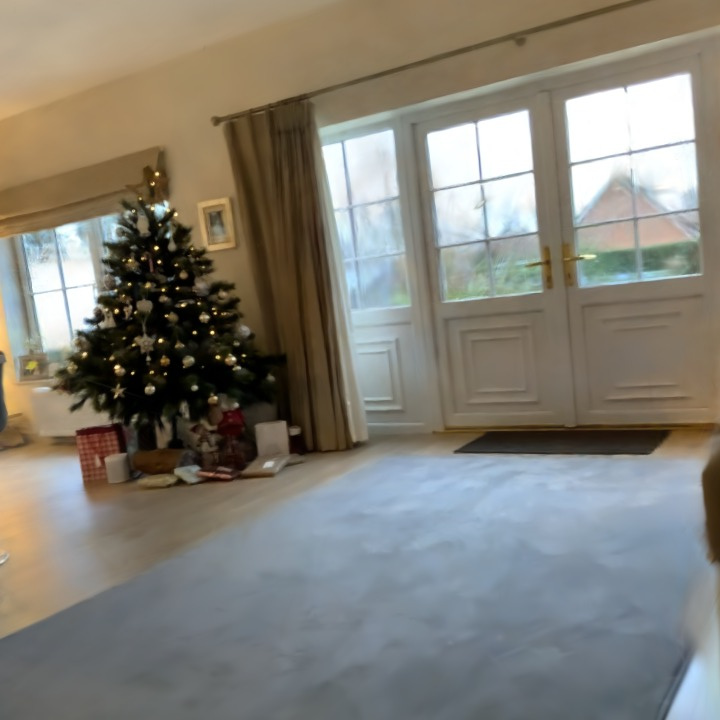}}}}{(a)}}}$%
    \hspace{10mm}%
    $\vcenter{\hbox{\vbox{\offinterlineskip
      \hbox{\teaserplot[trim=-30bp 0 0 0]{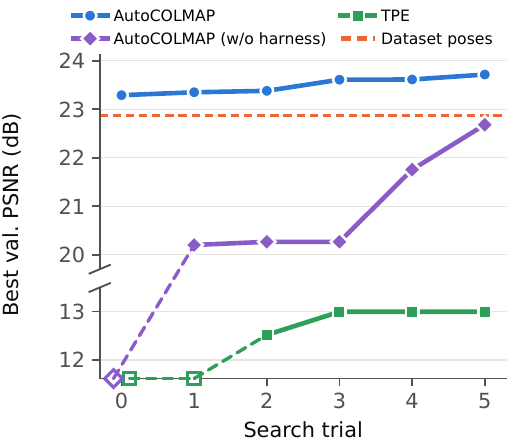}{(b)}}
      \vskip\teaserGap
      \hbox{\teaserplot{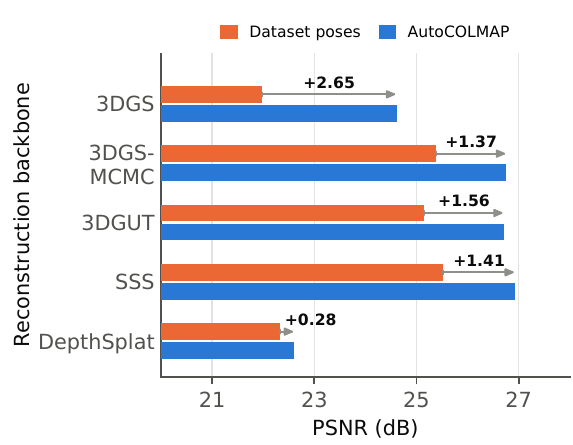}{(c)}}}}}$
  }
  \vspace{-0.25cm}
\captionof{figure}{
\textbf{(a)}~Test-view renders on three ARKitScenes scenes.  \textbf{(b)}~Best validation PSNR achieved up to each trial, averaged over six ARKitScenes scenes. We compare results using dataset poses (ARKit's on-device camera poses), AutoCOLMAP, AutoCOLMAP without our harness, and Bayesian optimization with TPE. Hollow markers and dashed segments indicate that at least one scene has failed. \textbf{(c)}~Test PSNR for five 3DGS backbones on ARKitScenes.
}
\label{fig:teaser}
\end{center}
\vspace{-0.25cm}

%% file: sec/0_abstract.tex
\begin{abstract}
3D Gaussian Splatting (3DGS) relies on Structure from Motion (SfM), typically COLMAP, to estimate camera poses. COLMAP has  $\approx$100 parameters for feature extraction, matching, and incremental mapping. 3DGS pipelines rarely tune these parameters, and instead rely on default configurations or poses from the dataset/device when available. In this work, we introduce AutoCOLMAP, an agentic harness that automatically tunes COLMAP for each capture. The harness first diagnoses the capture by measuring image statistics and inspecting the capture's metadata. This diagnosis is then used to set an initial configuration and a search space. An LLM agent then explores this space, scoring each candidate configuration by training a short 3DGS run and evaluating it on held-out views. Empirically, on handheld mobile captures, \eg, ARKitScenes, ScanNet++, and MuSHRoom, AutoCOLMAP registers over 91\% of frames and yields the best rendering quality among all COLMAP baselines across five 3DGS-based backbones. The project website is at \url{https://evelinyin.github.io/AutoCOLMAP_web}
\end{abstract}

%% file: sec/1_intro.tex
\section{Introduction}
\label{sec:intro}

3D Gaussian Splatting (3DGS)~\cite{kerbl20233dgs} reconstructs a scene from a set of posed images for novel-view synthesis. These camera poses are typically estimated using Structure from Motion (SfM). A common SfM choice is COLMAP~\cite{schonberger2016sfm}. The quality of 3DGS is therefore highly dependent on the quality of these poses. When COLMAP fails to register a frame, that image provides no supervision to 3DGS. If the pose is inaccurate, then the supervision is inconsistent with the other views. 

Yet, 3DGS pipelines rarely investigate the impact of COLMAP. Most works~\cite{kerbl20233dgs,yu2024mipsplatting,kheradmand2024mcmc,wu20253dgut} estimate poses using the default COLMAP configuration script released with 3DGS, or fall back to device poses when available. 3DGS methods are then evaluated on the same set of poses, and whether COLMAP could be tuned to improve the poses is under-explored. One of the main challenges is that COLMAP has roughly 100 different hyperparameters (from the 3DGS perspective) that control feature extraction, matching, triangulation, and bundle adjustment. For a given capture, especially for non-expert practitioners, choosing the best hyperparameter configuration is a non-trivial task.

A natural direction is to automate this process by using hyperparameter optimization. However, black-box search over the full COLMAP configuration space is often ineffective. As shown in~\cref{fig:teaser}(b), TPE~\cite{bergstra2011tpe} over the full space often fails to produce a usable reconstruction within a few COLMAP runs, as each COLMAP run takes 0.3 to 8 hours. 

Recently, LLM agents have been shown to be capable of automating hyperparameter tuning~\cite{liu2025agenthpo,liu2024llambo,zhang2024mlcopilot}. Such agents can read the COLMAP documentation and propose hyperparameter configurations. This motivates us to study whether LLM agents can be used to tune COLMAP and to develop a practical system, \ie, a harness, for per-capture tuning. Here, a harness refers to the program around an LLM agent that determines what information the agent observes, which actions can be taken, and how its proposals are executed and scored. We focus on the common setting where each capture is a single recording from a single device, \eg, a handheld phone video.

We introduce AutoCOLMAP, an agentic harness that tunes COLMAP for each capture in two stages. First, AutoCOLMAP diagnoses the capture using image statistics, metadata, and a few runs of COLMAP with different configurations. This diagnosis is then mapped to an initial configuration and a search space of at most 14 parameters. Second, an LLM agent searches within this search space, scoring each proposed configuration by a short 3DGS run on held-out views. 
On handheld mobile captures from ARKitScenes, ScanNet++, and MuSHRoom, AutoCOLMAP registers over 91\% of frames and improves 3DGS PSNR over device poses by 0.6--3.5\,dB, while matching the curated poses on standard benchmarks. Notably, 
on ScanNet++, AutoCOLMAP poses improve PSNR by 3.2--3.5\,dB for 3DGS, 3DGS-MCMC, and 3DGUT, whereas switching backbones with the dataset poses yields gains of at most 0.84\,dB.

{\bf\noindent Our main contributions are as follows:} 
\begin{itemize}
    \item Contrary to practitioners' common instinct of trying out different 3DGS backbones, we find that improving the camera poses may matter more for rendering quality. We identify the tuning of the SfM configuration as an important factor in 3DGS. We formulate per-capture COLMAP tuning as a diagnose-then-tune framework, \ie, the capture is inspected before its configuration is tuned.
    \item We introduce AutoCOLMAP, an agentic harness that maps the capture diagnosis to an initial configuration and a small search space. An LLM agent then searches, scoring each proposal with a short 3DGS run on held-out views to return the best configuration.
    \item Extensive experiments on handheld captures, standard benchmarks, and synthetic scenes show that AutoCOLMAP improves both registration and rendering quality of existing 3DGS pipelines. Notably, AutoCOLMAP is especially beneficial for handheld mobile capture.
\end{itemize}

%% file: sec/2_rel.tex
\section{Related Work}
\label{sec:related_works}
\input{figs/pipeline}

\textbf{3D Gaussian Splatting~\cite{kerbl20233dgs}} represents scenes using multivariate Gaussians optimized from posed images. Subsequent methods improve anti-aliasing, scene structure, densification, camera support, and rendering efficiency~\cite{yu2024mipsplatting,lu2024scaffoldgs,ren2025octreegs,huang20242dgs,kheradmand2024mcmc,wu20253dgut,zhu2025sss}. These methods primarily study the scene representation and optimization techniques, whereas camera poses are commonly supplied by COLMAP~\cite{schonberger2016sfm} under a fixed configuration. 
Feed-forward Gaussian reconstruction methods likewise use posed images~\cite{xu2025depthsplat,charatan2024pixelsplat,chen2024mvsplat,zhang2024gslrm}, and pose-free approaches still depend on training data with poses or upstream geometry models~\cite{ye2025noposplat,smart2024splatt3r,jiang2025anysplat,wang2025vggt,fan2024instantsplat,fu2024cf3dgs}. In contrast, in this work we focus on improving the camera poses for 3DGS. 

\textbf{Structure from Motion (SfM)}
estimates camera poses and 3D scene geometry from images. Incremental SfM systems, such as Bundler~\cite{snavely2006photo}, VisualSFM~\cite{wu2013visualsfm}, and COLMAP~\cite{schonberger2016sfm}, build the reconstruction one image at a time and refine all cameras and points with bundle adjustment repeatedly. Global methods~\cite{wilson2014onedsfm,moulon2016openmvg,sweeney2015theia,pan2024glomap} estimate all camera poses simultaneously and then refine them with a single bundle adjustment. This makes them substantially faster than incremental approaches. Recent work integrates feed-forward reconstruction models into this pipeline~\cite{pan2026globalff}.
Learned approaches estimate geometry from images using data-driven models~\cite{wang2024vggsfm,wang2024dust3r,leroy2024mast3r,duisterhof2025mast3rsfm,brachmann2024ace0,wang2025vggt,pataki2025mpsfm}. These methods advance the estimation algorithms, while our focus is instead on tuning the hyperparameters of COLMAP, an existing and popular SfM system. COLMAP is widely used to provide camera poses for pipelines such as 3DGS~\cite{kerbl20233dgs} and Nerfstudio~\cite{tancik2023nerfstudio}. However, existing works typically either use the default COLMAP configuration or use device poses. Ideally, the COLMAP hyperparameters should be set based on the capture. We address this by developing a harness for an LLM agent to automatically tune the COLMAP parameters for downstream 3DGS reconstruction.

\textbf{Hyperparameter Tuning.} Conventional hyperparameter optimization methods, including Bayesian optimization~\cite{snoek2012practical}, TPE~\cite{bergstra2011tpe}, and SMAC~\cite{hutter2011smac}, guide search through trial objective values~\cite{falkner2018bohb}. LLM-based optimization methods instead leverage task descriptions, prior knowledge, or execution logs to guide search~\cite{yang2024opro,liu2024llambo,liu2025agenthpo,zhang2023llmhpo}. Recently, tool-calling agents extend such reasoning to software and ML workflows~\cite{yao2023react,jiang2025aide,yang2024sweagent,huang2024mlagentbench}.
Building on these ideas, our agent adapts SfM configurations to each capture. It first diagnoses the capture to narrow down the parameter search space. Next, the agent iteratively updates COLMAP configurations based on the experimental results from the 3DGS reconstruction until a fixed trial budget is reached.

%% file: figs/pipeline.tex
\begin{figure*}[t]
  \centering
  \includegraphics[width=\linewidth]{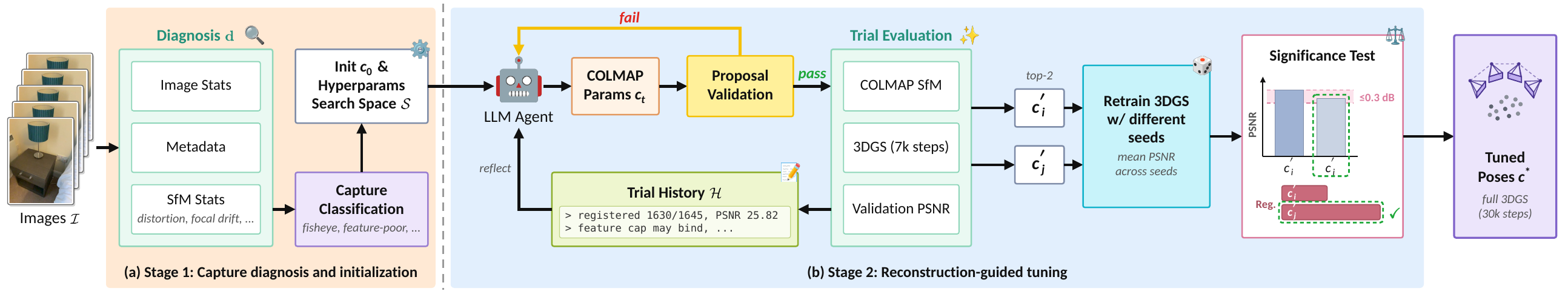}
  \vspace{-0.55cm}
  \caption{\textbf{Overview of AutoCOLMAP.} 
  \textbf{(a) Stage 1: Capture diagnosis and initialization.} AutoCOLMAP diagnoses the input images $\mathcal{I}$ based on image statistics, capture metadata, and SfM statistics from short probe runs, forming the diagnosis $\mathbf{d}$. Based on $\mathbf{d}$, AutoCOLMAP classifies the input images into a set of capture attributes. It then uses these attributes to set the initial configuration $c_0$ and construct the capture-dependent search space $\mathcal{S}$.
  \textbf{(b) Stage 2: Reconstruction-guided tuning.} Starting from $c_0$, the LLM agent reflects on the trial history $\mathcal{H}$ and proposes a configuration $c_t$ that changes one or two hyperparameters within $\mathcal{S}$. A proposal that fails validation is returned to the agent. A valid proposal is scored by running COLMAP, training 3DGS for 7k steps, and measuring validation PSNR. After at most six trials, the top two configurations $c_i', c_j'$ are retrained with a second seed and compared by mean validation PSNR. Differences within 0.3\,dB are treated as ties and broken by camera registration count. The poses of the selected configuration $c^\star$ are used for the final 30k-step 3DGS training.}
  \label{fig:pipeline}
  \vspace{-0.3cm}
\end{figure*}

%% file: sec/3_methods.tex
\section{Method}
\label{sec:method}

Given a set of images $\mathcal{I}$ and their capture metadata $\mathcal{M}$, our proposed AutoCOLMAP tunes COLMAP configurations to improve downstream 3DGS reconstruction.
AutoCOLMAP operates in two stages. First, it diagnoses the capture using image statistics, capture metadata, and a few SfM runs. These diagnostic measurements are used to propose an initial hyperparameter configuration $c_0$ and a capture-specific hyperparameter search space $\mathcal{S}$. For example, blurry captures with few SIFT keypoints per image would benefit from tuning the SIFT keypoint detection threshold.
Second, starting from $c_0$, an LLM agent uses the experiment trial logs to iteratively propose and evaluate hyperparameter configurations within $\mathcal{S}$. Each trial estimates camera poses with COLMAP and then trains the 3DGS backbone to score the resulting reconstruction via PSNR on held-out validation frames. This feedback guides subsequent proposals and the selection of the final COLMAP configuration. An overview of AutoCOLMAP is shown in~\cref{fig:pipeline} and summarized in~\algref{alg:autocolmap}. Implementation details of AutoCOLMAP are in the Appendix.

\subsection{Stage 1: Capture diagnosis and initialization}
\label{sec:diagnosis}
In the first stage, AutoCOLMAP diagnoses the input capture to determine an initial configuration $c_0$ and a capture-specific search space $\mathcal{S}$ that is a subset of the full COLMAP hyperparameter space.

\input{tabs/algorithm}
\textbf{Diagnosis.} To characterize a capture, the harness collects diagnostic measurements $\mathbf{d}$ %
from three sources:
    \algSone{\textsc{ImageStats}} ($\mathbf{d}_{\text{img}})$. We measure the sharpness and brightness of the image frames. In grayscale, let $I_k(\mathbf{p})$ denote the intensity of frame $k$ at pixel $\mathbf{p} \in \Omega$, where $\Omega$ denotes the set of all pixels in an image.
    We quantify the sharpness of frame $k$ by the variance of its Laplacian, \ie,
    \bea
        v_k = \frac{1}{|\Omega|} \sum_{\mathbf{p} \in \Omega} \big( \Delta I_k(\mathbf{p}) - \mu_k \big)^2,
        \label{eq:sharpness}
    \eea
    where $\Delta I_k$ denotes the discrete Laplacian of $I_k$ and $\mu_k$ is its mean over $\Omega$. A low $v_k$ corresponds to a blurry frame.
    We record summary statistics of $v_k$ and the fraction of frames whose sharpness is below half the median, \ie, $\frac{1}{K} \sum_{k=1}^K \mathbf{1}\{v_k < 0.5 \cdot \text{median}(v_1, \dots, v_K)\}$. A high fraction indicates that a subset of frames is blurrier than the rest. %
    For brightness, we record the mean and standard deviation of intensity across the frames. %

    \algSone{\textsc{Metadata}} ($\mathbf{d}_{\text{meta}}$). 
    The harness reads the images' EXIF tags, including the device model, focal length, and capture timestamp. From the timestamps, we detect and flag large jumps between consecutive frames. To test whether the frames form an ordered sequence, we check whether consecutive frames are more visually similar than random pairs, comparing adjacent pairs against random pairs on downsampled grayscale thumbnails. If a calibration file is provided, we record its camera model and the distortion parameters. Finally, we check whether a per-frame device trajectory is available.

    \algSone{\textsc{ProbeSfM}} ($\mathbf{d}_{\text{sfm}}$). Beyond image statistics and metadata information, the harness could also benefit from geometric cues. We obtain geometric cues by running a few quick COLMAP reconstructions on a subset of the frames $\mathcal{I}_{\text{s}} \subset \mathcal{I}$. The runs differ in their choice of camera intrinsics:
    \begin{itemize}
      \item Run~(i) reconstructs $\mathcal{I}_{\text{s}}$ with COLMAP's default camera model to estimate the focal length and radial distortion. %
      \item Run~(ii) initializes the intrinsics from the provided calibration and refines them with bundle adjustment. If no calibration is provided, this step is skipped.
      \item Run~(iii) tests for an off-center principal point by repeating the incremental reconstruction of run~(i) with principal-point refinement enabled. %
    \end{itemize}
    We also record the native image resolution and the median number of SIFT keypoints per image under COLMAP's default extraction settings. 

\textbf{Capture classification} (\algSone{\textsc{Classify}}). Given the diagnostics $\mathbf{d}$ collected above, the harness then maps them into a profile $\kappa = \textsc{Classify}(\mathbf{d})$. This profile is passed to the agent as a single line of text in its prompt. In more detail, the profile is represented in a key-value format (structured text) consisting of four attributes:

(a) \emph{Lens type} $\in$ \{calibrated sequence, OpenCV-calibrated, fisheye, undistorted pinhole, radial\}, which determines the camera projection and distortion model from the metadata $\mathbf{d}_{\text{meta}}$ and probe run~(i). For example, a capture with pinhole metadata is labeled \emph{undistorted pinhole} if probe run~(i) estimates minimal radial distortion.

(b) \emph{Capture topology} $\in$ \{handheld video, forward-facing, object-centric, handheld stills\}, which characterizes the camera trajectory and viewing coverage. For example, a capture is labeled \emph{forward-facing} if the angular spread of its viewing directions in run~(i) is below $30^\circ$.

(c) \emph{Calibration reliability} $\in$ \{reliable, unreliable\}, which checks whether the provided camera intrinsics can be trusted. It is marked \emph{reliable} if the focal length refined in probe run~(ii) stays within $2\%$ of the provided value.

(d) \emph{Scene flags} $\subseteq$ \{feature-poor, initialization failure, principal-point offset, focal instability, temporal gaps, blur, low registration\}, where multiple flags can hold at the same time to mark specific failure risks. For example, a capture is flagged as \emph{feature-poor} if the median number of keypoints per probe image falls below $3000$.

\textbf{Initial configuration $c_0$ and search space $\mathcal{S}$} (\algSone{\textsc{Initialize}}).
Given the four attributes in the profile $\kappa$, the harness initializes the starting configuration $c_0$ and defines a search space $\mathcal{S}$ for Stage~2. To construct $c_0$, the harness starts from COLMAP's default configuration in the documentation and modifies the parameters based on $\kappa$. For example, the camera model is configured according to the \emph{lens type}. Similarly, the search space $\gS$ is also constructed by analyzing $\kappa$, \eg, if the capture is flagged as \emph{feature-poor}, the SIFT keypoint detection threshold is added to $\mathcal{S}$ as a tunable parameter. Finally, the harness generates a text description $g$ explaining the parameters in $\mathcal{S}$ to guide the LLM agent in Stage~2.

\subsection{Stage 2: Reconstruction-guided tuning}
\label{sec:tuning}
\providecommand{\ours}{\textsc{Ours}}
\providecommand{\cmark}{\checkmark}
\providecommand{\xmark}{$\times$}
\input{tabs/main_exp}

With $c_0$ and $\mathcal{S}$ from Stage~1, AutoCOLMAP iteratively searches for the COLMAP hyperparameter configuration that maximizes downstream rendering quality. The LLM agent is given a fixed trial budget. In each trial, the agent conducts a short training run on the vanilla 3DGS. The experimental results are used to decide the COLMAP configuration for the next trial.

Given a budget of $T$ trials, trial $t \in \{0, \dots, T{-}1\}$ evaluates a configuration $c_t \in \mathcal{S}$. The first trial evaluates $c_0$ directly. For $t > 0$, the agent proposes $c_t$ conditioned on the Stage~1 outputs, \ie, the diagnostic measurements $\mathbf{d}$, the capture profile $\kappa$, the guidance $g$, and the search space $\mathcal{S}$, together with the history $\mathcal{H}$ of previous trials, its reflection $r$ on the latest trial, and the number of remaining trials $T{-}t$. Running COLMAP with $c_t$ yields a reconstruction $\mathcal{R}_t$, \ie, camera poses, intrinsics, and a sparse point cloud, which is scored using PSNR on the validation set.

\textbf{Trial evaluation} (\algStwo{\textsc{COLMAP}}, \algStwo{\textsc{3DGS}}, \algStwo{\textsc{PSNR}}). To score a candidate configuration $c_t$, the harness runs the full COLMAP pipeline on $\mathcal{I}$ and trains the 3DGS backbone for 7k steps on the resulting reconstruction $\mathcal{R}_t$. A held-out set of validation frames $\mathcal{V} \subset \mathcal{I}$ is used to compute the PSNR of the 3DGS renderings, which serves as the trial score $s_t$.
If COLMAP fails to register a validation frame, we render it from the pose of the nearest registered frame based on the timestamps of the image frames. This prevents the agent from cheating by proposing configurations that register only the easy frames.
In addition to PSNR, we also record SfM statistics and failure signals $\mathbf{m}_t$, \eg, the number of registered frames $N_{\text{reg}}$, as part of the history.

\textbf{Proposals} (\algLLM{Reflect}, \algLLM{Propose}). From the experimental results, the agent proposes new hyperparameter configurations $c_t$. The LLM reviews the outcome of the latest trial and writes a reflection $r$ of at most three sentences stating whether its prior hypothesis held, which metric supports that conclusion, and how the finding informs the next step. The agent is instructed to modify one or two parameters of the best configuration found so far, \ie, the top trial in $\mathcal{H}$ ranked by $s_t$, and to state a hypothesis $h_t$ about the expected effect. This proposal is conditioned on $r$, $\mathbf{d}$, $\kappa$, $g$, $\mathcal{S}$, the remaining budget $T{-}t$, and the full trial history $\mathcal{H}$, where each completed trial stores $\big(c_t, h_t, s_t, \text{\algStwo{\textsc{Complete}}}(\mathcal{R}_t), \mathbf{m}_t\big)$.

\textbf{Proposal validation} (\algStwo{\textsc{Valid}}, \algLLM{Revise}). Before running COLMAP, a validator checks whether the proposed configuration $c_t$ is valid. It rejects any proposal that has an incorrect JSON format, changes parameters not in $\mathcal{S}$, or duplicates a previous trial in $\mathcal{H}$. When a proposal is rejected, the validator returns an error message $e$, and the agent may revise the proposal once, with a separate single retry for malformed JSON. If the revised proposal fails for a second time, the trial counts toward the budget without running COLMAP, and the rejected proposal is recorded in $\mathcal{H}$ with its errors so that the agent can avoid repeating it.

\input{figs/qual_handheld}

\textbf{Significance validation} (\algStwo{\textsc{SelectTop2}}). 
Once the trial budget is exhausted, the harness selects the two most promising configurations for a final significance validation. Let $\mathcal{C}_2 = \{c_i, c_j\}$ be the top two configurations in $\mathcal{H}$. 
We retrain both configurations with a second random seed, as the short 3DGS runs may be sensitive to the random seed. The final configuration is selected as:
\bea
  c^\star =
  \begin{cases}
    \arg\max_{c \in \mathcal{C}_2} \bar{s}(c), & \text{if } |\bar{s}(c_i) - \bar{s}(c_j)| > \delta, \\
    \arg\max_{c \in \mathcal{C}_2} N_{\text{reg}}(c), & \text{otherwise},
  \end{cases}
  \label{eq:selection}
\eea
where $\bar{s}(c)$ is the validation PSNR of $c$ averaged over the two seeds, $N_{\text{reg}}(c)$ is its number of registered frames, and $\delta = 0.3$\,dB. In other words, PSNR differences within $\delta$ are treated as ties and broken by registration count. %
 The camera poses of $c^\star$ are then used for the final 30k-step 3DGS training to produce the final model.

\input{tabs/common_bench}
\input{figs/qual_common}

%% file: tabs/algorithm.tex
\makeatletter
\renewcommand\fs@ruled{\def\@fs@cfont{\bfseries}\let\@fs@capt\floatc@ruled
  \def\@fs@pre{{\color{black}\hrule height.8pt depth0pt}\kern2pt}%
  \def\@fs@post{\kern2pt{\color{black}\hrule}\relax\kern-0.4cm}%
  \def\@fs@mid{\kern2pt{\color{black}\hrule}\kern2pt}%
  \let\@fs@iftopcapt\iftrue}
\makeatother

\begin{algorithm}[t]
\small
  \color{black}
  \caption{\textbf{AutoCOLMAP.} \algSone{Stage~1} diagnoses the capture to set $c_0$ and $\mathcal{S}$; \algStwo{Stage~2} lets an \algLLM{LLM Agent} tune COLMAP. %
  }
  \label{alg:autocolmap}
  \small
  \begin{algorithmic}[1]
    \REQUIRE Images $\mathcal{I}$ with validation frames $\mathcal{V} \subset \mathcal{I}$, capture metadata $\mathcal{M}$, maximum trial budget $T{=}6$, wall-clock limit $W$
    \STATE \textbf{// Stage 1: Capture diagnosis and initialization}
    \STATE $\mathbf{d}_{\text{img}} \gets$ \algSone{\textsc{ImageStats}}$(\mathcal{I})$
    \STATE $\mathbf{d}_{\text{meta}} \gets$ \algSone{\textsc{Metadata}}$(\mathcal{I}, \mathcal{M})$
    \STATE $\mathbf{d}_{\text{sfm}} \gets$ \algSone{\textsc{ProbeSfM}}$(\mathcal{I}_{\text{s}}, \mathcal{M})$
    \STATE $\mathbf{d} \gets (\mathbf{d}_{\text{img}}, \mathbf{d}_{\text{meta}}, \mathbf{d}_{\text{sfm}})$; \; $\kappa \gets$ \algSone{\textsc{Classify}}$(\mathbf{d})$
    \STATE $(c_0, \mathcal{S}, g) \gets$ \algSone{\textsc{Initialize}}$(\kappa)$
    \STATE \textbf{// Stage 2: Reconstruction-guided tuning}
    \STATE $\mathcal{H} \gets \emptyset$, \; $r \gets \emptyset$, \; $h_0 \gets \emptyset$ \hfill $\triangleright$ Initialize history to be empty
    \FOR{$t = 0$ \TO $T-1$}
      \STATE \textbf{if} elapsed time $> W$ \textbf{then break}
      \IF{$t > 0$}
        \STATE $r \gets$ \algLLM{Reflect}$(\mathcal{H}, r)$
        \STATE $(c_t, h_t) \gets$ \algLLM{Propose}$(\mathbf{d}, \kappa, g, \mathcal{S}, \mathcal{H}, r, T{-}t)$
        \STATE $e \gets$ \algStwo{\textsc{Valid}}$(c_t, \mathcal{S}, \mathcal{H})$ \hfill $\triangleright$ $e = \emptyset$ if valid
        \IF{$e \neq \emptyset$}
          \STATE $(c_t, h_t) \gets$ \algLLM{Revise}$(c_t, h_t, e)$ 
          \IF{\algStwo{\textsc{Valid}}$(c_t, \mathcal{S}, \mathcal{H}) \neq \emptyset$}
            \STATE \textbf{continue} \hfill $\triangleright$ trial still counts toward $T$
          \ENDIF
        \ENDIF
      \ENDIF
      \STATE $\mathcal{R}_t, \rvm_t \gets$ \algStwo{\textsc{COLMAP}}$(\mathcal{I}, c_t)$  \hfill $\triangleright$ COLMAP reconstruction
      \STATE $s_t \gets$ \algStwo{\textsc{PSNR}}$_{\mathcal{V}}\big($\algStwo{\textsc{3DGS}}$_{7k}(\mathcal{R}_t)\big)$
      \STATE $\mathcal{H} \gets \mathcal{H} \cup \big\{\big(c_t, h_t, s_t, \text{\algStwo{\textsc{Complete}}}(\mathcal{R}_t), \mathbf{m}_t\big)\big\}$
    \ENDFOR
    \STATE $c^\star \gets$ \algStwo{\textsc{SelectTop2}}$(\mathcal{H})$
    \RETURN $c^\star$ %
  \end{algorithmic}
\end{algorithm}

%% file: tabs/main_exp.tex
\newcommand{\dlt}[1]{\,{\scriptsize\textcolor{gray}{(#1)}}}
\definecolor{bestblue}{RGB}{140,180,230}
\definecolor{secondblue}{RGB}{214,230,250}
\newcommand{\best}[1]{\cellcolor{bestblue}#1}
\newcommand{\second}[1]{\cellcolor{secondblue}#1}
\begin{table*}[t]
  \centering
  \caption{\textbf{Room-scale handheld mobile-device captures.} Rendering quality per backbone and input poses, evaluated at the input poses without test-time pose alignment. Gray: difference to Dataset poses with the same backbone. Reg.\ is the camera registration rate (\%), which is not applicable (--) to Dataset poses. A failed scene (registration or training failure) is scored PSNR $=0$, SSIM $=0$, LPIPS $=1$.} %
  \vspace{-0.15cm}
  \label{tab:iphone}
  \small
  \setlength{\tabcolsep}{2pt}
  \resizebox{\textwidth}{!}{%
  \begin{tabular}{ll llll llll llll}
    \toprule
    & & \multicolumn{4}{c}{ARKitScenes~\cite{baruch2021arkitscenes}} & \multicolumn{4}{c}{ScanNet++ (iPhone)~\cite{yeshwanth2023scannetpp}} & \multicolumn{4}{c}{MuSHRoom (iPhone)~\cite{ren2024mushroom}} \\
    \cmidrule(lr){3-6}\cmidrule(lr){7-10}\cmidrule(lr){11-14}
    Backbone & Input poses
      & PSNR$\uparrow$ & SSIM$\uparrow$ & LPIPS$\downarrow$ & Reg.$\uparrow$
      & PSNR$\uparrow$ & SSIM$\uparrow$ & LPIPS$\downarrow$ & Reg.$\uparrow$
      & PSNR$\uparrow$ & SSIM$\uparrow$ & LPIPS$\downarrow$ & Reg.$\uparrow$ \\
    \midrule
    \multirow{5}{*}{3DGS~\cite{kerbl20233dgs}}
      & Dataset poses    & 21.97 & 0.812 & 0.466 & -- & 22.68 & 0.876 & 0.406 & -- & \second{23.02} & \second{0.802} & \second{0.341} & -- \\
      & COLMAP-3DGS      & 13.85\dlt{-8.11} & 0.527\dlt{-0.284} & 0.647\dlt{+0.181} & 42.9 & 2.59\dlt{-20.09} & 0.165\dlt{-0.711} & 0.912\dlt{+0.506} & 1.5 & 14.90\dlt{-8.13} & 0.542\dlt{-0.260} & 0.565\dlt{+0.224} & 65.4 \\
      & COLMAP-Doc       & \second{22.37\dlt{+0.40}} & \second{0.823\dlt{+0.011}} & \second{0.432\dlt{-0.034}} & \second{77.5} & \second{25.67\dlt{+2.99}} & \second{0.918\dlt{+0.043}} & \second{0.346\dlt{-0.060}} & \second{96.8} & 20.32\dlt{-2.70} & 0.739\dlt{-0.063} & 0.415\dlt{+0.074} & \second{87.0} \\
      & COLMAP-TPE       & 12.75\dlt{-9.21} & 0.582\dlt{-0.230} & 0.672\dlt{+0.205} & 31.3 & 9.57\dlt{-13.11} & 0.417\dlt{-0.459} & 0.727\dlt{+0.322} & 33.4 & 11.84\dlt{-11.18} & 0.458\dlt{-0.344} & 0.657\dlt{+0.316} & 18.0 \\
      & \ours            & \best{24.61\dlt{+2.65}} & \best{0.868\dlt{+0.057}} & \best{0.392\dlt{-0.074}} & \best{91.6} & \best{26.17\dlt{+3.50}} & \best{0.924\dlt{+0.048}} & \best{0.340\dlt{-0.066}} & \best{98.8} & \best{23.59\dlt{+0.57}} & \best{0.819\dlt{+0.018}} & \best{0.326\dlt{-0.015}} & \best{98.1} \\
    \midrule
    \multirow{5}{*}{3DGS-MCMC~\cite{kheradmand2024mcmc}}
      & Dataset poses    & \second{25.38} & \second{0.847} & 0.406 & -- & 23.52 & 0.883 & 0.387 & -- & \second{24.28} & \second{0.823} & \second{0.312} & -- \\
      & COLMAP-3DGS      & 14.96\dlt{-10.43} & 0.546\dlt{-0.300} & 0.634\dlt{+0.228} & 42.9 & 2.72\dlt{-20.81} & 0.169\dlt{-0.714} & 0.910\dlt{+0.523} & 1.5 & 15.85\dlt{-8.43} & 0.559\dlt{-0.264} & 0.539\dlt{+0.227} & 65.4 \\
      & COLMAP-Doc       & 24.33\dlt{-1.06} & \second{0.847\dlt{+0.000}} & \second{0.403\dlt{-0.002}} & \second{77.5} & \second{26.43\dlt{+2.91}} & \second{0.926\dlt{+0.043}} & \second{0.332\dlt{-0.055}} & \second{96.8} & 21.16\dlt{-3.12} & 0.755\dlt{-0.068} & 0.393\dlt{+0.081} & \second{87.0} \\
      & COLMAP-TPE       & 12.95\dlt{-12.44} & 0.587\dlt{-0.260} & 0.669\dlt{+0.264} & 31.3 & 9.90\dlt{-13.62} & 0.418\dlt{-0.465} & 0.724\dlt{+0.337} & 33.4 & 12.29\dlt{-11.99} & 0.468\dlt{-0.355} & 0.648\dlt{+0.336} & 18.0 \\
      & \ours            & \best{26.76\dlt{+1.37}} & \best{0.886\dlt{+0.039}} & \best{0.360\dlt{-0.046}} & \best{91.6} & \best{26.92\dlt{+3.40}} & \best{0.931\dlt{+0.048}} & \best{0.327\dlt{-0.060}} & \best{98.8} & \best{24.74\dlt{+0.46}} & \best{0.839\dlt{+0.015}} & \best{0.301\dlt{-0.011}} & \best{98.1} \\
    \midrule
    \multirow{5}{*}{3DGUT~\cite{wu20253dgut}}
      & Dataset poses    & \second{25.15} & \second{0.847} & 0.409 & -- & 23.25 & 0.882 & 0.392 & -- & \second{24.04} & \second{0.821} & \second{0.317} & -- \\
      & COLMAP-3DGS      & 14.76\dlt{-10.40} & 0.529\dlt{-0.317} & 0.635\dlt{+0.226} & 42.9 & 2.70\dlt{-20.55} & 0.168\dlt{-0.714} & 0.911\dlt{+0.519} & 1.5 & 15.72\dlt{-8.32} & 0.558\dlt{-0.263} & 0.542\dlt{+0.225} & 65.4 \\
      & COLMAP-Doc       & 24.06\dlt{-1.09} & 0.838\dlt{-0.009} & \second{0.408\dlt{-0.001}} & \second{77.5} & \second{26.03\dlt{+2.77}} & \second{0.925\dlt{+0.042}} & \second{0.337\dlt{-0.055}} & \second{96.8} & 21.17\dlt{-2.87} &0.756\dlt{-0.065} & 0.394\dlt{+0.077} & \second{87.0} \\
      & COLMAP-TPE       & 13.27\dlt{-11.88} & 0.586\dlt{-0.260} & 0.666\dlt{+0.257} & 31.3 & 9.80\dlt{-13.45} & 0.418\dlt{-0.464} & 0.725\dlt{+0.334} & 33.4 & 12.21\dlt{-11.83} & 0.461\dlt{-0.360} & 0.653\dlt{+0.336} & 18.0 \\
      & \ours            & \best{26.71\dlt{+1.56}} & \best{0.887\dlt{+0.041}} & \best{0.359\dlt{-0.050}} & \best{91.6} & \best{26.47\dlt{+3.22}} & \best{0.930\dlt{+0.047}} & \best{0.332\dlt{-0.060}} & \best{98.8} & \best{24.54\dlt{+0.50}} & \best{0.836\dlt{+0.016}} & \best{0.305\dlt{-0.012}} & \best{98.1} \\
    \midrule
    \multirow{5}{*}{SSS~\cite{zhu2025sss}}
      & Dataset poses    & \second{25.52} & \second{0.856} & \second{0.420} & -- & 18.33 & 0.825 & 0.478 & -- & \best{21.50} & \best{0.758} & \best{0.379} & -- \\
      & COLMAP-3DGS      & 15.98\dlt{-9.54} & 0.554\dlt{-0.303} & 0.628\dlt{+0.207} & 42.9 & 2.68\dlt{-15.65} & 0.167\dlt{-0.658} & 0.910\dlt{+0.432} & 1.5 & 13.12\dlt{-8.37} & 0.473\dlt{-0.284} & 0.612\dlt{+0.234} & 65.4 \\
      & COLMAP-Doc       & 22.74\dlt{-2.77} & 0.733\dlt{-0.124} & 0.466\dlt{+0.046} & \second{77.5} & \second{24.69\dlt{+6.36}} & \best{0.914\dlt{+0.089}} & \best{0.353\dlt{-0.125}} & \second{96.8} & 18.77\dlt{-2.73} & 0.671\dlt{-0.087} & 0.470\dlt{+0.091} & \second{87.0} \\
      & COLMAP-TPE       & 7.25\dlt{-18.26} & 0.343\dlt{-0.513} & 0.821\dlt{+0.400} & 31.3 & 4.80\dlt{-13.53} & 0.200\dlt{-0.625} & 0.872\dlt{+0.394} & 33.4 & 9.58\dlt{-11.91} & 0.356\dlt{-0.402} & 0.734\dlt{+0.355} & 18.0 \\
      & \ours            & \best{26.93\dlt{+1.41}} & \best{0.882\dlt{+0.026}} & \best{0.382\dlt{-0.038}} & \best{91.6} & \best{24.74\dlt{+6.41}} & \best{0.914\dlt{+0.089}} & \second{0.355\dlt{-0.122}} & \best{98.8} & \second{20.26\dlt{-1.24}} & \second{0.707\dlt{-0.051}} & \second{0.412\dlt{+0.033}} & \best{98.1} \\
    \midrule
    \multirow{5}{*}{DepthSplat~\cite{xu2025depthsplat}}
      & Dataset poses    & \second{22.33} & \second{0.821} & \second{0.343} & -- & 22.44 & 0.884 & 0.326 & -- & \best{16.81} & \best{0.671} & \best{0.359} & -- \\
      & COLMAP-3DGS      & 12.91\dlt{-9.42} & 0.519\dlt{-0.302} & 0.617\dlt{+0.274} & 42.9 & 2.84\dlt{-19.60} & 0.178\dlt{-0.706} & 0.905\dlt{+0.578} & 1.5 & 11.37\dlt{-5.44} & 0.463\dlt{-0.208} & 0.565\dlt{+0.207} & 65.4 \\
      & COLMAP-Doc       & 20.33\dlt{-1.99} & 0.794\dlt{-0.027} & 0.390\dlt{+0.048} & \second{77.5} & \second{23.17\dlt{+0.73}} & \second{0.899\dlt{+0.015}} & \second{0.314\dlt{-0.012}} & \second{96.8} & 15.76\dlt{-1.05} & 0.633\dlt{-0.038} & 0.403\dlt{+0.044} & \second{87.0} \\
      & COLMAP-TPE       & 11.74\dlt{-10.58} & 0.550\dlt{-0.271} & 0.654\dlt{+0.311} & 31.3 & 8.04\dlt{-14.40} & 0.370\dlt{-0.514} & 0.730\dlt{+0.404} & 33.4 & 11.01\dlt{-5.80} & 0.462\dlt{-0.209} & 0.651\dlt{+0.292} & 18.0 \\
      & \ours            & \best{22.61\dlt{+0.28}} & \best{0.846\dlt{+0.024}} & \best{0.336\dlt{-0.007}} & \best{91.6} & \best{23.79\dlt{+1.35}} & \best{0.910\dlt{+0.026}} & \best{0.306\dlt{-0.021}} & \best{98.8} & \second{16.72\dlt{-0.09}} & \second{0.670\dlt{+0.000}} & \second{0.361\dlt{+0.003}} & \best{98.1} \\
  \bottomrule
  \end{tabular}}
    \vspace{-0.18cm}
\end{table*}

%% file: figs/qual_handheld.tex
\ifdefined\qualimg\else\input{figs/qual_macros}\fi

\begin{figure*}[t]
  \centering
  \setlength{\qualW}{\dimexpr(\linewidth-\qualLab-5\qualGap)/6\relax}
  \vbox{\offinterlineskip
    \hbox{\hspace{\qualLab}%
          \qualhead{GT}\hspace{\qualGap}\qualhead{Dataset poses}\hspace{\qualGap}\qualhead{COLMAP-3DGS}\hspace{\qualGap}%
          \qualhead{COLMAP-Doc}\hspace{\qualGap}\qualhead{COLMAP-TPE}\hspace{\qualGap}\qualhead{AutoCOLMAP}}
    \vspace{1mm}
    \qualrow{ARKitScenes}{\def\qualtrim{0 240 0 120}%
      \qualimg{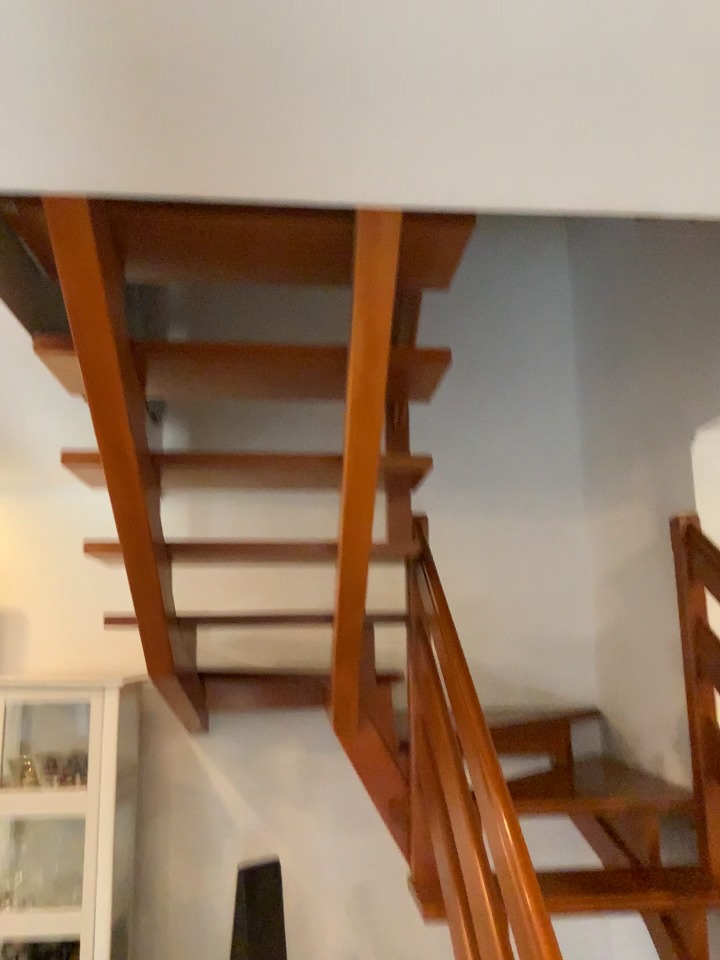}{}\hspace{\qualGap}%
      \qualimg{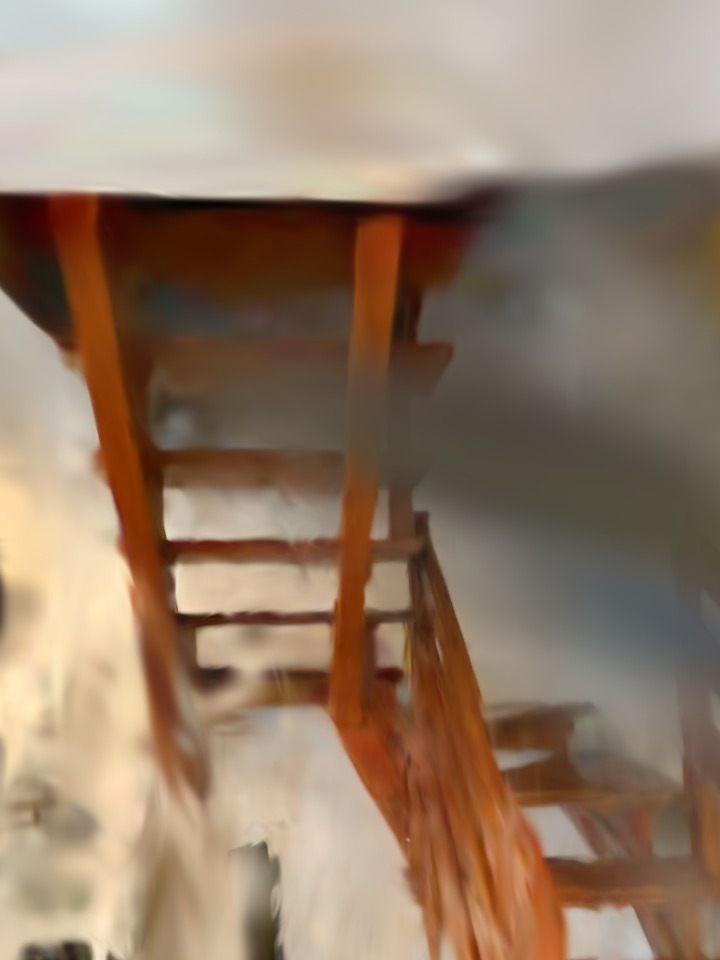}{16.52}\hspace{\qualGap}%
      \qualimg{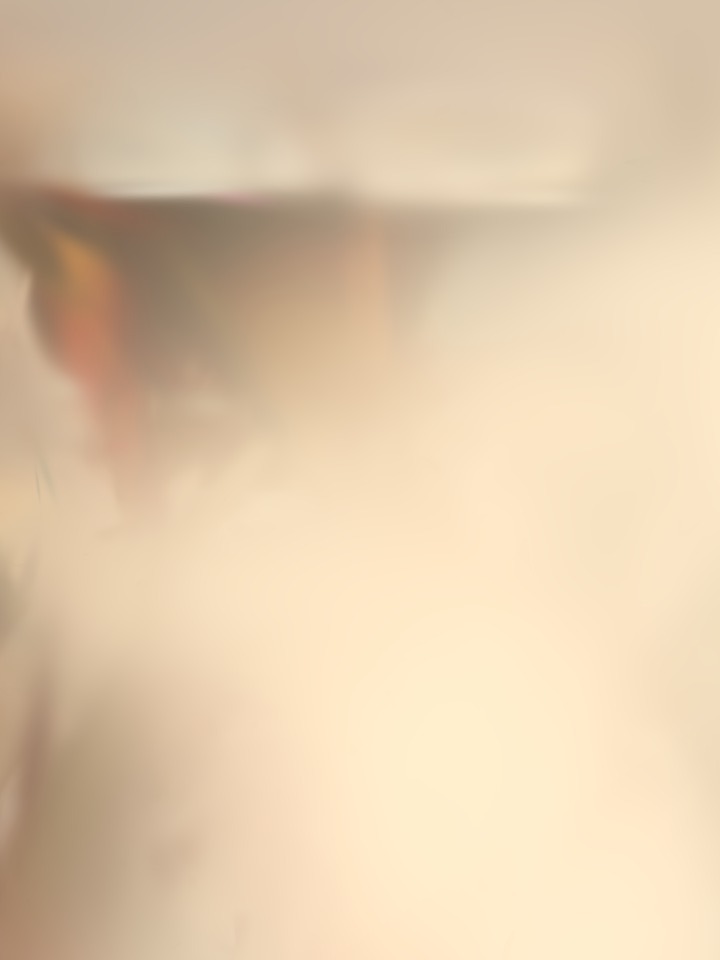}{8.55}\hspace{\qualGap}%
      \qualimg{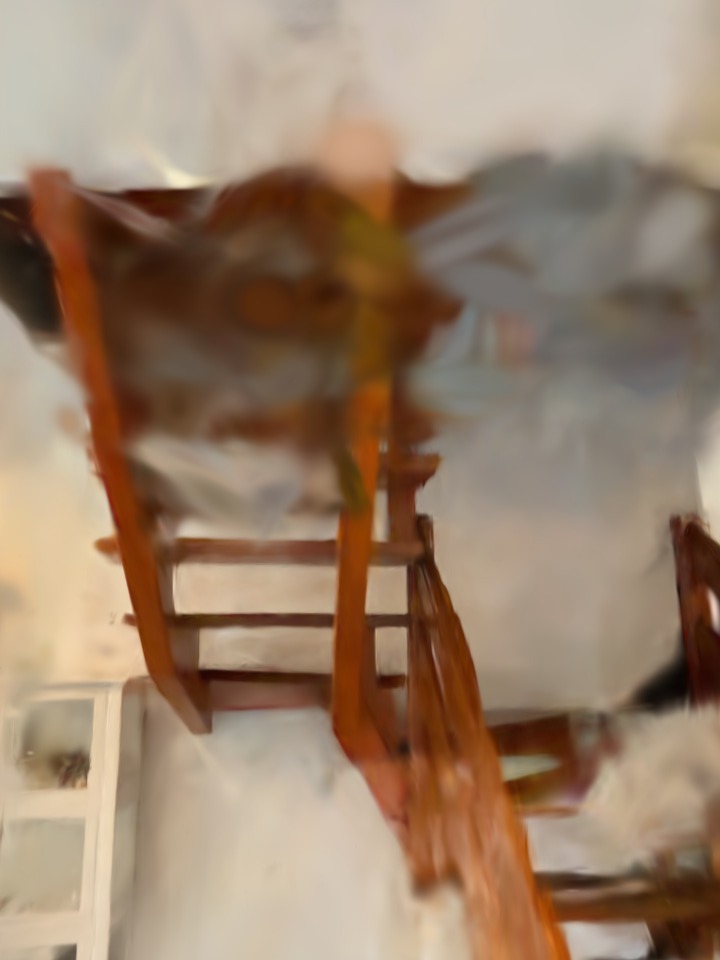}{16.76}\hspace{\qualGap}%
      \qualfail{0.833\qualW}\hspace{\qualGap}%
      \qualimg[qualblue]{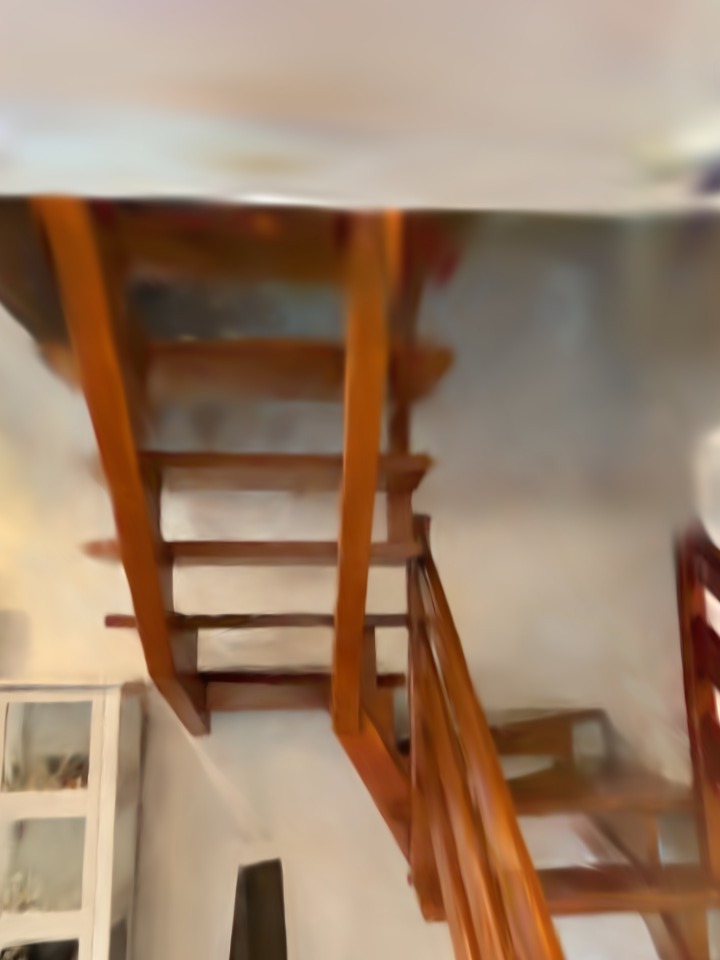}{23.80}}
    \vspace{\qualGap}
    \qualrow{ScanNet++}{%
      \qualimg{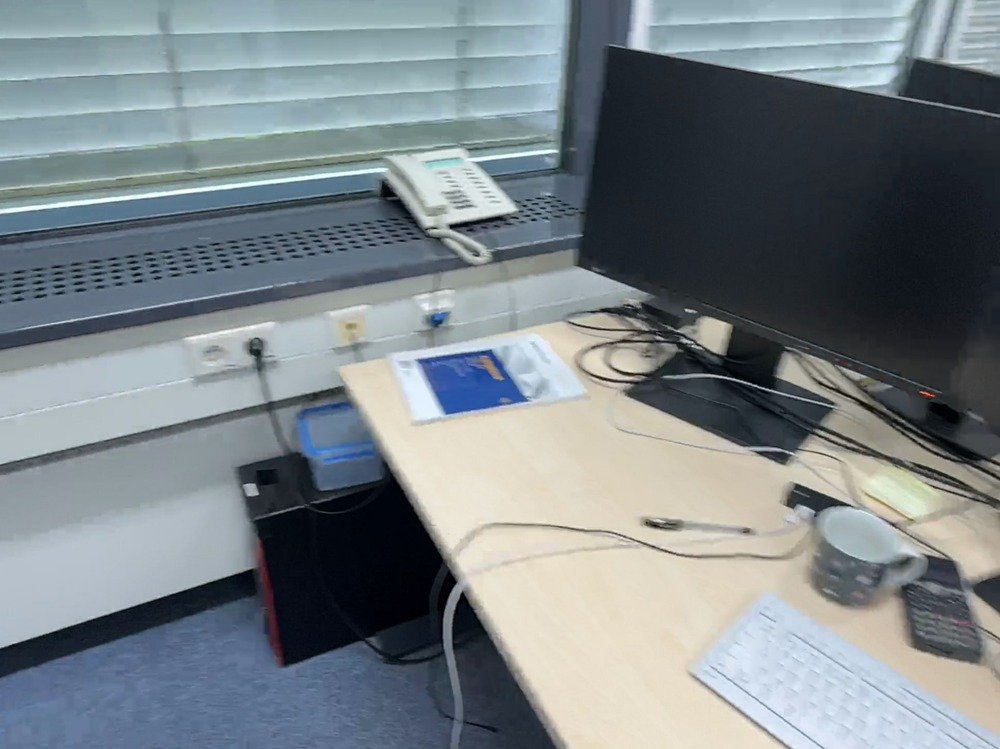}{}\hspace{\qualGap}%
      \qualimg{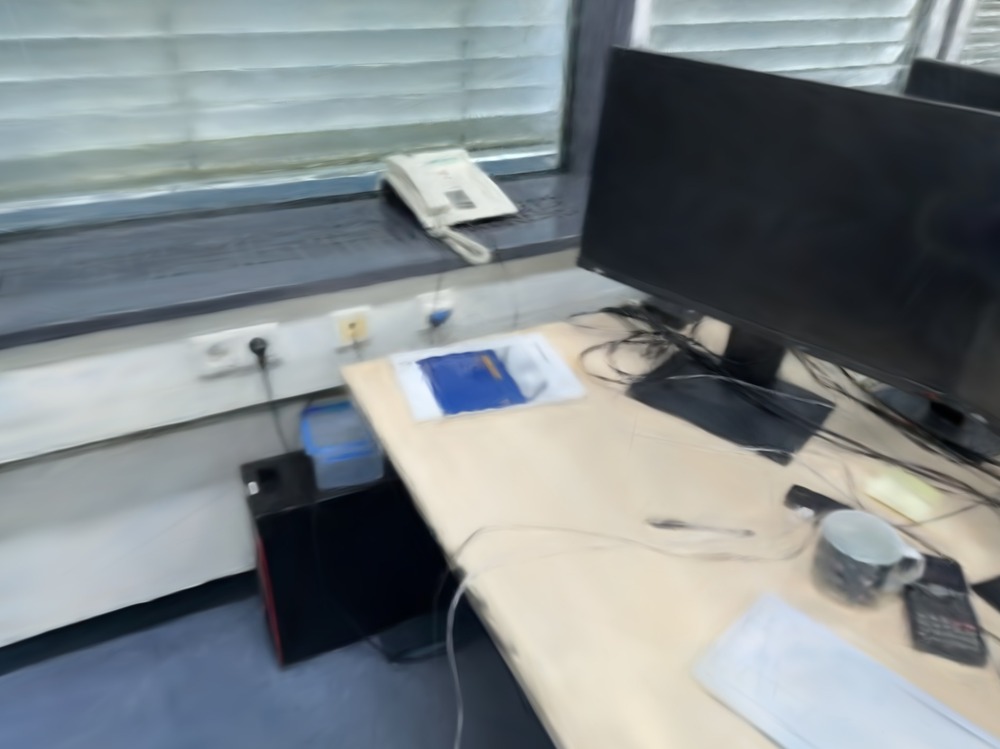}{24.87}\hspace{\qualGap}%
      \qualfail{0.749\qualW}\hspace{\qualGap}%
      \qualimg{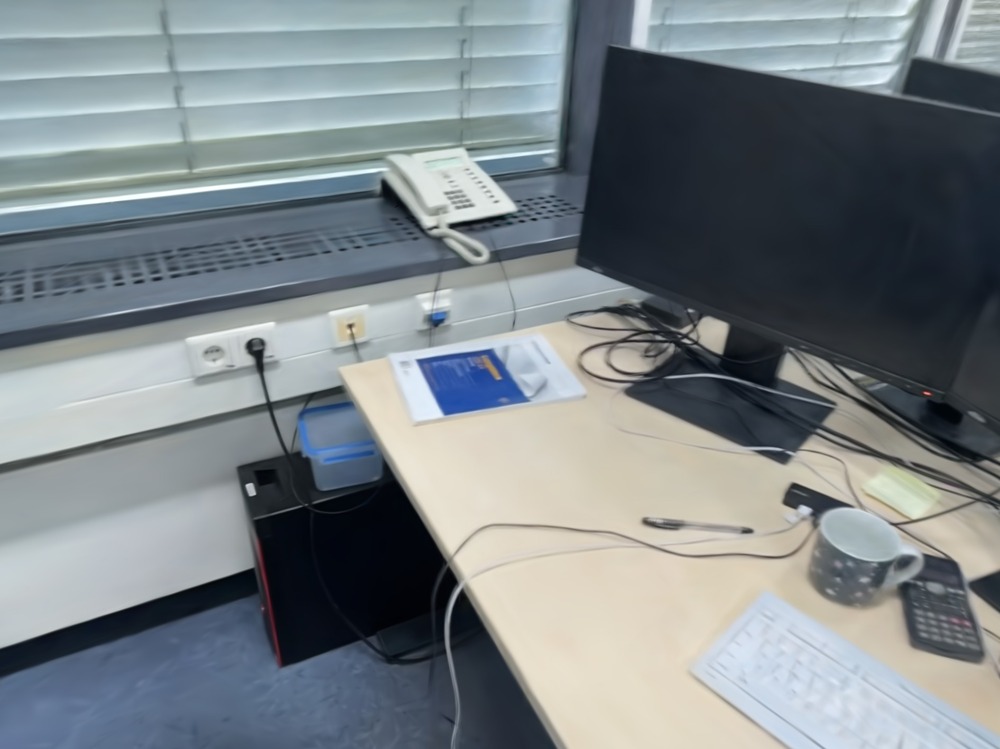}{27.62}\hspace{\qualGap}%
      \qualimg{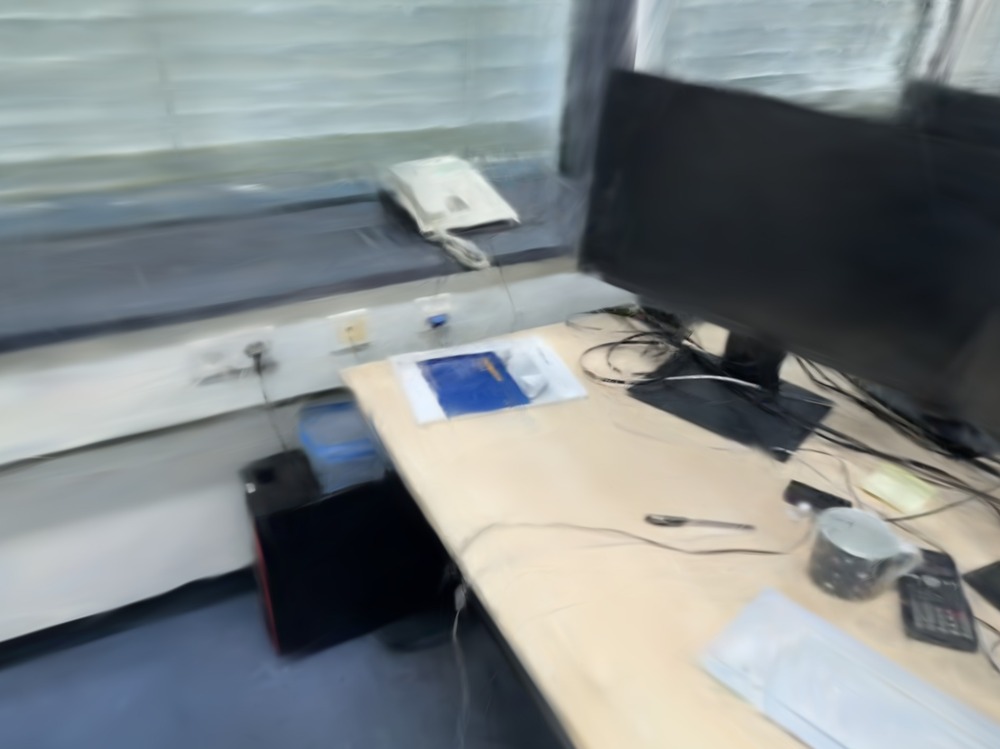}{20.17}\hspace{\qualGap}%
      \qualimg[qualblue]{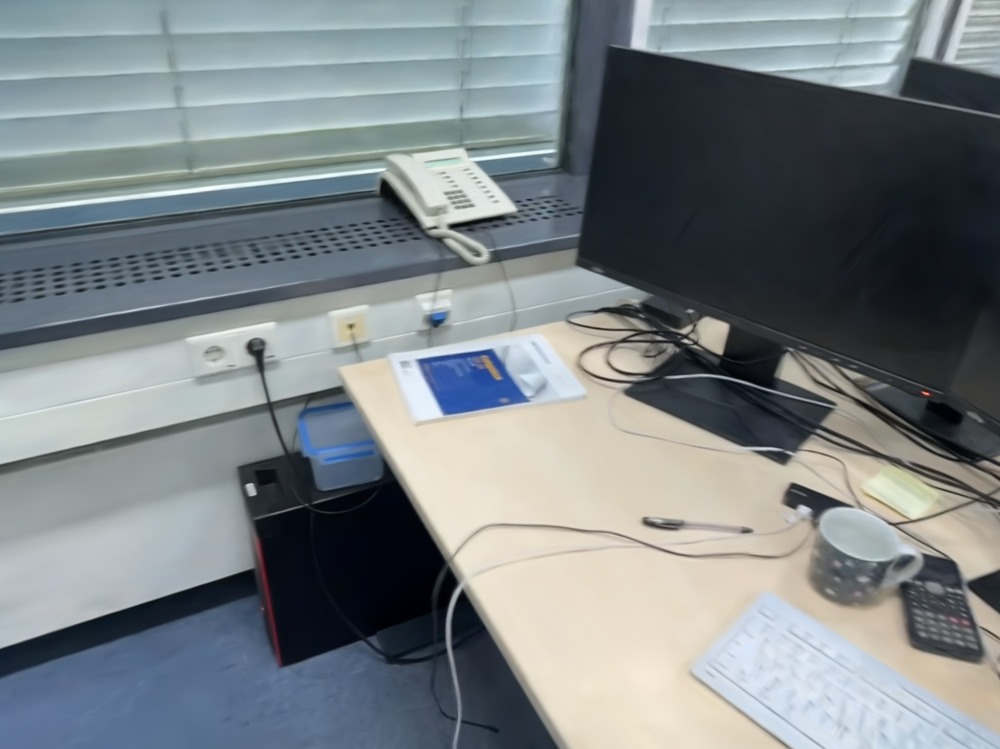}{30.01}}
    \vspace{\qualGap}
    \qualrow{MuSHRoom}{\def\qualtrim{0 0 0 256}%
      \qualimg{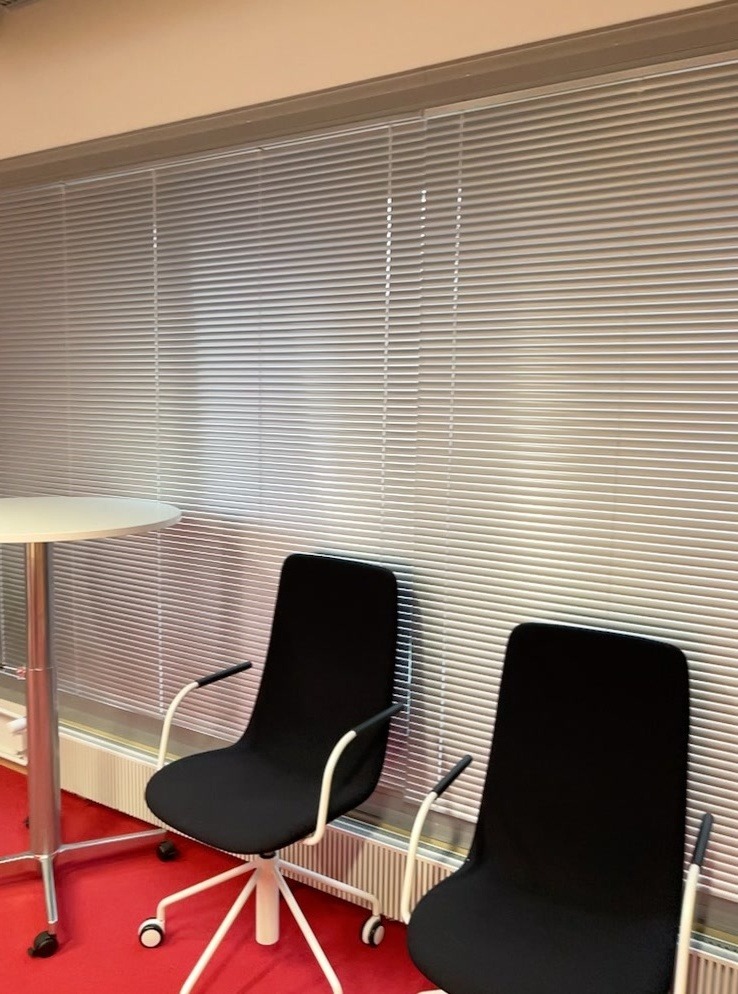}{}\hspace{\qualGap}%
      \qualimg{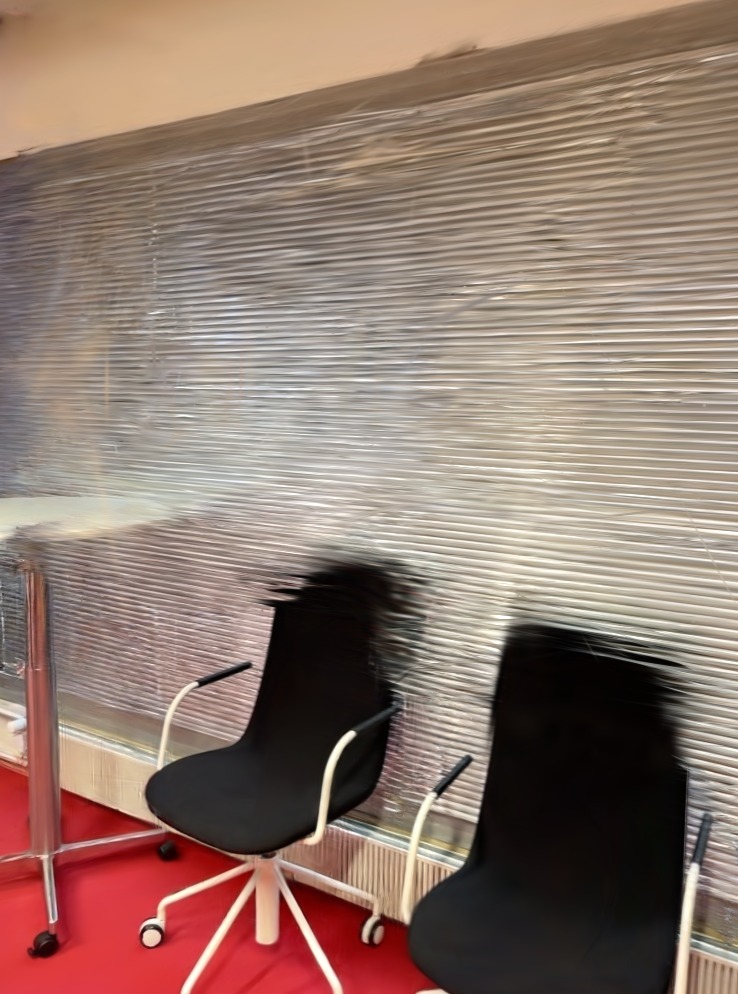}{18.30}\hspace{\qualGap}%
      \qualimg{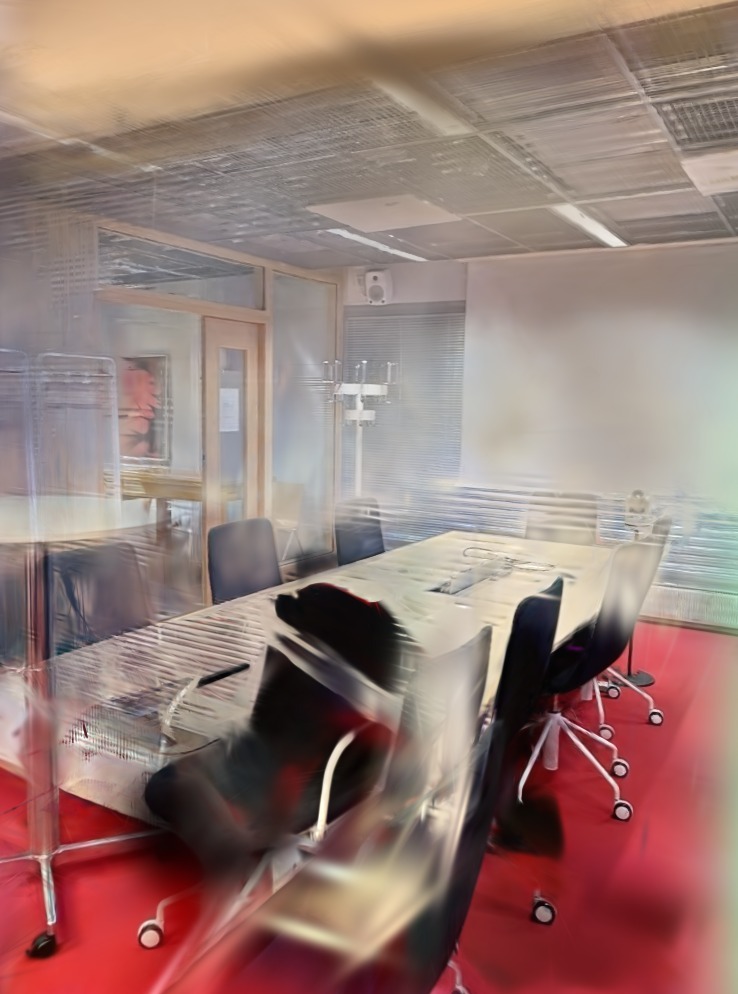}{14.35}\hspace{\qualGap}%
      \qualimg{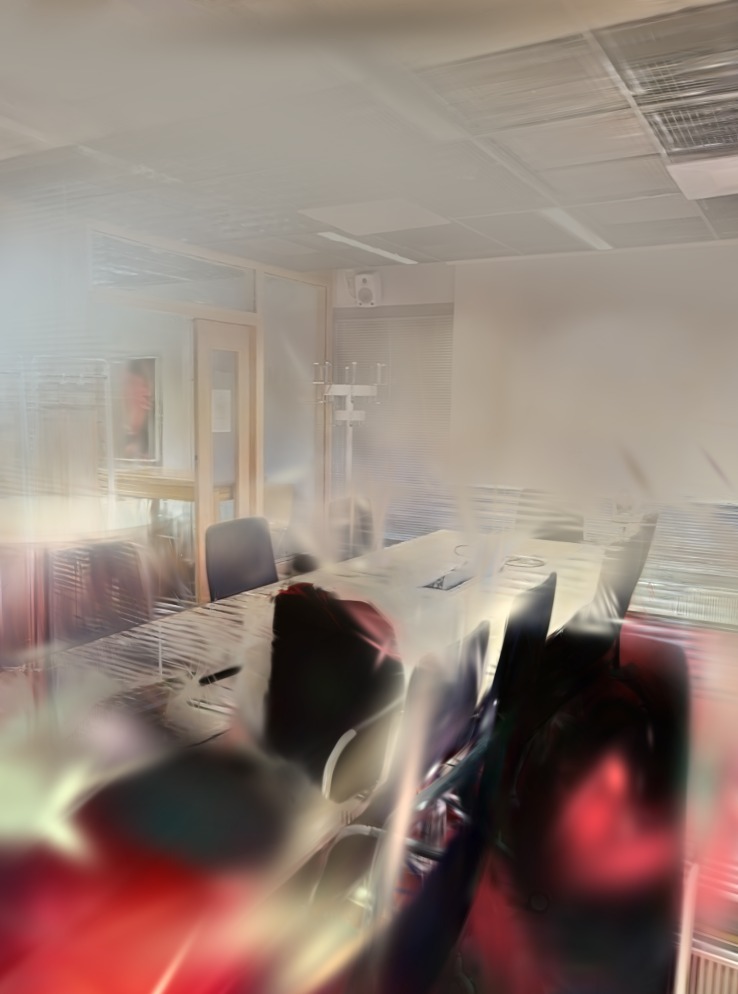}{13.98}\hspace{\qualGap}%
      \qualimg{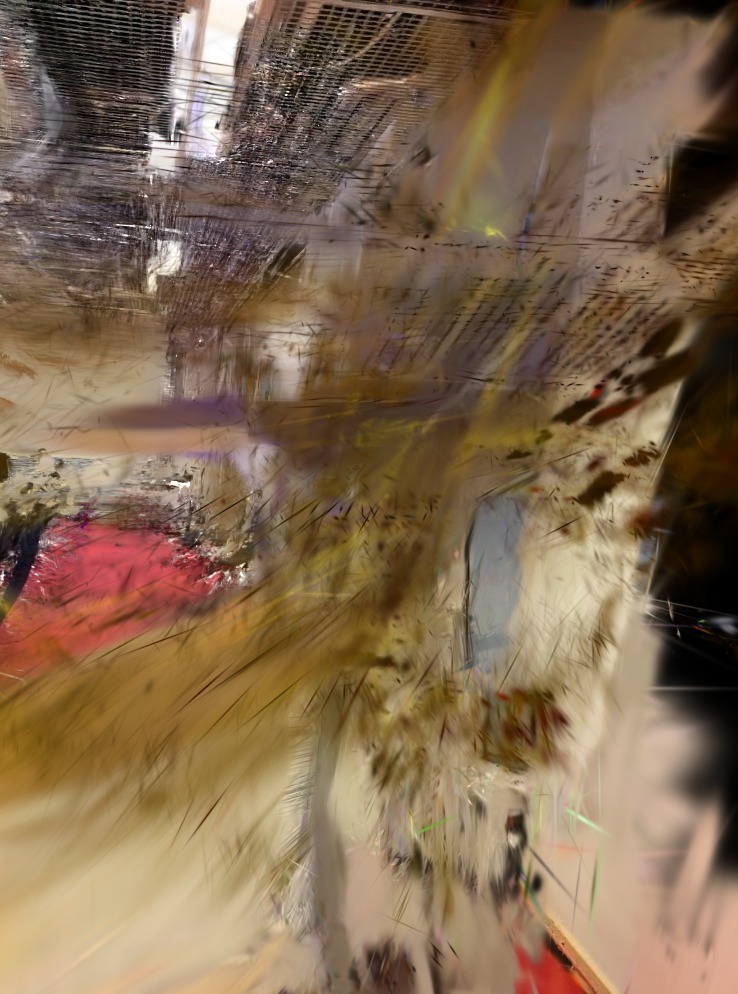}{8.71}\hspace{\qualGap}%
      \qualimg[qualblue]{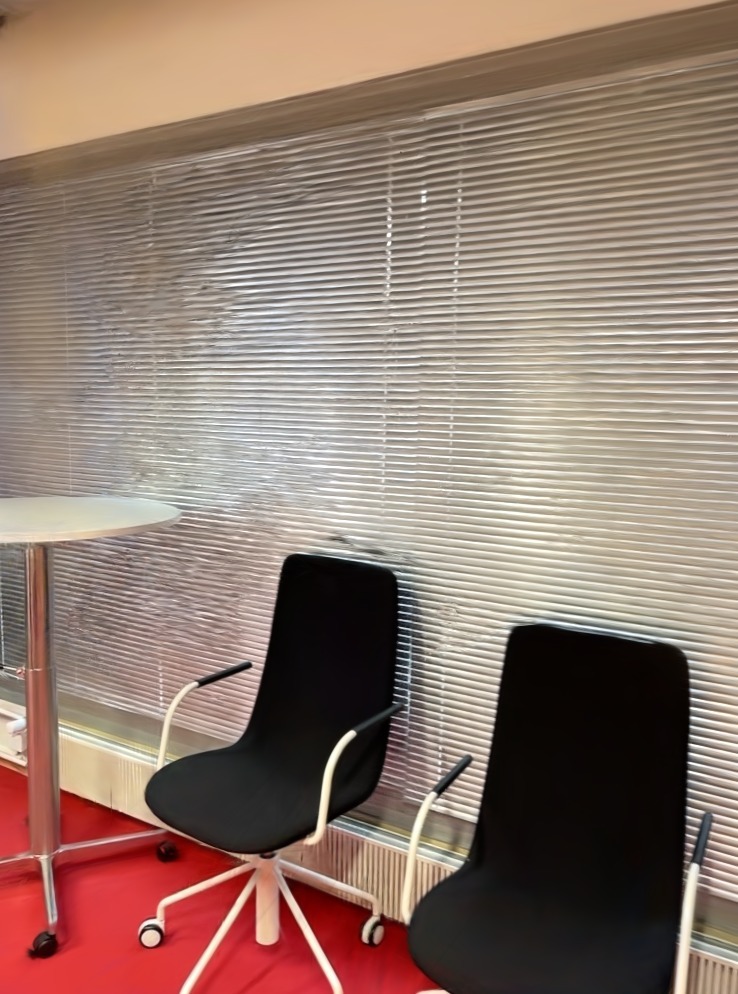}{25.02}}}
      \vspace{-0.18cm}
  \caption{\textbf{Qualitative results on handheld mobile captures.} Test-view 3DGS renders on ARKitScenes, ScanNet++, and MuSHRoom.} %
  \label{fig:qual_handheld}
        \vspace{-0.12cm}
\end{figure*}

%% file: figs/qual_macros.tex
\definecolor{qualblue}{HTML}{2A78D6}
\newlength{\qualGap}\setlength{\qualGap}{0.6mm}
\newlength{\qualLab}\setlength{\qualLab}{3mm}
\newlength{\qualW}  %
\newcommand{\qualtrim}{0 0 0 0}
\newcommand{\qualincl}[2]{\includegraphics[width=\qualW,trim=#1,clip]{#2}}
\newcommand{\qualimg}[3][black]{%
  \begin{tikzpicture}
    \node[inner sep=0, anchor=south west] (img) at (0,0) {\expandafter\qualincl\expandafter{\qualtrim}{#2}};
    \if\relax\detokenize{#3}\relax\else
    \node[anchor=south east, fill=#1, fill opacity=0.8, text opacity=1, text=white,
          font=\sffamily\bfseries\fontsize{6}{7}\selectfont, inner sep=1.5pt] at (img.south east) {#3\,dB};
    \fi
  \end{tikzpicture}}
\newcommand{\qualfail}[1]{%
  \begin{tikzpicture}
    \node[inner sep=0, minimum width=\qualW, minimum height=#1, fill=black!12, text=black!60]
      {\sffamily\fontsize{8}{10}\selectfont\begin{tabular}{@{}c@{}}Failed /\\Not Registered\end{tabular}};
  \end{tikzpicture}}
\newcommand{\qualrow}[2]{%
  \hbox{$\vcenter{\hbox to \qualLab{\hss\rotatebox{90}{\sffamily\fontsize{7}{8}\selectfont #1}\hss}}$%
        $\vcenter{\hbox{#2}}$}}
\newcommand{\qualhead}[1]{\makebox[\qualW]{\sffamily\fontsize{7}{8}\selectfont #1}}

%% file: tabs/common_bench.tex
\providecommand{\dlt}[1]{\,{\scriptsize\textcolor{gray}{(#1)}}}
\definecolor{bestblue}{RGB}{140,180,230}
\definecolor{secondblue}{RGB}{214,230,250}
\providecommand{\best}[1]{\cellcolor{bestblue}#1}
\providecommand{\second}[1]{\cellcolor{secondblue}#1}
\begin{table*}[t]
  \centering
  \caption{\textbf{Standard benchmarks} (3DGS backbone), evaluated at the input poses without test-time pose alignment.} %
        \vspace{-0.2cm}
  \label{tab:bench}
  \setlength{\tabcolsep}{3pt}
  \resizebox{\linewidth}{!}{%
  \begin{tabular}{l llll llll llll llll}%
    \toprule
    & \multicolumn{4}{c}{Mip-NeRF 360~\cite{barron2022mipnerf360}} & \multicolumn{4}{c}{LLFF~\cite{mildenhall2019llff}} & \multicolumn{4}{c}{Tanks\&Temples~{\cite{tanks&temples}}} & \multicolumn{4}{c}{Deep Blending~\cite{hedman2018deepblending}} %
      \\
    \cmidrule(lr){2-5}\cmidrule(lr){6-9}\cmidrule(lr){10-13}\cmidrule(lr){14-17}%
    Input poses
      & PSNR$\uparrow$ & SSIM$\uparrow$ & LPIPS$\downarrow$ & Reg.$\uparrow$
      & PSNR$\uparrow$ & SSIM$\uparrow$ & LPIPS$\downarrow$ & Reg.$\uparrow$
      & PSNR$\uparrow$ & SSIM$\uparrow$ & LPIPS$\downarrow$ & Reg.$\uparrow$
      & PSNR$\uparrow$ & SSIM$\uparrow$ & LPIPS$\downarrow$ & Reg.$\uparrow$ %
      \\
    \midrule
    Dataset poses    & 27.52 & \second{0.816} & \second{0.256} & -- & \best{26.93} & \best{0.861} & \best{0.166} & -- & \second{23.42} & \best{0.841} & \best{0.222} & -- & \second{29.53} & \second{0.903} & \second{0.319} & -- %
      \\
    COLMAP-Doc       & \second{27.55}\dlt{+0.03} & \second{0.816}\dlt{+0.000} & \second{0.256}\dlt{+0.000} & \best{100.0} & \second{26.79}\dlt{-0.15} & \second{0.860}\dlt{-0.001} & 0.172\dlt{+0.007} & \best{100.0} & \best{23.49}\dlt{+0.07} & \best{0.841}\dlt{+0.000} & \best{0.222}\dlt{+0.000} & \best{100.0} & 29.46\dlt{-0.07} & \second{0.903}\dlt{+0.000} & 0.320\dlt{+0.001} & \best{100.0} %
      \\
    COLMAP-TPE       & 25.25\dlt{-2.27} & 0.723\dlt{-0.093} & 0.321\dlt{+0.065} & \second{85.8} & 25.27\dlt{-1.66} & 0.768\dlt{-0.094} & 0.227\dlt{+0.061} & \second{91.3} & 16.68\dlt{-6.74} & 0.568\dlt{-0.273} & \second{0.438}\dlt{+0.216} & \second{70.7} & 22.61\dlt{-6.92} & 0.778\dlt{-0.125} & 0.457\dlt{+0.139} & \second{93.7} %
      \\
    COLMAP-3DGS      & 26.50\dlt{-1.02} & 0.770\dlt{-0.047} & 0.312\dlt{+0.056} & \best{100.0} & 26.66\dlt{-0.27} & 0.851\dlt{-0.011} & 0.180\dlt{+0.014} & \best{100.0} & 10.79\dlt{-12.63} & 0.402\dlt{-0.438} & 0.628\dlt{+0.406} & 50.8 & 15.04\dlt{-14.49} & 0.454\dlt{-0.450} & 0.658\dlt{+0.339} & 50.6 %
      \\
    \ours            & \best{27.81}\dlt{+0.29} & \best{0.834}\dlt{+0.018} & \best{0.247}\dlt{-0.008} & \best{100.0} & \second{26.79}\dlt{-0.14} & \best{0.861}\dlt{+0.000} & \second{0.168}\dlt{+0.003} & \best{100.0} & 23.34\dlt{-0.09} & \second{0.839}\dlt{-0.002} & \best{0.222}\dlt{+0.000} & \best{100.0} & \best{29.92}\dlt{+0.39} & \best{0.910}\dlt{+0.007} & \best{0.312}\dlt{-0.007} & \best{100.0} %
      \\
    \bottomrule
  \end{tabular}}
        \vspace{-0.2cm}
\end{table*}

%% file: figs/qual_common.tex
\ifdefined\qualimg\else\input{figs/qual_macros}\fi

\begin{figure*}[t]
  \centering
  \setlength{\qualW}{\dimexpr(\linewidth-\qualLab-5\qualGap)/6\relax}
  \vbox{\offinterlineskip
    \hbox{\hspace{\qualLab}%
          \qualhead{GT}\hspace{\qualGap}\qualhead{Dataset poses}\hspace{\qualGap}\qualhead{COLMAP-3DGS}\hspace{\qualGap}%
          \qualhead{COLMAP-Doc}\hspace{\qualGap}\qualhead{COLMAP-TPE}\hspace{\qualGap}\qualhead{AutoCOLMAP}}
    \vspace{1mm}
    \qualrow{Mip-NeRF 360}{%
      \qualimg{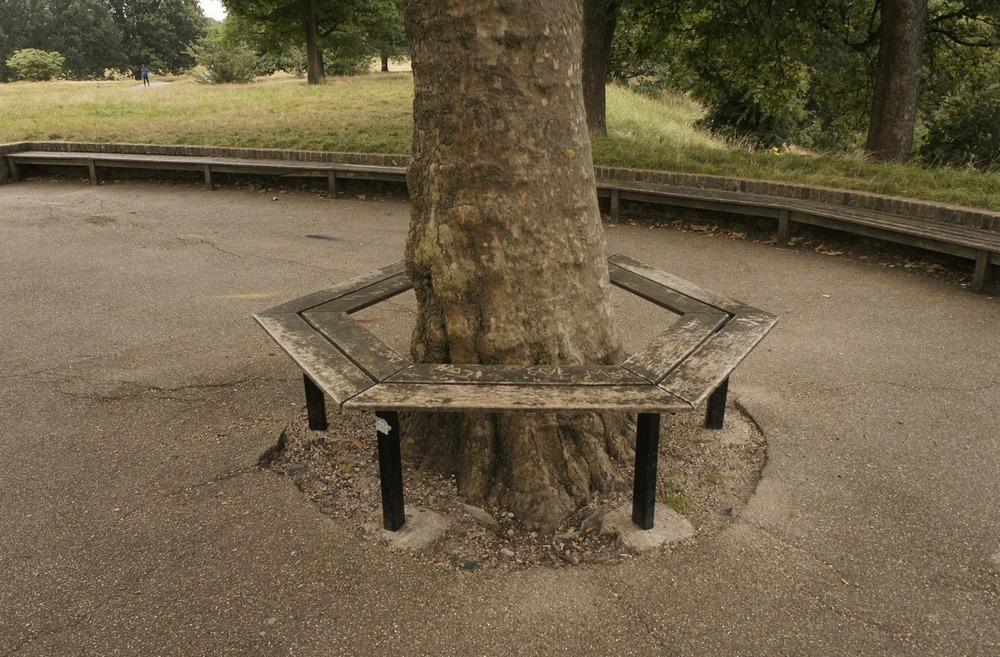}{}\hspace{\qualGap}%
      \qualimg{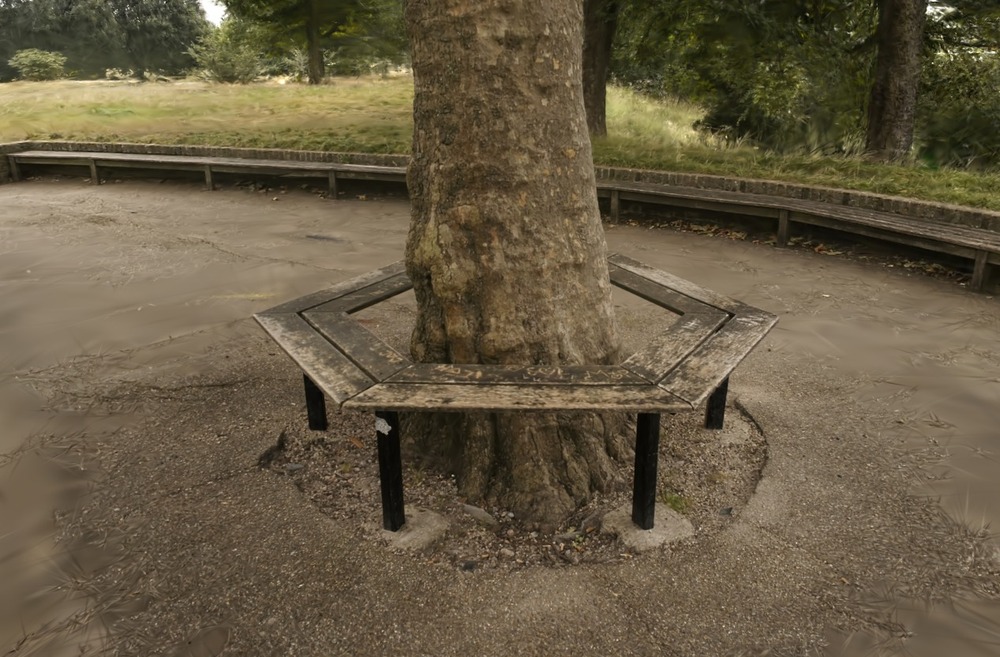}{23.65}\hspace{\qualGap}%
      \qualimg{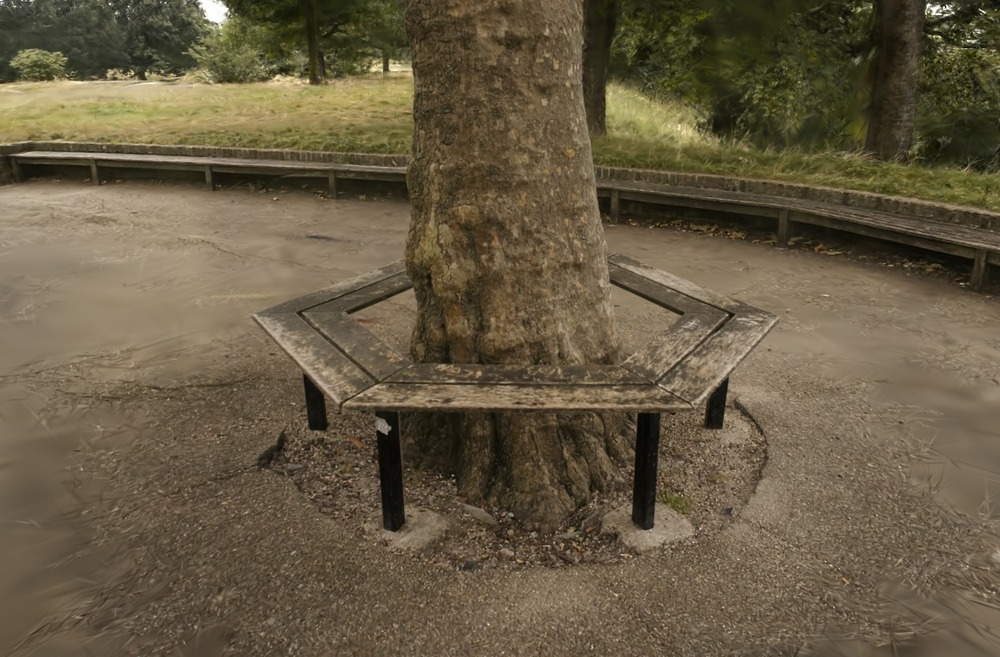}{23.33}\hspace{\qualGap}%
      \qualimg{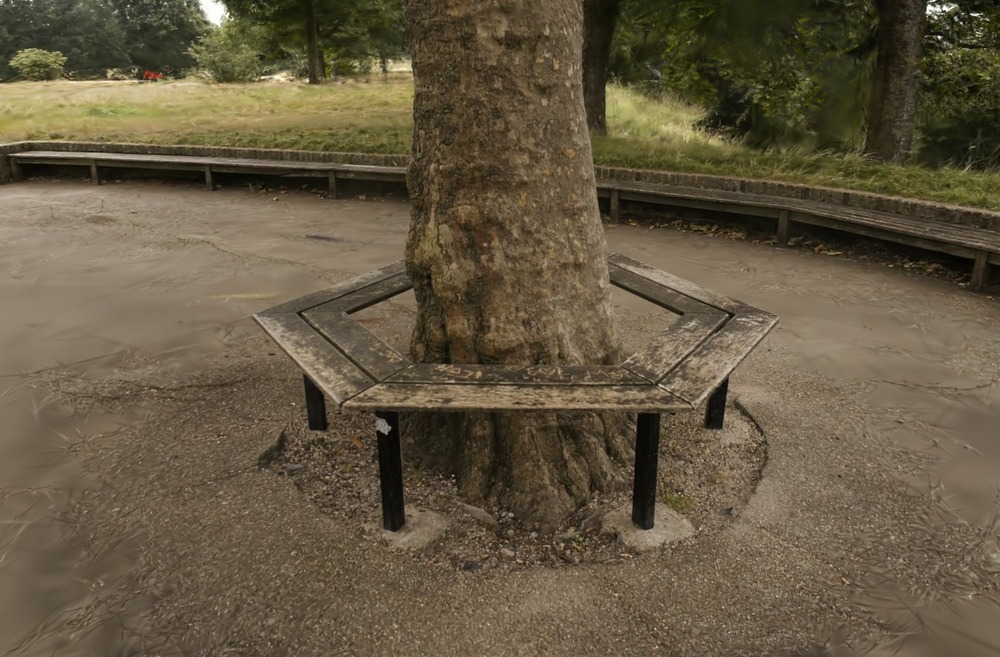}{23.60}\hspace{\qualGap}%
      \qualimg{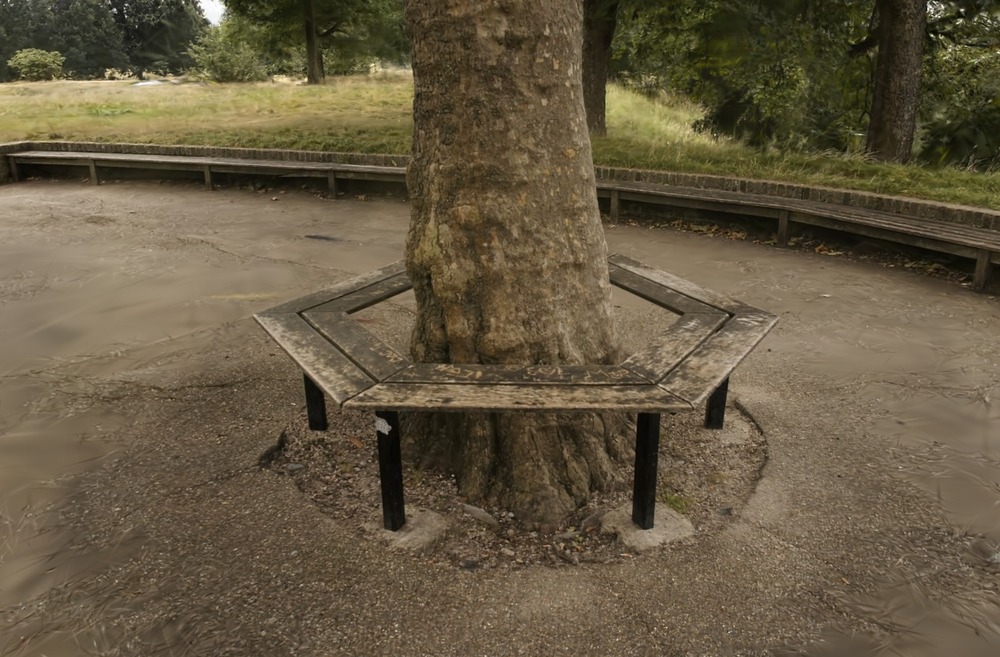}{23.67}\hspace{\qualGap}%
      \qualimg[qualblue]{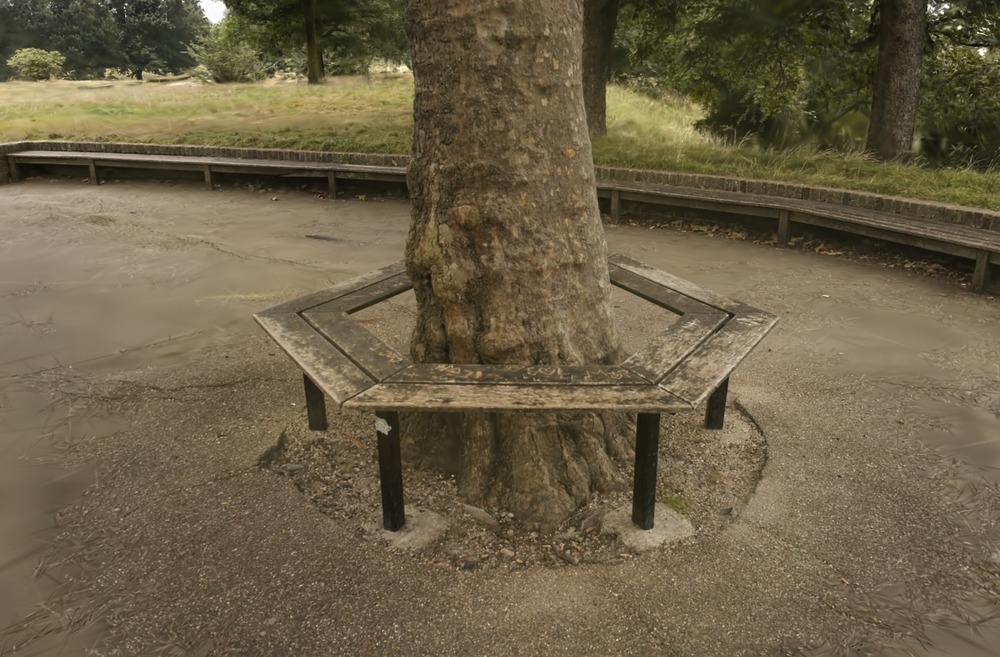}{25.26}}
    \vspace{\qualGap}
    \qualrow{LLFF}{%
      \qualimg{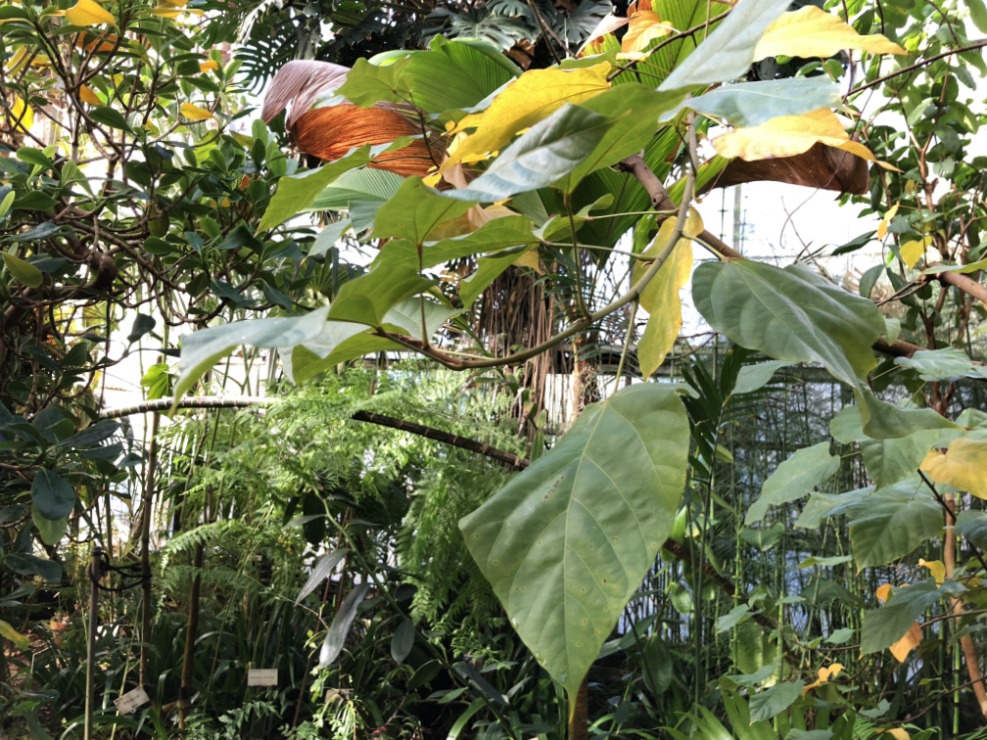}{}\hspace{\qualGap}%
      \qualimg{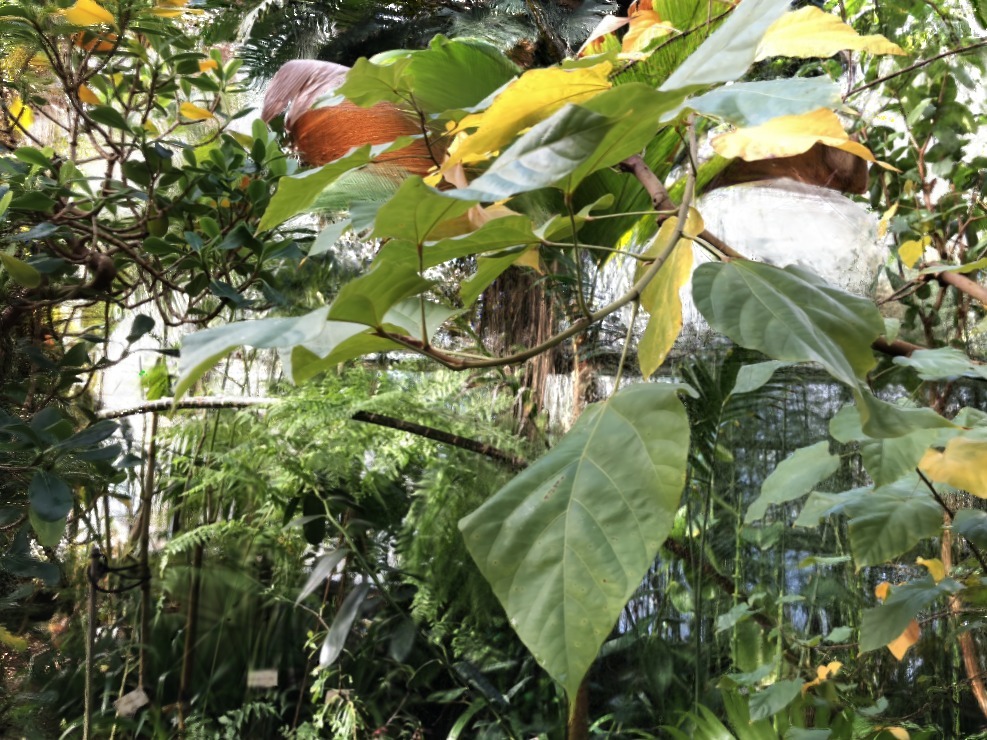}{20.27}\hspace{\qualGap}%
      \qualimg{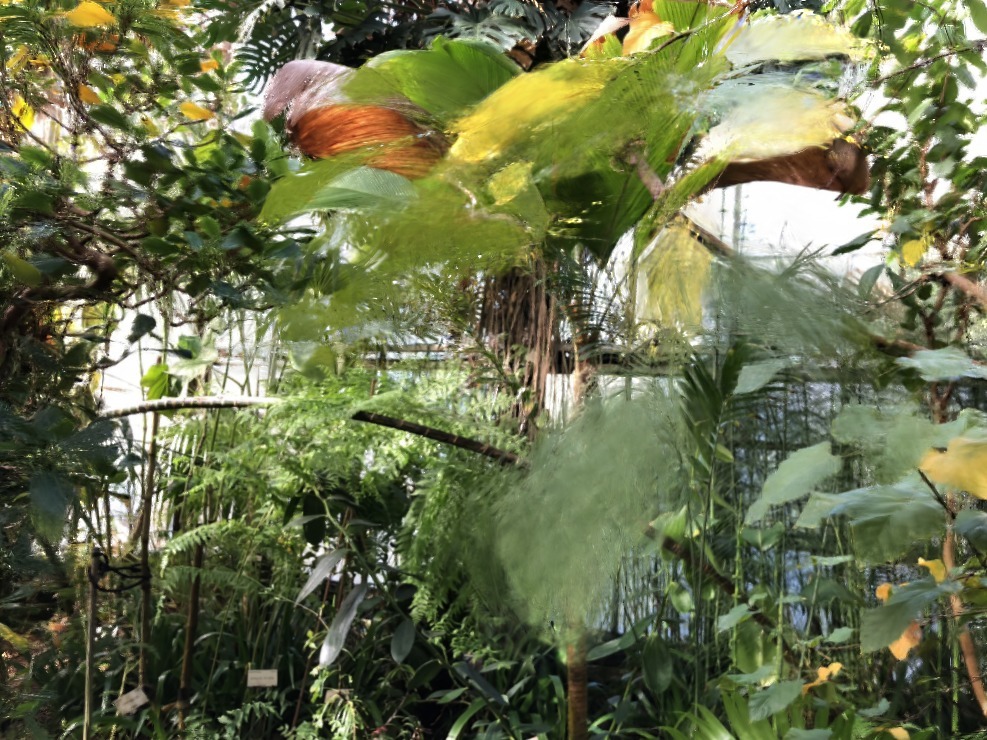}{18.52}\hspace{\qualGap}%
      \qualimg{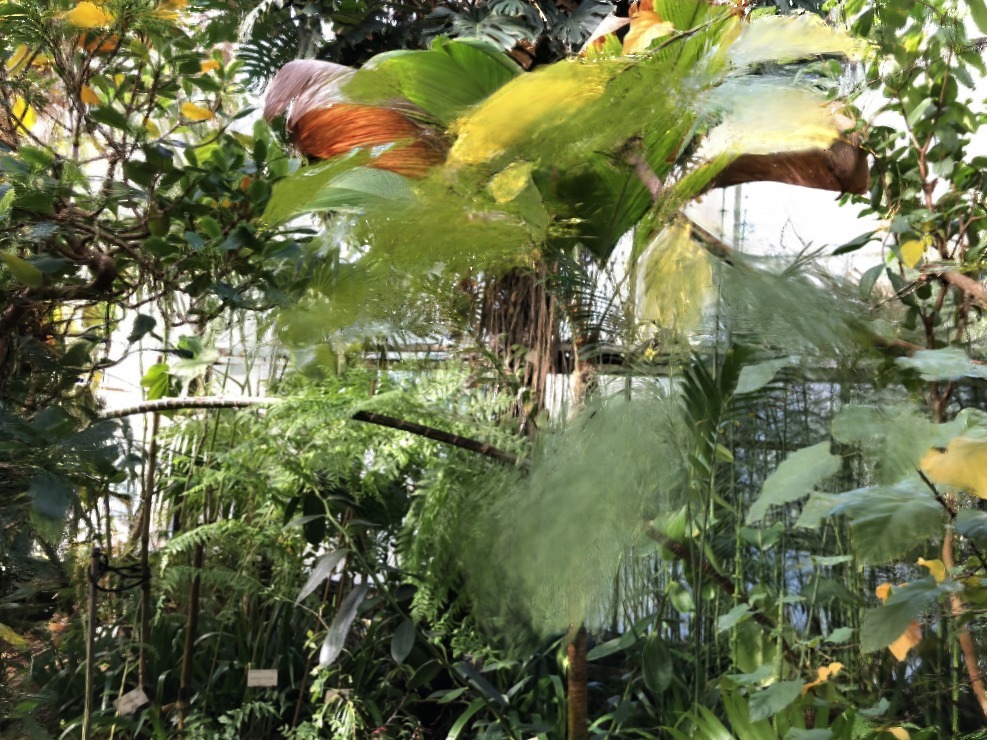}{18.51}\hspace{\qualGap}%
      \qualfail{0.7497\qualW}\hspace{\qualGap}%
      \qualimg[qualblue]{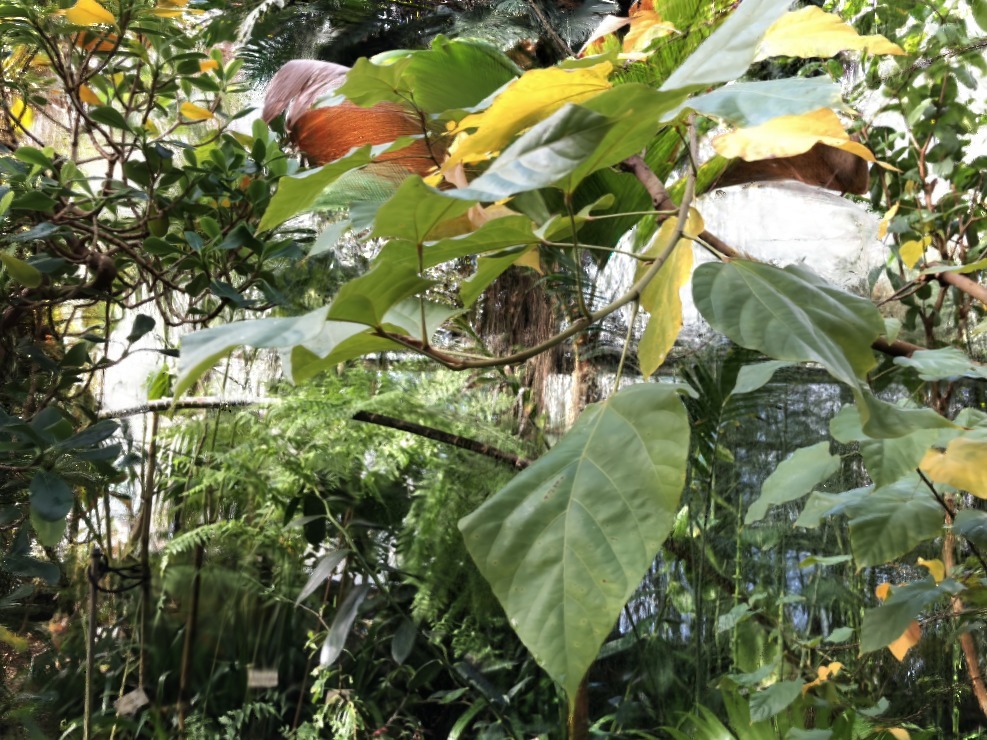}{20.65}}
    \vspace{\qualGap}
    \qualrow{T\&T}{%
      \qualimg{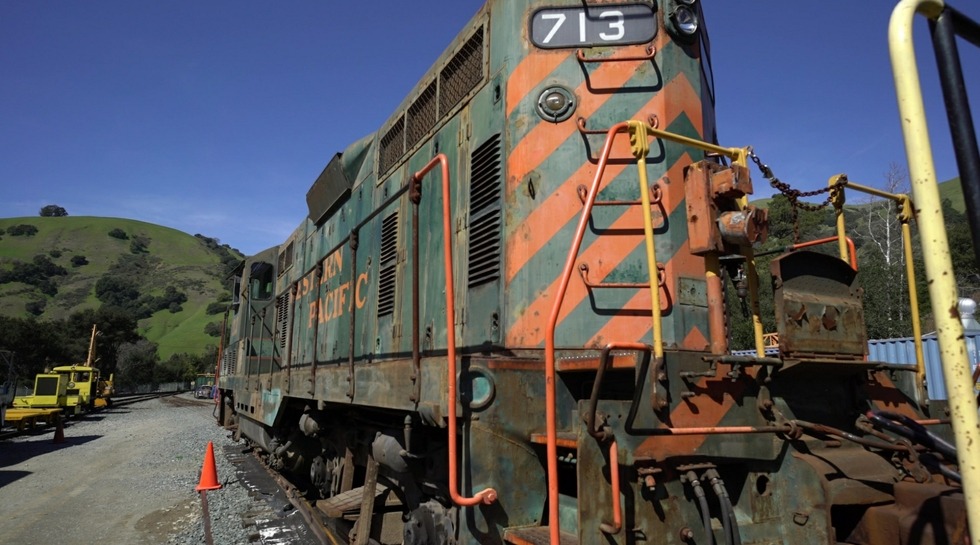}{}\hspace{\qualGap}%
      \qualimg{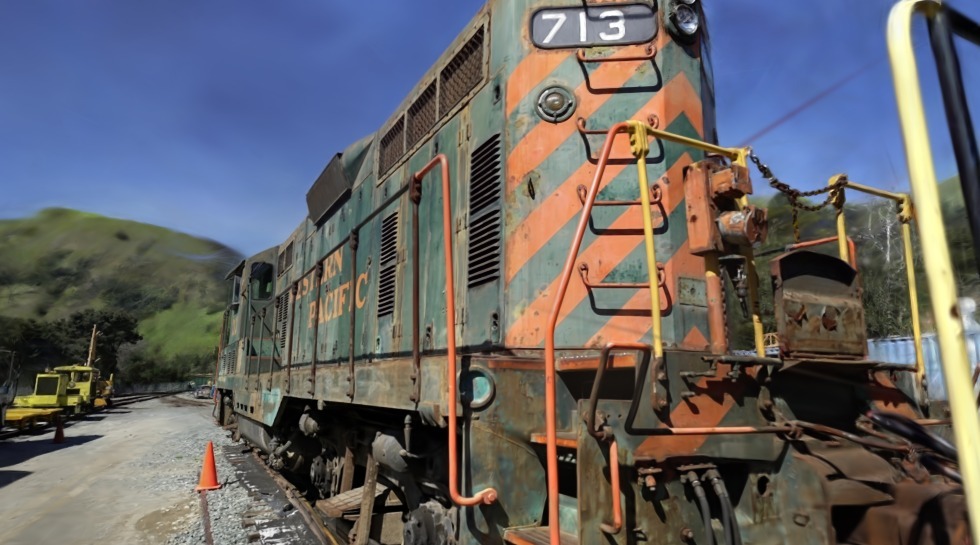}{22.86}\hspace{\qualGap}%
      \qualimg{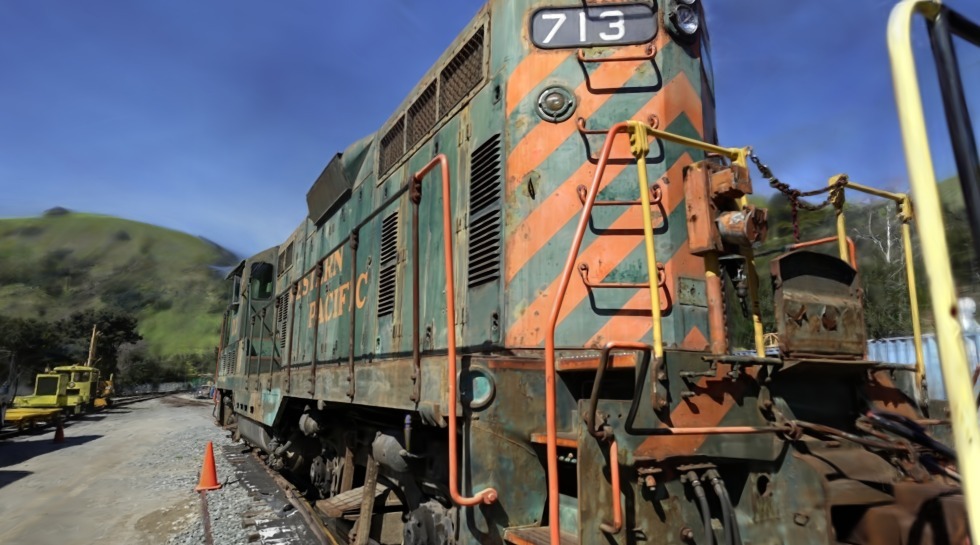}{22.73}\hspace{\qualGap}%
      \qualimg{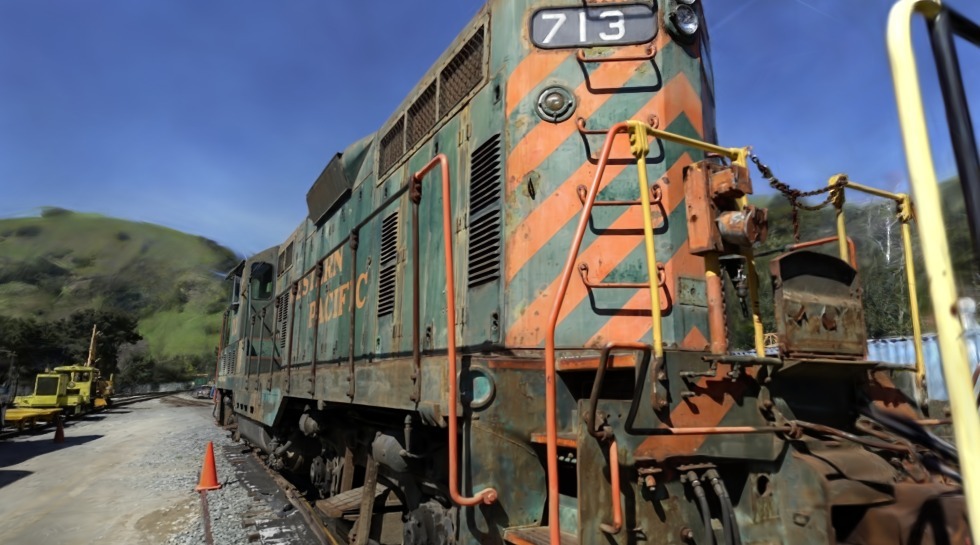}{22.83}\hspace{\qualGap}%
      \qualimg{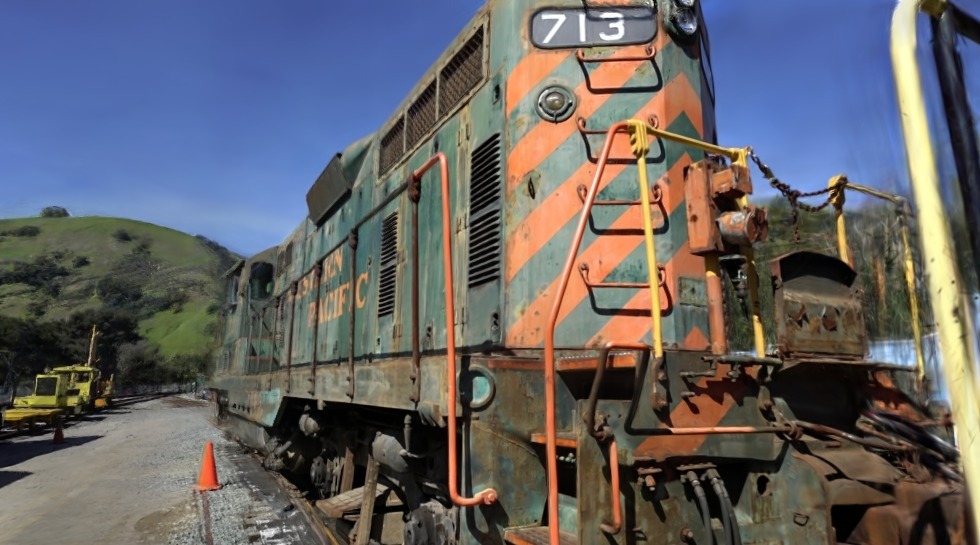}{22.07}\hspace{\qualGap}%
      \qualimg[qualblue]{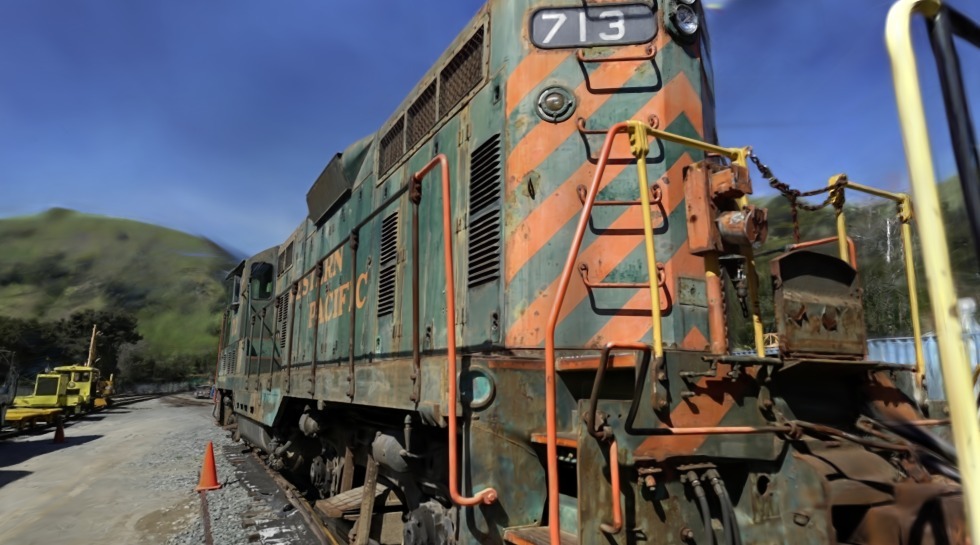}{24.23}}
    \vspace{\qualGap}
    \qualrow{Deep Blending}{%
      \qualimg{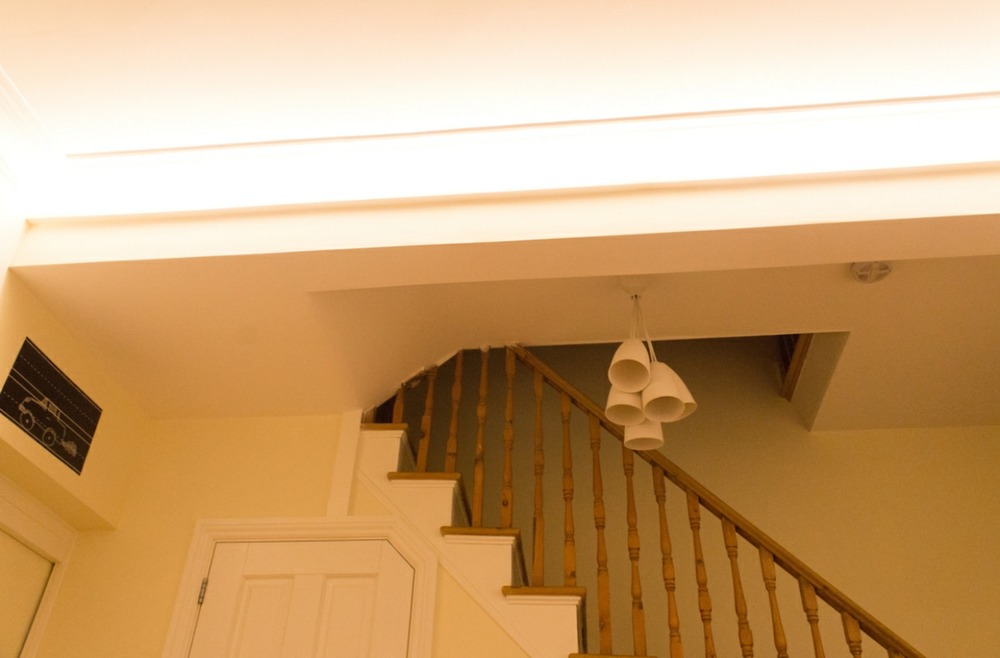}{}\hspace{\qualGap}%
      \qualimg{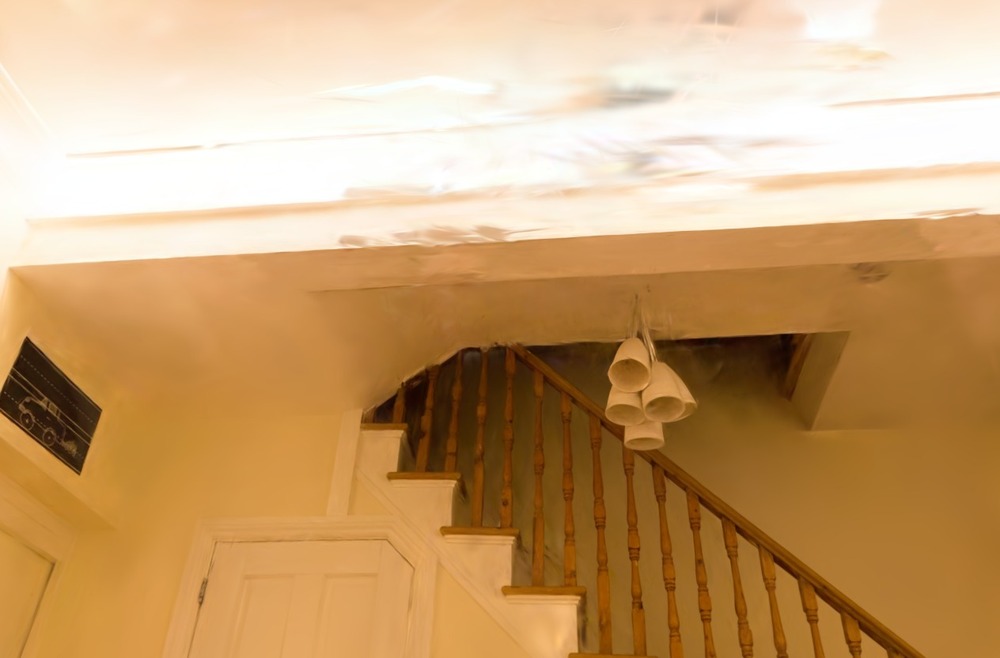}{28.54}\hspace{\qualGap}%
      \qualimg{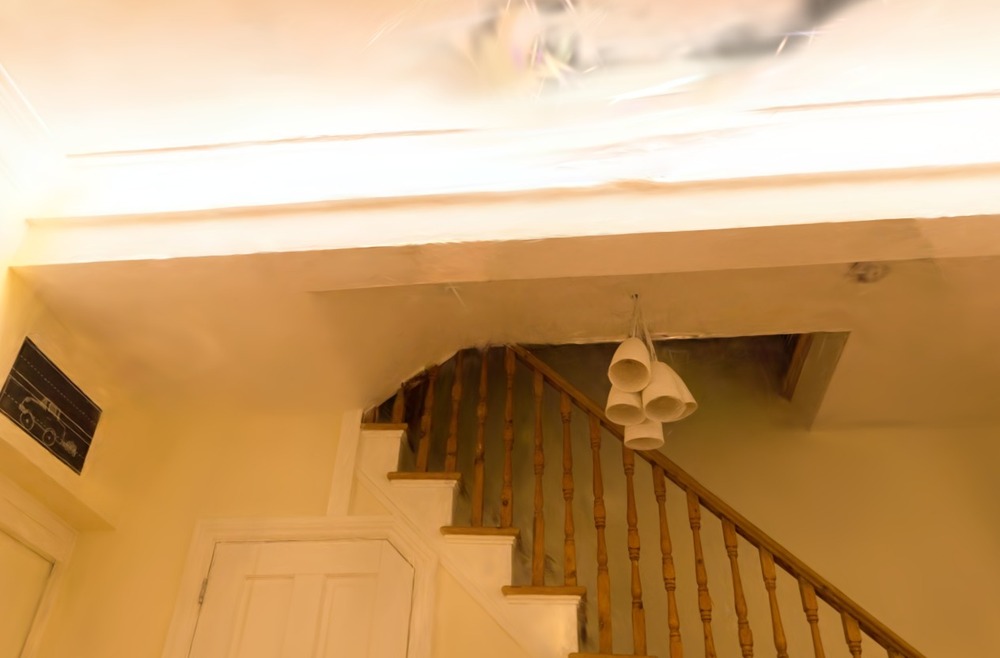}{28.74}\hspace{\qualGap}%
      \qualimg{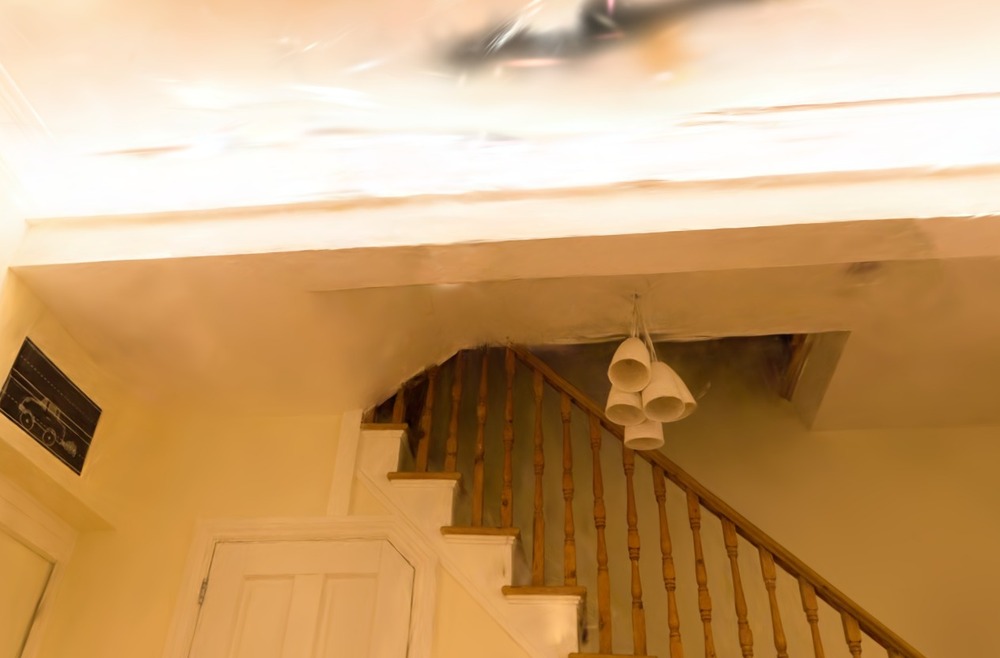}{24.42}\hspace{\qualGap}%
      \qualimg{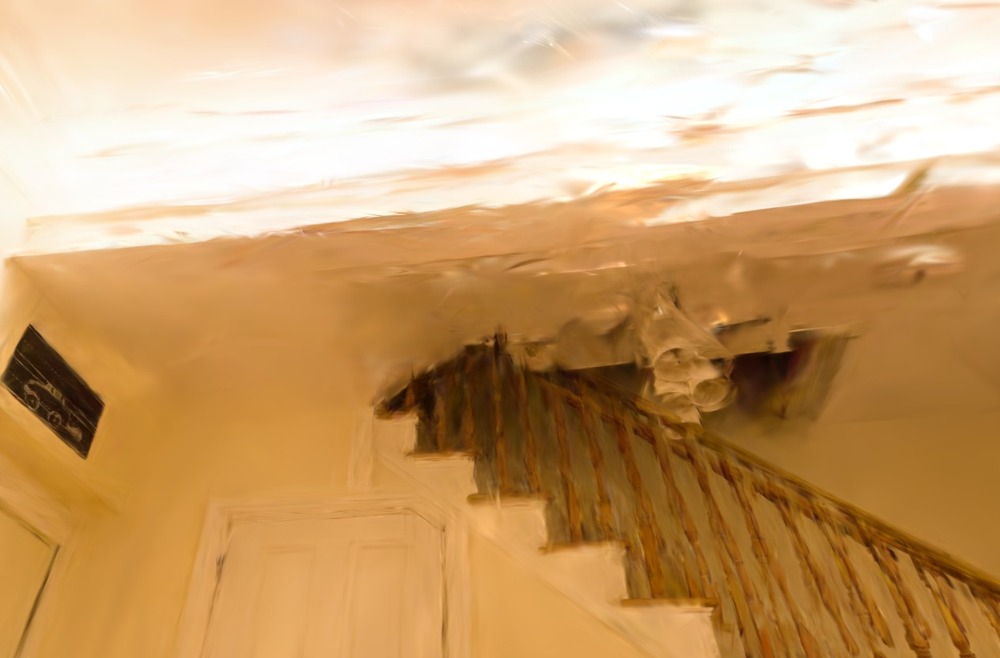}{18.70}\hspace{\qualGap}%
      \qualimg[qualblue]{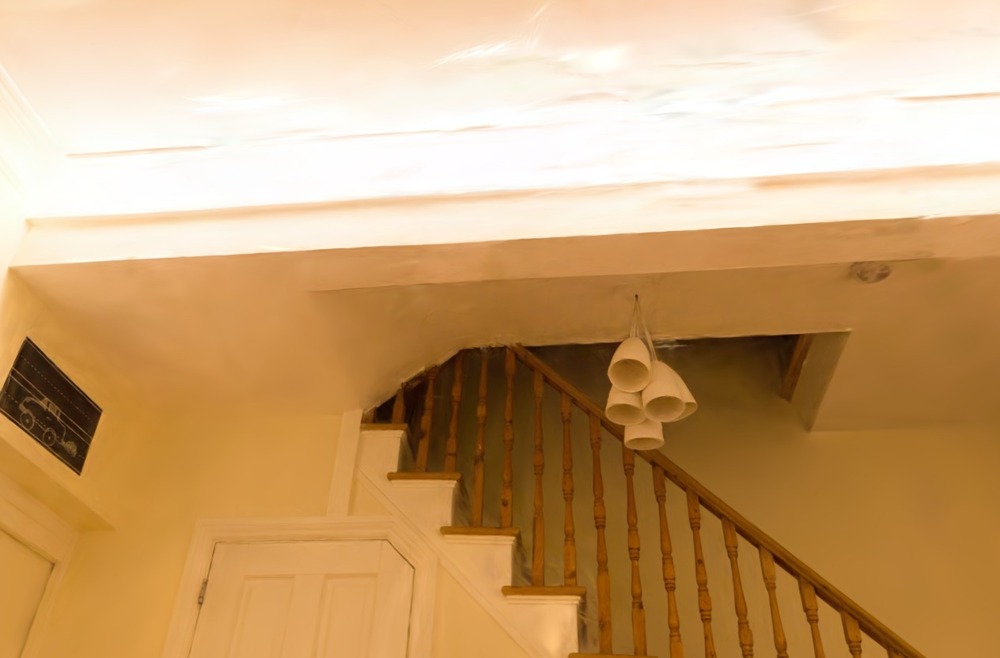}{30.62}}}
  \vspace{-0.2cm}
  \caption{\textbf{Qualitative results on common benchmarks.} Test-view renders on Mip-NeRF 360, LLFF, Tanks\&Temples, and Deep Blending.} %
  \label{fig:qual_common}
  \vspace{-0.35cm}
\end{figure*}

%% file: sec/4_exp.tex
\section{Experiments}
\label{sec:exp}

We evaluate AutoCOLMAP across diverse capture conditions and analyze our proposed harness in the following. Additional results and analysis are provided in the Appendix.

\textbf{Datasets.} We evaluate on three groups of scenes: handheld mobile videos, standard multi-view benchmarks, and synthetic environments. 
\begin{enumerate}
    \item \emph{Handheld mobile captures} include scenes from ARKitScenes~\cite{baruch2021arkitscenes}, ScanNet++ iPhone~\cite{yeshwanth2023scannetpp}, and MuSHRoom iPhone~\cite{ren2024mushroom}. These datasets are captured with mobile devices, with device trajectories and camera intrinsics provided. For ARKitScenes and ScanNet++, we densely sample frames from the raw videos.
    
    \item \emph{Common benchmarks} include Mip-NeRF 360~\cite{barron2022mipnerf360}, LLFF~\cite{mildenhall2019llff}, Tanks\&Temples~\cite{tanks&temples}, and Deep Blending~\cite{hedman2018deepblending}. These standard 3DGS benchmarks are captured with static cameras and dense view overlap. These datasets also provide poses along with the images. 
    
    \item \emph{Synthetic captures} include 8 Replica~\cite{straub2019replica} rooms with exact ground-truth poses.
\end{enumerate}
For each scene, we hold out every eighth frame as the test set and sample validation frames exclusively from the remaining frames. Thus, the validation and test sets do not overlap.

\textbf{Baselines.}
Across these datasets, we compare AutoCOLMAP against four camera-pose sources:
\begin{enumerate}
    \item \emph{Dataset poses} are the poses provided with each dataset. For handheld captures, the poses correspond to the device trajectories. For common benchmarks, the poses are from COLMAP using a configuration set by the dataset creators.  Synthetic data use the ground-truth poses.
    \item \emph{COLMAP-3DGS} uses the COLMAP configuration released with the implementation of 3DGS~\cite{kerbl20233dgs}, which is widely adopted in prior works.
    \item \emph{COLMAP-Doc} corresponds to the default COLMAP configuration according to its official documentation.
    \item \emph{TPE} applies Bayesian optimization with a Tree-structured Parzen Estimator~\cite{bergstra2011tpe} to tune the hyperparameters. TPE uses the same objective and trial budget as our agent.
\end{enumerate}

\textbf{Backbones.} We consider five reconstruction methods: 3DGS~\cite{kerbl20233dgs}, 3DGS-MCMC~\cite{kheradmand2024mcmc}, 3DGUT~\cite{wu20253dgut}, 3D Student Splatting and Scooping (SSS)~\cite{zhu2025sss}, and the feed-forward model DepthSplat~\cite{xu2025depthsplat}.

\textbf{Metrics.}
We report PSNR, SSIM, and LPIPS across test frames, along with the image registration rate (Reg.). Test views that COLMAP fails to register are still evaluated so that all methods are compared on the same set of views. To evaluate such views, we estimate their missing camera poses by interpolating between the nearest registered neighboring frames in capture order, and render the images from the interpolated poses.

\textbf{Implementation details.} We run COLMAP~3.13~\cite{schonberger2016sfm} for all the experiments. We use the implementation in gsplat~\cite{ye2025gsplat} for 3DGS, 3DGS-MCMC, and 3DGUT. For SSS and DepthSplat, we use the official implementations. The agent uses Qwen3.8-27B as the LLM. In each tuning trial, the agent optimizes the 3DGS for 7k steps. The final configuration is optimized for 30k steps, except DepthSplat, which runs forward passes and does not require optimization.

\subsection{Handheld Mobile Captures}
In~\tabref{tab:iphone}, we evaluate AutoCOLMAP on three handheld mobile datasets where motion blur and rapid viewpoint changes make pose estimation challenging. On these captures, \texttt{COLMAP-3DGS} frequently registers only a small fraction of frames. This is because when the estimated trajectory breaks into disconnected segments, the \texttt{COLMAP-3DGS} configuration defaults to keeping the first reconstructed segment, which may contain only a few registered frames. 
Similarly, TPE often registers only a subset of frames because it fails to converge within six trials when exploring COLMAP's parameter space from scratch. Overall, AutoCOLMAP registers more than 91\% of frames across all three datasets, achieving the highest PSNR on three backbones and the second-highest on the remaining two.

In~\figref{fig:qual_handheld}, we show qualitative results. AutoCOLMAP cleanly reconstructs thin structures such as stair railings, window blinds, and chair legs, while baselines have blurry artifacts in the renderings.

\subsection{Common Benchmarks}
In~\tabref{tab:bench}, we evaluate on four standard benchmarks commonly used in 3DGS research. These datasets are captured with dense view overlap. Hence, the dataset poses are already of high quality, \ie, the dataset-poses baseline is already strong. In this setting, AutoCOLMAP registers 100\% of frames on all four benchmarks. AutoCOLMAP achieves the highest PSNR on Mip-NeRF 360 and Deep Blending. On LLFF and Tanks\&Temples, AutoCOLMAP also closely matches the dataset poses with PSNR differences within $0.15$\,dB. In comparison, \texttt{COLMAP-3DGS} fails to register roughly half of the frames on Tanks\&Temples and Deep Blending. TPE falls behind AutoCOLMAP by more than 1.5\,dB across all datasets. 

In~\figref{fig:qual_common}, we show some qualitative results. Overall, AutoCOLMAP preserves fine details and matches the strong dataset-poses baseline.

\begin{takeaway}
\textbf{Takeaway~1:} \emph{While default COLMAP pipelines frequently fail on handheld mobile videos, AutoCOLMAP achieves near-complete registration and high-fidelity renderings. It also matches or outperforms reliable dataset poses on well-conditioned benchmarks.}
\end{takeaway}

\subsection{Analysis and Discussion}
\textbf{PSNR correlates with pose accuracy.}
In~\figref{fig:replica_pareto}, we evaluate whether rendering quality reflects pose accuracy on Replica by plotting normalized absolute trajectory error (ATE) against $\Delta$PSNR.
 ATE is defined as the RMSE of the position differences between the COLMAP-estimated poses and the ground-truth poses. As Replica is a synthetic dataset, the ground-truth poses are available. Overall, AutoCOLMAP achieves both the lowest ATE and the smallest $\Delta$PSNR gap compared to ground-truth poses. 

\textbf{Better poses gain more than stronger backbones.}
In~\tabref{tab:pose_vs_model}, we compare two ways to improve renderings on ScanNet++: (a) replacing dataset poses with AutoCOLMAP poses ($\Delta_{\text{pose}}$) and (b) upgrading vanilla 3DGS to stronger backbones on the dataset poses ($\Delta_{\text{model}}$). Across all evaluated models, every pose gain exceeds every backbone gain, \ie, $\Delta_{\text{pose}} > \Delta_{\text{model}}$. Moreover, under noisy dataset poses, advanced backbones like SSS degrade the performance. In-training pose optimization (3DGS+PoseOpt) also fails to recover the rendering quality given the dataset poses. Overall, camera pose error may bottleneck rendering quality more than the splatting architecture.

\begin{takeaway}
\textbf{Takeaway~2:} \emph{3DGS rendering quality reflects camera pose accuracy, and better SfM camera poses may bring larger gains than stronger backbones or in-training pose optimization.}
\end{takeaway}

\input{figs/replica_pareto}
\input{tabs/pose_vs_backbone_gain}
\input{figs/agent_params}

\textbf{Which parameters does the agent change and why?}
In~\figref{fig:agent_params}, we show the five COLMAP parameters most frequently modified by the agent. The agent focuses on five parameters that serve two main purposes. The first purpose is to strengthen feature matching across views. Increasing \texttt{max\_num\_features} allows the extraction of more SIFT keypoints per image to provide denser correspondences across views. The agent also enables \texttt{transitive\_matcher} to link image pairs that share a common overlapping view, which prevents the reconstruction from breaking into disconnected fragments. Finally, \texttt{domain\_size\_pooling} averages feature descriptors across multiple patch sizes so matching remains reliable under motion blur. 

The second purpose is to stabilize bundle adjustment (BA) and image registration. When $c_0$ enables focal-length and distortion refinement (\texttt{ba\_refine\_focal\_length} and \texttt{ba\_refine\_extra\_params}), the agent may disable them because correspondences are noisy or camera motion is limited. This prevents BA from drifting toward degenerate camera intrinsics. Overall, the agent selectively tunes a small subset of intentionally meaningful parameters rather than blindly changing the entire search space.

\textbf{AutoCOLMAP with different LLMs.}
In~\tabref{tab:llm_backbone}, we ablate various proprietary and open-weight LLM backbones in AutoCOLMAP on ARKitScenes. Overall, performance is insensitive to the LLM choice, with mean PSNR varying by at most 0.51\,dB across all eight backbones. Our default open-weight Qwen3.8-27B achieves the best performance and lowest token cost among open-weight LLMs. It also outperforms three proprietary frontier models and closely matches the top-performing GPT-6.1 Sol. Scaling down to Qwen3.5-9B slightly degrades performance because the smaller model generates more invalid proposals (\eg, abbreviated parameter names). Overall, AutoCOLMAP does not require a proprietary frontier LLM, and an open-weight model is sufficient for effective hyperparameter search.

\input{tabs/backend_comp}
\input{tabs/ablation}
{\bf Ablation study.} In~\tabref{tab:ablation}, we ablate the two stages of AutoCOLMAP on ARKitScenes. Without either stage, an LLM proposing a single configuration from the COLMAP documentation fails to register nearly half of the frames. Removing Stage~1 and running the Stage~2 search loop over the full COLMAP parameter space lowers PSNR by 0.86\,dB. Keeping only Stage~1 without Stage~2 refinement lowers PSNR by 0.44\,dB.
Overall, combining Stage~1's initialization with Stage~2's iterative refinement achieves the best performance, confirming that both stages are essential.

%% file: figs/replica_pareto.tex
\begin{figure}[t]
  \centering
  \includegraphics[width=0.83\linewidth]{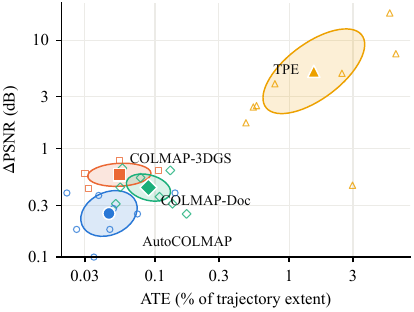}
        \vspace{-0.2cm}
  \caption{\textbf{Pose accuracy \vs rendering quality on Replica.} %
   Shaded ellipses are 95\% confidence regions from bootstrapping over scenes. Small hollow markers are individual scenes.
   } 
  \label{fig:replica_pareto}
   \vspace{-0.5cm}
\end{figure}

%% file: tabs/pose_vs_backbone_gain.tex
\begin{table}[t]
  \centering
  \caption{\textbf{Pose gain vs.\ backbone gain.} On ScanNet++, we report the PSNR differences obtained by (i) replacing dataset poses with AutoCOLMAP poses ($\Delta_{\text{pose}}$) and (ii) upgrading vanilla 3DGS to stronger backbones on the dataset poses ($\Delta_{\text{model}}$).}
  \vspace{-0.2cm} 
  \label{tab:pose_vs_model}
  \small
  \setlength{\tabcolsep}{4pt}
  \resizebox{\ifdim\width>\linewidth\linewidth\else\width\fi}{!}{%
  \begin{tabular}{lcccc}
    \toprule
    Backbone & \makecell{PSNR\\(Dataset poses)} & \makecell{PSNR\\(AutoCOLMAP)} & $\Delta_{\text{pose}}$ & $\Delta_{\text{model}}$ \\
    \midrule
    3DGS          & 22.68 & \textbf{26.17} & +3.50 & -- \\
    3DGS-MCMC     & 23.52 & \textbf{26.92} & +3.40 & +0.84 \\
    3DGUT         & 23.25 & \textbf{26.47} & +3.22 & +0.57 \\
    SSS           & 18.33 & \textbf{24.74} & +6.41 & $-$4.35 \\
    \midrule
    3DGS+PoseOpt  & 22.64 & \textbf{25.86} & +3.21 & $-$0.04 \\
    \bottomrule
  \end{tabular}%

  }
      \vspace{-0.3cm} 

\end{table}

%% file: figs/agent_params.tex
\begin{figure}[t]
  \centering
  \includegraphics[width=0.92\linewidth]{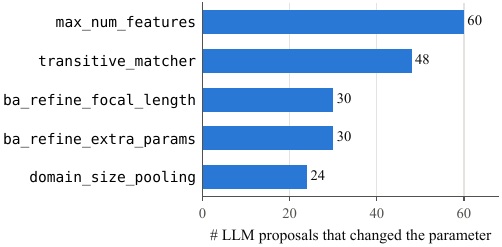}
        \vspace{-0.2cm}
  \caption{\textbf{Parameters that the agent changed.} Counts of the COLMAP parameters that the agent tuned most often across 50 scenes. The feature budget (\texttt{max\_num\_features}) and transitive matching (\texttt{transitive\_matcher}) are modified most often. }
  \label{fig:agent_params}
        \vspace{-0.45cm}
\end{figure}

%% file: tabs/backend_comp.tex
\begin{table}[t]
  \centering
  \caption{\textbf{LLM ablation.} We test on ARKitScenes with vanilla 3DGS and report PSNR and camera registration rate (Reg.(\%)). Tokens are LLM input+output tokens per scene in thousands. }
  \vspace{-0.1cm}
  \label{tab:llm_backbone}
  \small
  \setlength{\tabcolsep}{3.5pt}
  \begin{tabular}{lccc}
    \toprule
    LLM & PSNR$\uparrow$ & Reg.\,(\%)$\uparrow$ & Tokens (k)$\downarrow$ \\
    \specialrule{\lightrulewidth}{\aboverulesep}{0pt}
    \rowcolor{gray!15}\multicolumn{4}{c}{\textit{Proprietary}} \\
    GPT-6.1 Sol            & \textbf{24.72} & \textbf{93.7} & 40.3 \\
    GPT-6.1 Terra            & 24.32 & 91.9 & \textbf{33.4} \\
    Gemini 4 Argon           & 24.44 & 92.0 & 44.4 \\
    Claude Opus 5.5          & 24.48 & 92.8 & 51.8 \\
    \specialrule{\lightrulewidth}{\aboverulesep}{0pt}
    \rowcolor{gray!15}\multicolumn{4}{c}{\textit{Open-weight}} \\
    Gemma 4 31B              & 24.32 & \textbf{91.8} & 46.9 \\
    Llama 4 Maverick         & 24.21 & \textbf{91.8} & 37.7 \\
    Qwen3.5-9B               & 24.26 & 91.3 & 41.6 \\
    Qwen3.8-27B (FP8, \ours) & \textbf{24.61} & 91.6 & \textbf{36.3} \\
    \bottomrule
  \end{tabular}
\end{table}

%% file: tabs/ablation.tex
\begin{table}[t]
  \centering
  \caption{\textbf{Agent ablation.} We test on ARKitScenes with vanilla 3DGS. A scene %
  that fails to register is scored PSNR $=0$.}
  \vspace{-0.1cm}
  \label{tab:ablation}
  \small
  \setlength{\tabcolsep}{3.5pt}
  \begin{tabular}{cclcc}
    \toprule
    Stage 1 & Stage 2 & & PSNR$\uparrow$ & Reg.\,(\%)$\uparrow$ \\
    \midrule
    \xmark & \xmark & single-shot LLM & 13.22 & 50.6 \\
    \cmark & \xmark &                 & 24.17 & 91.2 \\
    \xmark & \cmark &                 & 23.75 & 88.6 \\
    \cmark & \cmark & full (\ours)    & \textbf{24.61} & \textbf{91.6} \\
    \bottomrule
  \end{tabular}
\end{table}

%% file: sec/5_conclusion.tex
\section{Conclusion}
\label{sec:conclusion}
We presented AutoCOLMAP, an agentic harness that tunes COLMAP per capture for 3DGS reconstruction. AutoCOLMAP first diagnoses the capture to define the initial configuration and a compact search space. An LLM agent then refines the configuration within the search space in at most six trials. Across diverse handheld benchmarks, AutoCOLMAP achieves the highest frame registration among COLMAP configurations. AutoCOLMAP improves rendering quality over dataset poses for most settings while matching well-conditioned benchmark poses using a local open-weight LLM.

%% file: sec/X_suppl.tex

\section*{Appendix}
\setcounter{section}{0}
\renewcommand{\theHsection}{A\arabic{section}}
\renewcommand{\thesection}{A\arabic{section}}
\renewcommand{\thetable}{A\arabic{table}}
\setcounter{table}{0}
\setcounter{figure}{0}
\renewcommand{\thetable}{A\arabic{table}}
\renewcommand\thefigure{A\arabic{figure}}
\renewcommand{\theHtable}{A.Tab.\arabic{table}}%
\renewcommand{\theHfigure}{A.Abb.\arabic{figure}}%
\renewcommand\theequation{A\arabic{equation}}
\renewcommand{\theHequation}{A.Abb.\arabic{equation}}%

\renewcommand{\topfraction}{0.95}
\renewcommand{\dbltopfraction}{0.95}
\renewcommand{\textfraction}{0.05}
\renewcommand{\floatpagefraction}{0.8}
\renewcommand{\dblfloatpagefraction}{0.8}
\setcounter{topnumber}{4}
\setcounter{dbltopnumber}{4}
\setcounter{totalnumber}{6}

{\bf This appendix is organized as follows:}
\begin{itemize}
    \item In \secref{sec:suppl_impl}, we provide implementation details of AutoCOLMAP, covering Stage~1 diagnosis and initialization (\secref{sec:suppl_stage1}) and Stage~2 trial evaluation and search (\secref{sec:suppl_stage2}).
    \item In \secref{sec:suppl_exp}, we describe the experimental setup, including the datasets and evaluation protocol (\secref{sec:suppl_data_eval}) and the training, baseline, and LLM settings (\secref{sec:suppl_settings}).
    \item In \secref{sec:suppl_results}, we report additional results, including checks on the evaluation protocol (\secref{sec:suppl_protocol}) and pose accuracy (\secref{sec:suppl_pose_robust}).
    \item In \secref{sec:suppl_analysis}, we analyze the harness, covering the search strategy and search space (\secref{sec:suppl_search}), the Stage~1 ablation (\secref{sec:suppl_ablation}), and runtime and LLM cost (\secref{sec:suppl_runtime}).
    \item In \secref{sec:qual_video} we describe the provided qualitative videos in the supplement.
\end{itemize}

\section{Implementation details of AutoCOLMAP}
\label{sec:suppl_impl}

\input{tabs/supp/diag}

\input{tabs/supp/classify}

\input{tabs/supp/c0}

\input{tabs/supp/space}

\input{tabs/supp/signals}

\input{tabs/supp/example}

\subsection{Stage~1: capture diagnosis and initialization}
\label{sec:suppl_stage1}
Stage~1 maps the diagnosis of the input capture to a capture profile $\kappa$, an initial configuration $c_0$, and a search space $\mathcal{S}$.
We list the measurements and classification thresholds, then the mappings that build $c_0$ and the tuning candidates of $\mathcal{S}$.

\textbf{Diagnosis and classification.}\label{sec:suppl_thresholds}
We specify how Stage~1 measures the capture (\tabref{tab:suppl_diag}) and how it maps the measurements to the capture profile $\kappa$ (\tabref{tab:suppl_classify}).

\textbf{Initial configuration and search space.}\label{sec:suppl_space}
In~\tabref{tab:suppl_c0}, we list the rules that turn the capture profile $\kappa$ into the initial configuration $c_0$. In~\tabref{tab:suppl_space}, we list the 21 tuning candidates and the capture attributes that add each of them to $\mathcal{S}$. On every evaluated scene, $\mathcal{S}$ contains at most 14 of the candidates.

\subsection{Stage~2: trial evaluation and search}
\label{sec:suppl_stage2}
Stage~2 runs COLMAP and a short 3DGS training for every configuration the agent proposes, and returns statistics and failure signals that guide its next proposal.
We define these signals and the search budget, and walk through one complete search example.

\textbf{Failure signals.}\label{sec:suppl_signals}
In~\tabref{tab:suppl_signals}, we define the completeness check \textsc{Complete} and the failure signals that the agent receives after every trial.
Each signal shows a specific reconstruction failure with its measured values. This gives the agent a more specific cue for its next proposal.

\textbf{Budget and stopping conditions.}\label{sec:suppl_budget}
The search budget is $T{=}6$ trials and a wall-clock limit of $W{=}8$\,h by default. The limit is checked before each new trial, so a search ends early once it is exceeded. This happens only on a few of the large ARKitScenes scenes. For the largest ARKitScenes scene (Scene ID: 42897599), we reduce the budget to $T{=}3$ trials and raise $W$ so it could finish. For ScanNet++, we also raise $W$ for a similar reason. %

\textbf{Example search.}\label{sec:suppl_agent_example}
In~\tabref{tab:suppl_example}, we walk through one complete search on scene 44358505 in ARKitScenes, listing each trial's proposed change, the agent's hypothesis, and the resulting registration and validation PSNR.
The example shows the agent reading the failure signals of each trial and changing one or two parameters at a time, and finding that domain-size pooling merges the sub-models into a single complete model with the highest validation PSNR. We provide an example of the agent's reflection below.

\begin{quote}\footnotesize
\emph{After trial 1:} ``The hypothesis to merge submodels via transitive matching held, reducing the fragmentation from 4 models to 2 (sizes 622 and 5) and registering 622/629 images, but the gate still failed because 1 validation frame remained unregistered. The critical failure signal is the unregistered validation frame (scoring 13.466) and the feature cap binding (12490 keypoints vs 8192 limit), indicating that the current feature density is insufficient to constrain the outlier images or the small submodel. To fix the gate, I need to increase feature extraction robustness to capture the missing correspondences for the 7 unregistered images, likely by increasing \texttt{max\_num\_features} to handle the dense keypoint count and improve matching coverage.''
\end{quote}

\section{Experimental details}
\label{sec:suppl_exp}

\input{tabs/supp/datasets}

\subsection{Datasets and evaluation protocol}
\label{sec:suppl_data_eval}
We list the evaluated scenes and explain how methods are scored on the same frames, including the test views that a method fails to register.

\textbf{Datasets.}\label{sec:suppl_datasets}
In~\tabref{tab:suppl_datasets}, we list the evaluated scenes with their frame counts and image resolutions.
Every method receives the same frames and is evaluated on the same test split of every eighth frame, so the differences in the main tables come only from the poses.
The common benchmarks are static scenes with dense view overlap, and many of them are captured along a continuous camera path.%

\textbf{Unregistered test views.}\label{sec:suppl_interp}
A test view $j$ that is not registered is rendered from a pose interpolated between the registered views $a$ and $b$ captured immediately before and after it:
\begin{equation}
\begin{aligned}
    \mathbf{c}_j &= (1-t)\,\mathbf{c}_a + t\,\mathbf{c}_b, \\
    \mathbf{R}_j &= \operatorname{slerp}(\mathbf{R}_a, \mathbf{R}_b;\, t), \\
    t &= (j-a)/(b-a).
\end{aligned}
\end{equation}
where $\mathbf{c}$ and $\mathbf{R}$ are the camera center and rotation, and $a<j<b$ are positions in capture order. $\operatorname{slerp}(\cdot)$ denotes spherical linear interpolation between two rotations, covering a fraction $t$ of the total rotation. An unregistered test view captured before the first or after the last registered view takes the pose of the nearest registered view. Scenes with fewer than five registered images are counted as registration failures and scored as PSNR~0. Thus, a method cannot raise its PSNR by registering fewer frames.

\subsection{Training, baseline, and LLM settings}
\label{sec:suppl_settings}
We give the settings of the reconstruction backbones, the COLMAP-TPE baseline, and the LLMs.

\textbf{Training and baselines.}\label{sec:suppl_training}
This section gives (i) the training settings of each rendering backbone used for the reported results, (ii) the short 7k-step 3DGS training used to score each candidate COLMAP configuration during the search, and (iii) the configuration of the COLMAP-TPE baseline.

\begin{itemize}
    \item \emph{Initial points.} For each set of estimated poses, COLMAP re-triangulates the sparse points to obtain the initial point cloud for the final 3DGS training.
    \item \emph{gsplat backbones.} 3DGS, 3DGS-MCMC, 3DGUT, and 3DGS+PoseOpt use gsplat defaults for 30k steps without appearance embeddings.
    \item \emph{Gaussian budget.} 3DGS-MCMC, 3DGUT, and SSS (official code, 30k steps) use the mean 3DGS Gaussian count of the scene as the budget, at most $10^6$.
    \item \emph{DepthSplat.} Feed-forward with the released base checkpoint, which takes at most six input views. Instead of one model per scene, we predict a separate set of Gaussians for each test view from the six closest registered training views, and render the test view from it.
    \item \emph{Search trials.} 3DGS for 7k steps, scored by PSNR on all validation frames (every eighth frame, offset by four from the test frames).
    \item \emph{COLMAP-Doc.} COLMAP with default options. The camera model and whether all frames share one camera follow the description of each dataset. %
    \item \emph{COLMAP-TPE.} Optuna TPE over 104 COLMAP algorithmic options. Same objective, budget, final selection, and 30k-step training as AutoCOLMAP.
\end{itemize}

\textbf{LLM backbones.}\label{sec:suppl_llm}
The two Qwen models run locally with vLLM (Qwen3.8-27B from FP8 weights), and the other models are accessed through their APIs with the same prompts, budget, and output limit.
Reasoning is disabled or set to the lowest effort each API accepts, so the comparison varies the model rather than its reasoning budget.

\section{Additional results}
\label{sec:suppl_results}

\input{tabs/supp/test_pose}
\input{tabs/supp/failures}
\input{tabs/supp/pose_replica}

\subsection{Evaluation protocol checks}
\label{sec:suppl_protocol}

\textbf{Test-time pose optimization.}\label{sec:suppl_test_pose}
To separate pose error from reconstruction quality, in~\tabref{tab:suppl_test_pose} we keep each trained scene fixed, optimize the pose of every test view to best match its image, and then score each rendered test view. Test-time pose optimization raises the PSNR of every method, and AutoCOLMAP remains the best on five of the eight datasets and within 0.12\,dB of the best on the other three. 

\textbf{Failure counts and robust statistics.}\label{sec:suppl_failure_counts}
\tabref{tab:suppl_failures} checks whether failures drive the means in \tabref{tab:iphone}, where a failed scene counts as PSNR~$=0$.
For each method, we report the number of failed scenes, the median PSNR, and the mean over the scenes on which all methods succeed.
AutoCOLMAP never fails, has the highest median on all three handheld mobile datasets, and has the highest mean on the scenes where all methods succeed. Therefore, its first place does not depend on how failures are scored.

\subsection{Pose accuracy}
\label{sec:suppl_pose_robust}

\label{sec:suppl_pose_accuracy}In~\tabref{tab:suppl_pose_replica}, we measure pose accuracy directly against the exact ground-truth trajectories of Replica.
For camera poses estimated by each COLMAP variant, we report the registration rate and absolute trajectory error (ATE), which is defined as the root-mean-square camera-center error after Sim(3) alignment to the ground truth.
We compute the ATE over the common subset of frames registered by every method that does not fail, so that all methods are evaluated on the same frames, and a method cannot lower its ATE by leaving out frames it fails to register. A method that fails on a scene has no ATE there, so \figref{fig:replica_pareto} shows each source over the scenes on which it does not fail, whereas the tables count a failed scene as PSNR~0.
AutoCOLMAP registers all frames and has the lowest ATE on all eight scenes, consistent with its higher rendering quality.

\section{Analysis of the harness}
\label{sec:suppl_analysis}

\input{tabs/supp/search_baselines}
\input{figs/supp/tpe_from_c0}
\input{figs/supp/param_changes}

\subsection{Search strategy and search space}
\label{sec:suppl_search}

\textbf{TPE from the same $c_0$.}\label{sec:suppl_tpe_c0}
In~\figref{fig:tpe_from_c0}, we test whether a black-box optimizer can replace the LLM agent in Stage~2. We run TPE over the full 104-option COLMAP space with the same initial configuration $c_0$ as its first trial and the same budget of six trials, and track the best validation PSNR relative to $c_0$. TPE never finds a configuration better than $c_0$ and keeps $c_0$ on every scene, while the LLM agent raises the best validation PSNR by $+0.43$\,dB on average after six trials. Thus, six trials are too few for TPE to explore the full space, while the agent uses the failure signals to decide which parameters to change.

\textbf{Search baselines within $\mathcal{S}$.}\label{sec:suppl_search_baselines}
In~\tabref{tab:suppl_search_baselines}, we isolate what the LLM agent adds in Stage~2 by replacing it with other search strategies under the same objective and trial budget. We compare random search, random one- or two-parameter edits from the COLMAP defaults, TPE within $\mathcal{S}$ from $c_0$, and TPE over the full space from $c_0$. 

AutoCOLMAP achieves the highest mean PSNR among all strategies. Strategies that do not start from $c_0$ fall behind AutoCOLMAP by up to $1.28$\,dB, and random edits from the defaults also register noticeably fewer frames. Even among baselines that start from $c_0$, AutoCOLMAP maintains the best rendering quality, showing that our agent discovers better configurations than alternative search strategies within the same budget.

\textbf{Parameters changed per capture type.}\label{sec:suppl_param_changes}
\figref{fig:suppl_param_changes} shows how often each parameter in the search space $\mathcal{S}$ differs from COLMAP-Doc in the final configuration. We find distinct tuning patterns between the handheld mobile captures and the common benchmarks.

On handheld mobile captures, AutoCOLMAP consistently replaces exhaustive matching with sequential and loop-aware matching, incorporates device intrinsics and pose priors, adopts a shared OPENCV camera model, and relaxes SIFT detection and pose-inlier thresholds to handle motion blur and low-texture regions.
For particularly challenging sequences, the agent further strengthens cross-frame correspondences by increasing the feature budget or enabling domain-size pooling and transitive matching.

In contrast, common benchmark scenes lack device trajectories and span diverse capture protocols, leading to more scene-specific adaptations.
Many benchmark scenes are stored in capture order along a continuous camera path, so their frames form a video-like sequence. On these scenes, AutoCOLMAP uses sequential matching with loop detection, and it keeps exhaustive matching on the others. Beyond the matcher, the changes concentrate on feature density, track filtering, and camera-model flexibility. %
Overall, this suggests that a single static configuration is unlikely to suit all capture types, motivating per-capture tuning.

\subsection{Stage~1 ablation}
\label{sec:suppl_ablation}

\input{tabs/supp/harness_ablation}
\input{tabs/supp/runtime}

\textbf{Stage~1 ablation.}\label{sec:suppl_harness_ablation}
In~\tabref{tab:suppl_harness_ablation}, we run the ablation on an uncalibrated room capture (404 frames, holding out every eighth frame for testing), where all camera intrinsics must be recovered from the images. 
This setting corresponds to casual handheld captures without factory calibration, where profiling the capture before tuning is most critical.
With the same LLM and a six-trial budget, we compare our diagnostic sources against COLMAP-Doc and an LLM-only loop that searches the full COLMAP option space without Stage~1.
Without capture diagnostics, COLMAP-Doc relies on fixed default settings, whereas the LLM-only loop must search the option space blindly without scene context.

In contrast, adding any single Stage~1 diagnostic source improves PSNR over COLMAP-Doc by $1.1$ to $3.2$\,dB. \textsc{ImageStats} only informs the agent, so we add it to the LLM-only loop, where it improves PSNR by $0.8$\,dB. \textsc{Metadata} and \textsc{ProbeSfM} also set $c_0$ and $\mathcal{S}$, and each registers all frames. %
Each component provides complementary signals to guide the reconstruction. \textsc{ImageStats} provides an informational guide for the agent, \textsc{Metadata} adds video-aware matching and pose priors, and \textsc{ProbeSfM} guides distortion and triangulation settings from a pilot reconstruction.
Combining all three sources achieves the strongest overall reconstruction quality.

\subsection{Runtime and cost}
\label{sec:suppl_runtime}

In~\tabref{tab:suppl_runtime}, we report the median wall-clock time of each component of AutoCOLMAP across datasets. Individual runs vary widely around these medians, from under a minute on small forward-facing scenes to several hours on the largest mobile captures.  Stage~1 initialization adds minimal overhead, whereas COLMAP reconstruction dominates the runtime of each search trial on almost all datasets. Consequently, total search time scales primarily with the number of input frames, from short runs on compact scenes to longer runs on large-scale captures such as ScanNet++. In~\tabref{tab:suppl_llm_cost}, we further compare the API cost of the LLM backbones from \tabref{tab:llm_backbone}. Proprietary models cost at most \$0.26 per scene, while open-weight models cost at most \$0.013.

\subsection{Qualitative videos}
\label{sec:qual_video}
We also provide \texttt{qualitative\_video}, which contains an interactive HTML viewer (open \texttt{index.html} in any modern browser) with qualitative video comparisons on the handheld mobile capture scenes.
For each scene, we visualize the progress across search trials by showing both the novel-view 3DGS renderings and the estimated camera trajectories compared to the device trajectories. Note that this comparison is for visual reference only, as the device poses are not ground-truth poses.
As shown in the videos, the estimated trajectories become more complete and better aligned with the referenced device trajectories over the trials.
At the same time, rendering artifacts from missing or inaccurate poses are largely mitigated.

\input{tabs/supp/llm_cost}

%% file: tabs/supp/diag.tex
\begin{table*}[t]
  \centering
  \caption{\textbf{Stage~1 diagnostic measurements.} Sampled frames are uniformly spaced over the capture.}
  \label{tab:suppl_diag}
  \footnotesize
  \setlength{\tabcolsep}{4pt}
  \begin{tabularx}{\textwidth}{l l X}
    \toprule
    Source & Measurement & Setup \\
    \midrule
    \textsc{ImageStats}
      & Sharpness, brightness & 80 frames, grayscale, downsampled to a width of 1,600\,px if wider. Variance of the Laplacian and mean intensity per frame. \\
    \midrule
    \multirow{4}{*}{\textsc{Metadata}}
      & EXIF & 60 frames. Fraction of frames with EXIF tags, device model, focal length, and capture timestamps. \\
      & Frame order & Normalized cross-correlation (NCC) of 96\,px-wide grayscale thumbnails on 40 adjacent pairs and 40 random non-adjacent pairs. Frame numbers in the file names and the gaps between them. \\
      & Calibration & Camera model of the provided calibration and whether it has nonzero distortion parameters. \\
      & Device trajectory & Fraction of frames with a device pose. \\
    \midrule
    \multirow{5}{*}{\textsc{ProbeSfM}}
      & Run~(i) & SIMPLE\_RADIAL, one shared camera, intrinsics estimated from scratch, exhaustive matching, default mapper. \\
      & Run~(ii) & Same frames. Camera model and intrinsics initialized from the provided calibration and refined by bundle adjustment. Skipped without a calibration. \\
      & Run~(iii) & Mapper rerun on the features and matches of run~(i) with principal-point refinement enabled. \\
      & Resolution & Most frequent image size among 60 frames. \\
      & SIFT keypoints per image & Median over the frames of probe run~(i), with at most 8,192 features per image. \\
    \bottomrule
  \end{tabularx}
\end{table*}

%% file: tabs/supp/classify.tex
\begin{table*}[t]
  \centering
  \caption{\textbf{Classification mapping and thresholds} of the capture profile $\kappa$. NCC$_\text{adj}$ and NCC$_\text{rnd}$ are the median NCC of adjacent and random frame pairs. $k_1$ is the radial distortion estimated by probe run~(i). The \emph{handheld video} topology of the main paper covers any ordered, video-like frame sequence, regardless of the recording device; we refer to it as a \emph{video-like sequence} below. The EXIF and image-size conditions only exclude full-resolution still photographs; the ordered-sequence test decides the label. The mapping are applied from top to bottom.}
  \label{tab:suppl_classify}
  \footnotesize
  \setlength{\tabcolsep}{4pt}
  \begin{tabularx}{\textwidth}{l l X}
    \toprule
    Attribute & Value & Mapping details \\
    \midrule
    \multirow{2}{*}{(Auxiliary)}
      & Ordered sequence & (a) NCC$_\text{adj} > 0.6$ and NCC$_\text{adj} - \text{NCC}_\text{rnd} > 0.15$, or (b) NCC$_\text{adj} - \text{NCC}_\text{rnd} \geq 0.3$, or (c) device poses for $\geq 90\%$ of the frames and strictly increasing frame numbers. \\
      & Video-like sequence & EXIF in fewer than 50\% of the sampled frames, longer image side $\leq$ 2,200\,px, and an ordered sequence. \\
    \midrule
    \multirow{5}{*}{Lens type}
      & Calibrated sequence & Calibration is a PINHOLE model without distortion parameters, and the video-like sequence holds. \\
      & OpenCV-calibrated & Calibration is an OPENCV or FULL\_OPENCV model with nonzero distortion. \\
      & Fisheye & Calibration is an OPENCV\_FISHEYE model. \\
      & Undistorted pinhole & $|k_1| < 0.01$ with a PINHOLE calibration, or $|k_1| < 0.003$ with any other calibration. \\
      & Radial & All other captures, including those without a calibration. \\
    \midrule
    \multirow{4}{*}{Capture topology}
      & Video-like sequence & The video-like rule holds. \\
      & Forward-facing & Otherwise, viewing-direction spread $< 30^\circ$. \\
      & Object-centric & Otherwise, viewing-direction spread $\geq 60^\circ$. \\
      & Handheld stills & Otherwise (spread in $[30^\circ, 60^\circ)$). \\
    \midrule
    Calibration reliability
      & Reliable & If run~(ii) registers $\geq 50\%$ of its frames: its refined focal length is within 2\% of the calibrated one. Otherwise: the focal length of run~(i) is within 2\% of the calibrated one. If neither probe yields a focal length, a provided calibration is taken as reliable. Without a calibration: unreliable. \\
    \midrule
    \multirow{7}{*}{Scene flags}
      & Feature-poor & Median below 3,000 SIFT keypoints per image. \\
      & Initialization failure & Run~(i) fails, or registers fewer than 10\% of its frames. \\
      & Principal-point offset & Principal point of run~(iii) more than 1\% of the image width away from the image center. \\
      & Focal instability & Focal lengths of runs~(i) and~(iii) differ by more than 2\%. \\
      & Temporal gaps & Ratio of the 99th-percentile to the median gap between consecutive frame numbers above 2.5, or 90th-percentile EXIF timestamp gap per frame above 0.5\,s. \\
      & Blur & More than 10\% of the sampled frames have a sharpness $v_k$ below half the median sharpness. \\
      & Low registration & Run~(i) registers fewer than 90\% of its frames. \\
    \bottomrule
  \end{tabularx}
\end{table*}

%% file: tabs/supp/c0.tex
\begin{table*}[t]
  \centering
  \caption{\textbf{$c_0$ from the capture profile}, applied from top to bottom.}
  \label{tab:suppl_c0}
  \footnotesize
  \setlength{\tabcolsep}{3pt}
  \begin{tabularx}{\linewidth}{>{\raggedright\arraybackslash}p{0.34\linewidth} X}
    \toprule
    Condition & Setting in $c_0$ \\
    \midrule
    All captures & One camera shared by all frames (\texttt{single\_camera} 1); the intrinsics are initialized from the dataset calibration, when one is provided. \\
    Lens type & Camera model: calibrated sequence and OpenCV-calibrated $\rightarrow$ OPENCV; fisheye $\rightarrow$ OPENCV\_FISHEYE; undistorted pinhole $\rightarrow$ PINHOLE; radial $\rightarrow$ SIMPLE\_RADIAL. \\
    Feature-poor & \texttt{peak\_threshold} 0.005. \\
    Initialization failure & \texttt{init\_min\_tri\_angle} 4$^\circ$. \\
    Unreliable calibration and principal-point offset & Refine the principal point. \\
    Reliable calibration that is not a distortion-free PINHOLE model, and focal instability & Keep the focal length fixed. \\
    Video-like sequence & Sequential matching with loop detection, followed by a vocabulary-tree matching pass. \texttt{peak\_threshold} 0.004. \texttt{abs\_pose\_min\_num\_inliers} 15. Principal point fixed in $c_0$, and its refinement remains a tuning candidate. \\
    Video-like sequence with a device trajectory & Device camera positions as position priors with a standard deviation of 0.1\,m. \\
    \bottomrule
  \end{tabularx}
\end{table*}

%% file: tabs/supp/space.tex
\begin{table*}[t]
  \centering
    \caption{\textbf{The 21 tuning candidates.} The first value is the COLMAP default. Parameters without a COLMAP option prefix are pipeline switches.}
  \label{tab:suppl_space}
  \footnotesize
  \setlength{\tabcolsep}{4pt}
  \begin{tabularx}{\textwidth}{l l l X}
    \toprule
    Stage & Parameter & Values & Tunable when \\
    \midrule
    \multirow{7}{*}{\makecell[l]{Feature\\extraction}}
      & \texttt{ImageReader.camera\_model} & by lens type & Calibrated sequence: \{OPENCV, SIMPLE\_RADIAL\}. Radial: \{SIMPLE\_RADIAL, OPENCV\}. Other lens types have a single model. \\
      & \texttt{ImageReader.single\_camera} & 0, 1 & Topology is object-centric or handheld stills. \\
      & \texttt{SiftExtraction.peak\_threshold} & 0.0067, 0.005, 0.004 & Feature-poor, or video-like sequence. \\
      & \texttt{SiftExtraction.domain\_size\_pooling} & 0, 1 & Always. \\
      & \texttt{SiftExtraction.max\_num\_features} & 8,192, 16,384 & Always. \\
      & \texttt{SiftExtraction.estimate\_affine\_shape} & 0, 1 & Always. \\
      & \texttt{SiftExtraction.max\_image\_size} & 3,200, 5,000 & Longer image side above 3,200\,px. \\
    \midrule
    \multirow{5}{*}{Matching}
      & \texttt{matcher} & exhaustive, sequential & Video-like sequence. \\
      & \texttt{SequentialMatching.loop\_detection} & 0, 1 & Video-like sequence. \\
      & \texttt{transitive\_matcher} & 0, 1 & Video-like sequence. \\
      & \texttt{second\_pass\_vocab\_tree} & 0, 1 & Video-like sequence, or temporal gaps. \\
      & \texttt{SiftMatching.max\_ratio} & 0.8, 0.9 & Forward-facing. \\
    \midrule
    \multirow{9}{*}{Mapping}
      & \texttt{Mapper.ba\_refine\_focal\_length} & 1, 0 & Reliable calibration, and focal instability, no focal estimate from run~(iii), or a distortion-free PINHOLE calibration. \\
      & \texttt{Mapper.ba\_refine\_extra\_params} & 1, 0 & Reliable calibration and a lens type with distortion (calibrated sequence, OpenCV-calibrated, fisheye, radial). \\
      & \texttt{Mapper.ba\_refine\_principal\_point} & 0, 1 & Unreliable calibration, and principal-point offset or no estimate from run~(iii). \\
      & \texttt{pose\_prior} & 0, 1 & Device trajectory available. \\
      & \texttt{prior\_position\_std} & 0.1\,m, 0.5\,m & Device trajectory available. \\
      & \texttt{Mapper.abs\_pose\_min\_num\_inliers} & 30, 15 & Always. \\
      & \texttt{Mapper.tri\_ignore\_two\_view\_tracks} & 1, 0 & Not a video-like sequence. \\
      & \texttt{Mapper.tri\_min\_angle} & 1.5$^\circ$, 1.0$^\circ$ & Forward-facing. \\
      & \texttt{Mapper.init\_min\_tri\_angle} & 16$^\circ$, 4$^\circ$ & Initialization failure. \\
    \bottomrule
  \end{tabularx}
\end{table*}

%% file: tabs/supp/signals.tex
\begin{table*}[t]
  \centering
  \caption{\textbf{Completeness criteria and failure signals.}}
  \label{tab:suppl_signals}
  \footnotesize
  \setlength{\tabcolsep}{3pt}
  \begin{tabularx}{\linewidth}{>{\raggedright\arraybackslash}p{0.36\linewidth} X}
    \toprule
    \multicolumn{2}{l}{\textsc{Complete}$(\mathcal{R}_t)$: all must hold} \\
    \midrule
    COLMAP pipeline & Every stage succeeds. \\
    Registration & $\geq 95\%$ of all frames. \\
    Validation registration & $\geq 99\%$ of the validation frames. \\
    Largest model & $\geq 95\%$ of the frames registered across all sub-models. \\
    Point cloud & Fewer than 50\% of the points are black. \\
    \midrule
    \multicolumn{2}{l}{Failure signals: reported when} \\
    \midrule
    Stage failure & A COLMAP stage fails or times out (only this signal is reported). \\
    No model & The mapper produces no model. \\
    Sub-models & More than one sub-model. \\
    Initialization failure & Fewer than 10\% of the frames register. \\
    Low registration & Otherwise, fewer than 95\% of the frames register. \\
    Validation registration & Fewer than 95\% of the validation frames register. \\
    Few keypoints & Mean keypoints per image below 3,000. \\
    Feature cap & Maximum keypoints per image $\geq 98\%$ of \texttt{max\_num\_features}. \\
    Black points & More than 50\% of the points are black. \\
    Thin point cloud & Mean track length below 3.0. \\
    Incomplete & \textsc{Complete} fails (with the failed criteria). \\
    3DGS failure & 3DGS training or the validation rendering fails. \\
    \bottomrule
  \end{tabularx}
\end{table*}

%% file: tabs/supp/example.tex
\begin{table*}[t]
  \centering
  \caption{\textbf{Example search} on ARKitScenes 44358505. Changes are relative to the best configuration at that time. Reg.\ and Val.\ are the registered frames and registered validation frames of the largest model. $s_t$ is the validation PSNR.}
  \label{tab:suppl_example}
  \footnotesize
  \setlength{\tabcolsep}{4pt}
  \begin{tabularx}{\textwidth}{c l X c c c c c}
    \toprule
    $t$ & Proposed change & Hypothesis $h_t$ (shortened) & Reg. & Val. & Sub-models & Complete & $s_t$ (dB) \\
    \midrule
    0 & $c_0$ & -- & 618/629 & 78/79 & 4 & no & 23.34 \\
    1 & transitive matching pass & Connect images that share neighbors to merge the small sub-models. & 622/629 & 78/79 & 2 & no & 23.70 \\
    2 & \texttt{max\_num\_features} 16,384 & The feature cap binds; more features may register the missing validation frame. & 621/629 & 78/79 & 4 & no & 23.41 \\
    3 & domain-size pooling (from trial~1) & The bottleneck is matching quality, not feature count; pooling is more robust to scale and blur. & 628/629 & 79/79 & 1 & yes & \textbf{24.81} \\
    4 & fix focal length and distortion & Anchor the intrinsics at the calibration to stabilize the poses. & 628/629 & 79/79 & 1 & yes & 23.87 \\
    5 & \texttt{max\_num\_features} 16,384 (from trial~3) & The feature cap still binds on the best configuration. & 628/629 & 79/79 & 2 & yes & 24.33 \\
    \bottomrule
  \end{tabularx}
\end{table*}

%% file: tabs/supp/datasets.tex
\begin{table*}[t]
  \centering
  \caption{\textbf{Evaluated scenes.} Frames: number of frames per scene given to COLMAP. Resolution: image size given to COLMAP (width$\times$height; a range where it differs across scenes).}
  \label{tab:suppl_datasets}
  \footnotesize
  \setlength{\tabcolsep}{4pt}
  \begin{tabularx}{\textwidth}{l c c X}
    \toprule
    Dataset & Frames & Resolution & Scene list \\
    \midrule
    ARKitScenes   & 165--1,502   & 1920$\times$1440 & 41069021, 41069042, 41069048, 42897599, 42898862, 44358505 \\
    ScanNet++     & 1,165--1,645 & 1920$\times$1440 & 39f36da05b, 8b5caf3398, b20a261fdf, f34d532901 \\
    MuSHRoom      & 294--833     & 738$\times$994   & \textit{activity}, \textit{classroom}, \textit{coffee\_room}, \textit{computer}, \textit{honka}, \textit{koivu}, \textit{kokko}, \textit{olohuone}, \textit{sauna}, \textit{vr\_room} \\
    \midrule
    Mip-NeRF 360  & 125--311     & 1237$\times$822 to 1559$\times$1039 & \textit{bicycle}, \textit{bonsai}, \textit{counter}, \textit{flowers}, \textit{garden}, \textit{kitchen}, \textit{room}, \textit{stump}, \textit{treehill} \\
    LLFF          & 20--62       & about 1000$\times$750 & \textit{fern}, \textit{flower}, \textit{fortress}, \textit{horns}, \textit{leaves}, \textit{orchids}, \textit{room}, \textit{trex} \\
    Tanks\&Temples & 251--301     & 980$\times$545   & \textit{train}, \textit{truck} \\
    Deep Blending & 225--263     & 1332$\times$876, 1264$\times$832 & \textit{drjohnson}, \textit{playroom} \\
    \midrule
    Replica       & 400          & 1200$\times$680  & \textit{office0}--\textit{office4}, \textit{room0}--\textit{room2} \\
    \bottomrule
  \end{tabularx}
\end{table*}

%% file: tabs/supp/test_pose.tex
\begin{table*}[t]
  \centering
  \caption{\textbf{Test-time pose optimization} (3DGS). Raw: rendered at the test poses of each pose source, as in the main tables. Opt.: after optimizing the pose of each test view for 500 steps against the frozen scene. A scene on which 3DGS cannot be trained counts as PSNR $=0$.}
  \label{tab:suppl_test_pose}
  \footnotesize
  \setlength{\tabcolsep}{4pt}
  \begin{tabular}{l cc cc cc cc cc}
    \toprule
    & \multicolumn{2}{c}{Dataset poses} & \multicolumn{2}{c}{COLMAP-3DGS} & \multicolumn{2}{c}{COLMAP-Doc} & \multicolumn{2}{c}{COLMAP-TPE} & \multicolumn{2}{c}{\ours} \\
    \cmidrule(lr){2-3}\cmidrule(lr){4-5}\cmidrule(lr){6-7}\cmidrule(lr){8-9}\cmidrule(lr){10-11}
    Dataset & Raw & Opt. & Raw & Opt. & Raw & Opt. & Raw & Opt. & Raw & Opt. \\
    \midrule
    ARKitScenes    & 21.97 & 23.84 & 13.85 & 14.73 & 22.37 & 23.61 & 12.75 & 14.28 & \textbf{24.61} & \textbf{25.62} \\
    ScanNet++      & 22.68 & 24.40 & 2.59  & 3.12  & 25.67 & 26.55 & 9.57  & 10.52 & \textbf{26.17} & \textbf{26.85} \\
    MuSHRoom       & 23.02 & 23.44 & 14.90 & 15.39 & 20.32 & 21.10 & 11.84 & 13.02 & \textbf{23.59} & \textbf{23.99} \\
    \midrule
    Mip-NeRF 360   & 27.52 & 27.59 & 26.50 & 26.66 & 27.55 & 27.61 & 25.25 & 25.49 & \textbf{27.81} & \textbf{27.89} \\
    LLFF           & \textbf{26.93} & \textbf{27.14} & 26.66 & 26.86 & 26.79 & 26.91 & 25.27 & 25.71 & 26.79 & 27.03 \\
    Tanks\&Temples & 23.42 & 23.52 & 10.79 & 10.83 & \textbf{23.49} & \textbf{23.61} & 16.68 & 17.36 & 23.34 & 23.49 \\
    Deep Blending  & 29.53 & 29.77 & 15.04 & 15.15 & 29.46 & 29.65 & 22.61 & 23.64 & \textbf{29.92} & \textbf{30.09} \\
    \midrule
    Replica        & \textbf{40.97} & \textbf{41.02} & 24.57 & 24.85 & 40.53 & 40.91 & 35.80 & 36.83 & 40.66 & 40.92 \\
    \bottomrule
  \end{tabular}
\end{table*}

%% file: tabs/supp/failures.tex
\begin{table*}[t]
  \centering
  \caption{\textbf{Failure counts and robust statistics} on the handheld mobile captures (3DGS). Fail: number of scenes on which 3DGS cannot be trained. Mean: failed scenes count as 0, as in \tabref{tab:iphone}. Common: mean over the scenes on which all five methods succeed (3 of 6 on ARKitScenes, 7 of 10 on MuSHRoom, none on ScanNet++).}
  \label{tab:suppl_failures}
  \footnotesize
  \setlength{\tabcolsep}{4pt}
  \begin{tabular}{l cccc ccc cccc}
    \toprule
    & \multicolumn{4}{c}{ARKitScenes (6 scenes)} & \multicolumn{3}{c}{ScanNet++ (4 scenes)} & \multicolumn{4}{c}{MuSHRoom (10 scenes)} \\
    \cmidrule(lr){2-5}\cmidrule(lr){6-8}\cmidrule(lr){9-12}
    Input poses & Fail & Mean & Median & Common & Fail & Mean & Median & Fail & Mean & Median & Common \\
    \midrule
    Dataset poses & 0 & 21.97 & 21.39 & 21.89 & 0 & 22.68 & 22.45 & 0 & 23.02 & 22.84 & 22.83 \\
    COLMAP-3DGS   & 2 & 13.85 & 16.52 & 19.10 & 3 & 2.59  & 0.00  & 3 & 14.90 & 19.31 & 21.28 \\
    COLMAP-Doc    & 0 & 22.37 & 24.34 & 18.73 & 0 & 25.67 & 25.06 & 0 & 20.32 & 20.21 & 18.99 \\
    COLMAP-TPE    & 1 & 12.75 & 14.30 & 13.78 & 2 & 9.57  & 6.97  & 0 & 11.84 & 10.77 & 11.45 \\
    \ours         & 0 & \textbf{24.61} & \textbf{24.54} & \textbf{22.81} & 0 & \textbf{26.17} & \textbf{25.78} & 0 & \textbf{23.59} & \textbf{23.48} & \textbf{22.97} \\
    \bottomrule
  \end{tabular}
\end{table*}

%% file: tabs/supp/pose_replica.tex
\begin{table}[t]
  \centering
  \caption{\textbf{Pose accuracy on Replica.} ATE (mm) after Sim(3) alignment to the ground-truth trajectory, computed over the common subset of frames registered by every pose source that does not fail (Common: number of frames, out of 400). Reg.: registration rate (\%) out of the 400 frames of each scene. ``fail'': fewer than five frames registered, so no ATE is computed; such a source is not used to define the common subset.}
  \label{tab:suppl_pose_replica}
  \setlength{\tabcolsep}{3pt}
  \resizebox{\linewidth}{!}{%
  \begin{tabular}{l c cc cc cc cc}
    \toprule
    & & \multicolumn{2}{c}{\makecell{COLMAP-\\3DGS}} & \multicolumn{2}{c}{\makecell{COLMAP-\\Doc}} & \multicolumn{2}{c}{\makecell{COLMAP-\\TPE}} & \multicolumn{2}{c}{\ours} \\
    \cmidrule(lr){3-4}\cmidrule(lr){5-6}\cmidrule(lr){7-8}\cmidrule(lr){9-10}
    Scene & Common & ATE$\downarrow$ & Reg.$\uparrow$ & ATE$\downarrow$ & Reg.$\uparrow$ & ATE$\downarrow$ & Reg.$\uparrow$ & ATE$\downarrow$ & Reg.$\uparrow$ \\
    \midrule
    \textit{office0} & 400 & fail & 0.5            & 2.74 & \textbf{100.0} & 19.89  & \textbf{100.0} & \textbf{0.89} & \textbf{100.0} \\
    \textit{office1} & 399 & fail & 0.5            & 1.98 & \textbf{100.0} & 34.22  & 99.8           & \textbf{0.85} & \textbf{100.0} \\
    \textit{office2} & 400 & 3.15 & \textbf{100.0} & 5.00 & \textbf{100.0} & 17.65  & \textbf{100.0} & \textbf{1.70} & \textbf{100.0} \\
    \textit{office3} & 397 & 1.22 & \textbf{100.0} & 1.94 & \textbf{100.0} & 94.25  & 99.3           & \textbf{0.99} & \textbf{100.0} \\
    \textit{office4} & 400 & 3.29 & \textbf{100.0} & 4.04 & \textbf{100.0} & 17.76  & \textbf{100.0} & \textbf{1.52} & \textbf{100.0} \\
    \textit{room0}   & 400 & 0.91 & \textbf{100.0} & 1.68 & \textbf{100.0} & 16.50  & \textbf{100.0} & \textbf{0.67} & \textbf{100.0} \\
    \textit{room1}   & 186 & fail & 0.5            & 2.28 & \textbf{100.0} & 155.02 & 46.5           & \textbf{1.24} & \textbf{100.0} \\
    \textit{room2}   & 377 & 1.16 & 99.0           & 1.19 & 99.0           & 161.78 & 94.3           & \textbf{0.67} & \textbf{100.0} \\
    \bottomrule
  \end{tabular}}
\end{table}

%% file: tabs/supp/search_baselines.tex
\begin{table}[t]
  \centering
  \caption{\textbf{Search strategies on ARKitScenes} (3DGS), all with a budget of 6 trials (3 on 42897599). PSNR is the mean over the six scenes; Reg.\ is the mean percentage of registered frames. Start: the first trial. $c_0$: the Stage~1 configuration. Random: a random configuration in $\mathcal{S}$. Default: the parameters in $\mathcal{S}$ at their COLMAP defaults. Full: the 104-option COLMAP space of COLMAP-TPE.}
  \label{tab:suppl_search_baselines}
  \footnotesize
  \setlength{\tabcolsep}{4pt}
  \begin{tabular}{l c c c c}
    \toprule
    Strategy & Start & Space & PSNR$\uparrow$ & Reg.\,(\%)$\uparrow$ \\
    \midrule
    Random                       & Random  & $\mathcal{S}$ & 24.02 & \textbf{91.8} \\
    Random 1--2-parameter edits  & Default & $\mathcal{S}$ & 23.33 & 83.9 \\
    TPE                          & $c_0$   & $\mathcal{S}$ & 24.40 & \textbf{91.8} \\
    TPE                          & $c_0$   & Full          & 24.17 & 91.2 \\
    \midrule
    \ours                        & $c_0$   & $\mathcal{S}$ & \textbf{24.61} & 91.6 \\
    \bottomrule
  \end{tabular}
\end{table}

%% file: figs/supp/tpe_from_c0.tex
\begin{figure}[t]
  \centering
  \includegraphics[width=0.7\linewidth]{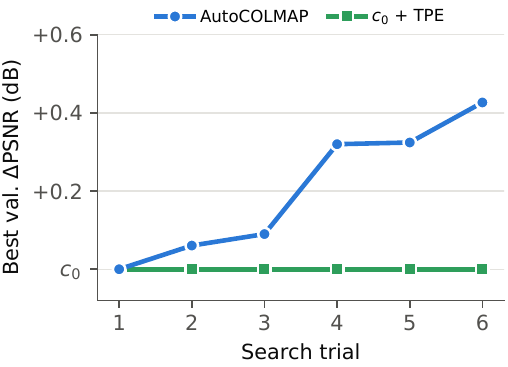}
  \caption{\textbf{TPE search from the same $c_0$} (ARKitScenes, 6 scenes). We show the improvement in best validation PSNR relative to the $c_0$ trial of the same run, averaged over scenes. Starting from $c_0$, TPE never finds a better configuration and keeps $c_0$, while the LLM agent improves it.}
  \label{fig:tpe_from_c0}
\end{figure}

%% file: figs/supp/param_changes.tex
\begin{figure*}[t]
  \centering
  \includegraphics[width=0.49\linewidth]{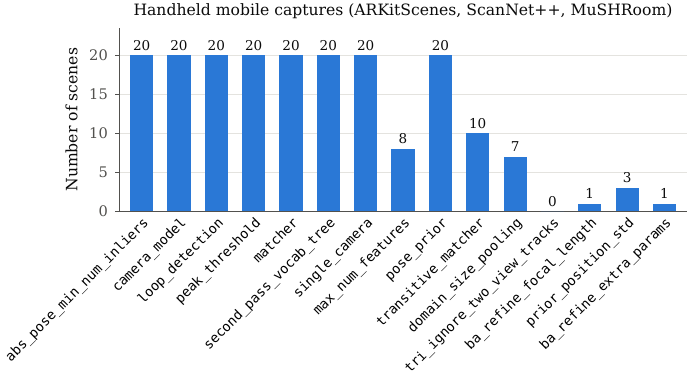}\hfill
  \includegraphics[width=0.49\linewidth]{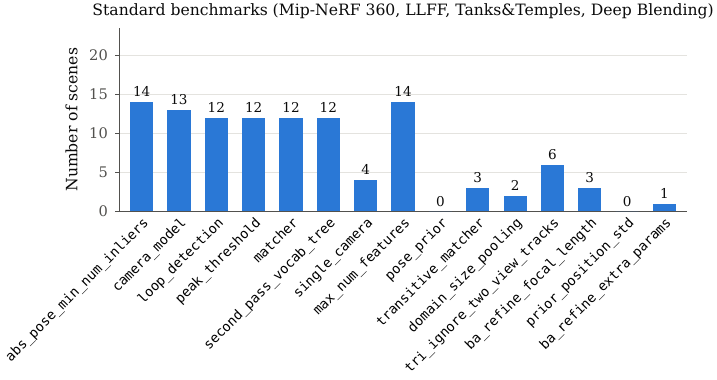}
  \caption{\textbf{Which parameters AutoCOLMAP changes, by capture type.}
  For the 15 most frequently changed of the 21 tuning candidates (\tabref{tab:suppl_space}), the number of scenes whose final AutoCOLMAP configuration differs from the COLMAP-Doc configuration of that dataset.
  A difference comes either from the Stage~1 configuration $c_0$ (\tabref{tab:suppl_c0}) or from a change by the agent in Stage~2.
  Left: handheld mobile captures (ARKitScenes, ScanNet++, MuSHRoom).
  Right: standard benchmarks (Mip-NeRF~360, LLFF, Tanks\&Temples, Deep Blending).
  Both plots share the same parameters and order.}
  \label{fig:suppl_param_changes}
\end{figure*}

%% file: tabs/supp/harness_ablation.tex
\begin{table}[t]
  \centering
  \caption{\textbf{Ablation of the Stage~1 diagnostic sources} on uncalibrated handheld video. For each pose source, 3DGS is trained on frames undistorted with its own estimated camera and scored on the raw test frames. COLMAP-Doc is the documented COLMAP pipeline with default options, shown for reference. The LLM-only loop is the Stage~2 tuning loop over the full COLMAP option space without any Stage~1 diagnostics. The middle rows enable one diagnostic source at a time.}
  \label{tab:suppl_harness_ablation}
  \footnotesize
  \setlength{\tabcolsep}{4pt}
  \begin{tabular}{ccclcc}
    \toprule
    \makecell{\textsc{Image}\\\textsc{Stats}} & \makecell{\textsc{Meta}\\\textsc{data}} & \makecell{\textsc{Probe}\\\textsc{SfM}} & & PSNR$\uparrow$ & \makecell{Reg.\\(\%)$\uparrow$} \\
    \midrule
    \multicolumn{3}{c}{--} & COLMAP-Doc & 22.59 & 97.0 \\
    \xmark & \xmark & \xmark & LLM-only loop & 22.84 & 98.3 \\
    \midrule
    \cmark & \xmark & \xmark &               & 23.67 & 97.0 \\
    \xmark & \cmark & \xmark &               & 25.82 & \textbf{100.0} \\
    \xmark & \xmark & \cmark &               & 25.51 & \textbf{100.0} \\
    \midrule
    \cmark & \cmark & \cmark & full (\ours)  & \textbf{25.91} & \textbf{100.0} \\
    \bottomrule
  \end{tabular}
\end{table}

%% file: tabs/supp/runtime.tex
\begin{table*}[t]
  \centering
  \caption{\textbf{Runtime of AutoCOLMAP per scene}: median over the scenes of a dataset. COLMAP and 3DGS times are per search trial; the 3DGS time covers the 7k-step training and the rendering and scoring of the validation frames. Search: total time of Stage~2 including \textsc{SelectTop2}.}
  \label{tab:suppl_runtime}
  \footnotesize
  \setlength{\tabcolsep}{4pt}
  \begin{tabular}{l c c c c c c}
    \toprule
      & & Stage~1 & COLMAP / trial & 3DGS + eval / trial & \textsc{SelectTop2} & Search \\
    Dataset & Frames & (min) & (min) & (min) & (min) & (h) \\
    \midrule
    ARKitScenes    & 165--1,502   & 1.3 & 55.9    & 6.4   & 10.9  & 7.7 \\
    ScanNet++      & 1,165--1,645 & 2.4 & 160.8  & 17.2 & 25.3 & 18.2 \\
    MuSHRoom       & 294--833     & 0.7 & 29.1    & 4.6    & 9.4   & 3.7 \\
    \midrule
    Mip-NeRF 360   & 125--311     & 0.8 & 21.9     & 6.3    & 10.4  & 3.4 \\
    LLFF           & 20--62       & 1.6 & 1.4       & 2.1    & 4.1    & 0.5 \\
    Tanks\&Temples & 251--301     & 0.5 & 16.8    & 3.2    & 6.4    & 2.4 \\
    Deep Blending  & 225--263     & 0.6 & 5.2       & 3.7    & 7.1    & 1.2 \\
    \midrule
    Replica        & 400          & 0.4 & 19.8     & 3.4    & 6.8    & 2.6 \\
    \bottomrule
  \end{tabular}
\end{table*}

%% file: tabs/supp/llm_cost.tex
\begin{table}[t]
  \centering
  \caption{\textbf{LLM cost per scene} on ARKitScenes, in USD at API prices. The Qwen models are served locally (\secref{sec:suppl_llm}); their cost is computed from their tokens at the OpenRouter list price. Tokens are input+output tokens per scene in thousands, as in \tabref{tab:llm_backbone}.}
  \label{tab:suppl_llm_cost}
  \small
  \setlength{\tabcolsep}{3.5pt}
  \begin{tabular}{lcc}
    \toprule
    LLM & Tokens (k)$\downarrow$ & Cost (\$)$\downarrow$ \\
    \specialrule{\lightrulewidth}{\aboverulesep}{0pt}
    \rowcolor{gray!15}\multicolumn{3}{c}{\textit{Proprietary}} \\
    GPT-6.1 Sol              & 40.3 & 0.103 \\
    GPT-6.1 Terra            & \textbf{33.4} & \textbf{0.046} \\
    Gemini 4 Argon           & 44.4 & 0.102 \\
    Claude Opus 5.5          & 51.8 & 0.260 \\
    \specialrule{\lightrulewidth}{\aboverulesep}{0pt}
    \rowcolor{gray!15}\multicolumn{3}{c}{\textit{Open-weight}} \\
    Gemma 4 31B              & 46.9 & \textbf{0.007} \\
    Llama 4 Maverick         & 37.7 & 0.013 \\
    Qwen3.5-9B               & 41.6 & \textbf{0.007} \\
    Qwen3.8-27B (FP8, \ours) & \textbf{36.3} & 0.009 \\
    \bottomrule
  \end{tabular}
\end{table}